\documentclass[letterpaper]{article} %
\usepackage[preprint]{aaai2027}  %

\usepackage[hyphens]{url}  %
\usepackage{graphicx} %
\usepackage{natbib}  %
\usepackage{caption} %
\usepackage{algorithm}
\usepackage{algorithmic}

\usepackage{newfloat}
\usepackage{listings}
\DeclareCaptionStyle{ruled}{labelfont=normalfont,labelsep=colon,strut=off} %
\floatstyle{ruled}
\newfloat{listing}{tb}{lst}{}
\floatname{listing}{Listing}

\usepackage{booktabs}

\usepackage{newfloat}
\usepackage{listings}
\DeclareCaptionStyle{ruled}{labelfont=normalfont,labelsep=colon,strut=off}

\usepackage{amsmath}
\usepackage{amssymb}
\usepackage{mathtools}
\usepackage{amsthm}

\usepackage{booktabs}       %
\usepackage{amsfonts}       %
\usepackage{nicefrac}       %

\usepackage[textwidth=15mm,
	backgroundcolor=white,
    tickmarkheight=2pt,
	textsize=tiny]{todonotes}
\usepackage{silence}
\usepackage[capitalize,noabbrev]{cleveref}

\usepackage{xspace}
\usepackage{comment}

\usepackage{fontawesome5}
\usepackage{subcaption}

\usepackage{tikz}

\usetikzlibrary{shapes,shapes.geometric,arrows,fit,calc,positioning,automata,chains,matrix.skeleton, arrows.meta,calc}
\tikzset{nature/.style={draw,rectangle}}
\tikzset{>={Stealth[scale=1.2]}} %

\usepackage{comment}

\renewcommand{\epsilon}{\varepsilon}

\theoremstyle{plain}
\newtheorem{theorem}{Theorem}[section]

\newtheorem{lemma}[theorem]{Lemma}
\newtheorem{corollary}[theorem]{Corollary}
\theoremstyle{definition}
\newtheorem{definition}[theorem]{Definition}

\newtheorem{problem}{Problem}
\theoremstyle{remark}
\newtheorem{remark}[theorem]{Remark}

\newcommand{\cD}{\mathcal{D}}
\newcommand{\cU}{\mathcal{U}}

\newcommand{\bR}{\mathbb{R}}
\newcommand{\bE}{\mathbb{E}}

\newcommand{\bN}{\mathbb{N}}

\newcommand{\cM}{\mathcal{M}}

\newcommand{\Rmax}{R_\text{max}}

\newcommand{\eg}{\emph{e.g.}\@\xspace}
\newcommand{\ie}{\emph{i.e.}\@\xspace}

\newcommand{\tup}[1]{\langle #1 \rangle}
\newcommand{\given}{ \mid }

\newcommand{\mlemdp}{\ensuremath{\tilde{M}}}
\newcommand{\mleP}{\ensuremath{\tilde{P}}}
\newcommand{\mleR}{\ensuremath{\tilde{R}}}

\newcommand{\norm}[1]{\ensuremath{\lVert #1 \rVert_{1}}}

\newcommand{\Nmin}{\ensuremath{N_\text{min}}}
\newcommand{\Nwedge}{\ensuremath{N_\text{min}}}

\DeclareMathOperator*{\argmax}{arg\,max}

\newcommand{\abs}[1]{\Bar{#1}}
\newcommand{\mle}[1]{\Tilde{#1}}
\newcommand{\ind}[1]{\mathbf{1}\!\left[#1\right]}

\newcommand{\cnt}{\mathsf{C}}
\newcommand{\acc}{\mathsf{TR}}
\newcommand{\data}{\mathbb{D}}

\newcommand{\pii}{\pi_I}
\newcommand{\pib}{\pi_B}
\newcommand{\perf}{\rho}
\newcommand{\Pib}{\Pi_B}

\newcommand{\Sfree}{S_\mathit{free}}
\newcommand{\Sboot}{S_\mathit{boot}}
\newcommand{\sfree}{s_\mathit{free}}
\newcommand{\sboot}{s_\mathit{boot}}
\newcommand{\Afree}{A_\mathit{free}}
\newcommand{\Aboot}{A_\mathit{boot}}

\newcommand{\sinit}{s_{\iota}}

\colorlet{cknown}{black}
\colorlet{cunknown}{orange}
\definecolor{caccess}{cmyk}{0.94,0.11,0,0}

\usepackage[inline]{enumitem}

\newlist{questionenum}{enumerate}{1}
\setlist[questionenum]{label=\textbf{Q\arabic*.}, ref=Q\arabic*, leftmargin=2\parindent, nosep}
\Crefname{question}{}{}
\crefname{question}{}{}
\crefalias{questionenumi}{question}

\newlist{contributionenum}{enumerate}{1}
\setlist[contributionenum]{label=\textbf{C\arabic*.}, ref=C\arabic*, leftmargin=2\parindent, nosep}
\Crefname{contribution}{}{}
\crefname{contribution}{}{}
\crefalias{contributionenumi}{contribution}

\newcommand{\Deltafull}{\frac{2\Rmax}{1-\gamma} - \frac{(2-\epsilon)\Rmax}{1-\gamma(1-\nicefrac{\epsilon}{2})}}

\newcommand{\twoDeltafull}{\frac{4\Rmax}{1-\gamma} - \frac{(4-2\epsilon)\Rmax}{1-\gamma(1-\nicefrac{\epsilon}{2})}}

\newcommand{\zetaepsilonbound}{\twoDeltafull}

\newcommand{\epsilonnmin}{\sqrt{(\nicefrac{2}{\Nmin}) \log ( \nicefrac{2|S||A|2^{|S|}}{\delta} ) }}

\newcommand{\epsilonnmints}{\sqrt{(\nicefrac{2}{\Nmin}) \log ( \nicefrac{8|S|^2|A|^2}{\delta} ) }}

\newcommand{\zetaepsilontsbound}{\frac{4\Rmax}{1-\gamma} - \frac{(4-2\epsilon_{2s})\Rmax}{1-\gamma(1-\nicefrac{\epsilon_{2s}}{2})}}

\newcommand{\zetaepsilonboundabs}{\frac{4\Rmax}{1-\gamma} - \frac{(4-2\abs{\epsilon})\Rmax}{1-\gamma(1-\nicefrac{\abs{\epsilon}}{2})}}

\newcommand{\epsilonnminabs}{\sqrt{(\nicefrac{8}{\Nmin}) \log ( \nicefrac{2|\abs{S}||A|2^{|\abs{S}|}}{\delta} ) }}

\newcommand{\zetaepsilonboundabsts}{\frac{4\Rmax}{1-\gamma} - \frac{(4-2\abs{\epsilon}_{2s})\Rmax}{1-\gamma(1-\nicefrac{\abs{\epsilon}_{2s}}{2})}}

\newcommand{\epsilonnminabsts}{\sqrt{(\nicefrac{8}{\Nmin}) \log ( \nicefrac{8|\abs{S}|^2|A|^2}{\delta} ) }}

\title{Safe Policy Improvement From Abstracted Observations:\\Reliable Offline Reinforcement Learning at Scale}
\author {
    Kasper Engelen\textsuperscript{\rm 1},
    Marnix Suilen\textsuperscript{\rm 1},
    Thiago D. Sim\~{a}o\textsuperscript{\rm 2},
    Nils Jansen\textsuperscript{\rm 3,4},\\
    Frans A. Oliehoek\textsuperscript{\rm 5},
    Guillermo A. P\'{e}rez\textsuperscript{1}
}
\affiliations {
    \textsuperscript{\rm 1}University of Antwerp, Belgium,
    \textsuperscript{\rm 2}Eindhoven University of Technology, The Netherlands,\\
    \textsuperscript{\rm 3}Ruhr University Bochum, Germany,
    \textsuperscript{\rm 4}Radboud University Nijmegen, The Netherlands, \\
    \textsuperscript{\rm 5}Delft University of Technology, The Netherlands\\
    \{kasper.engelen, marnix.suilen, guillermo.perez\}@uantwerpen.be,  t.simao@tue.nl, n.jansen@rub.de, 
    f.a.oliehoek@tudelft.nl
}

\begin{document}

\maketitle

\begin{abstract}
Safe policy improvement (SPI) is an offline reinforcement learning problem that seeks a new policy that is \emph{guaranteed} to outperform the existing one.
Specifically, given a fixed dataset collected by a so-called behavior policy, 
SPI methods reliably compute a new policy that outperforms the behavior policy with high probability.
We consider the new setting of SPI methods for datasets consisting of \emph{abstracted observations}, and present \emph{the first SPI method for abstracted datasets}.
Given a known abstraction, we derive probabilistic correctness guarantees as a function of the performance loss bounds of the abstraction, based on the SPI with baseline bootstrapping (SPIBB) algorithm.
As the empirical evaluation demonstrates, abstraction makes SPI more sample-efficient and scalable, highlighting its application to problems that were previously too large for SPI methods with formal guarantees.
\end{abstract}

\section{Introduction}

In many real-world scenarios, reinforcement learning (RL) agents may not be able to explore an environment due to safety considerations and can only rely on existing datasets.
\emph{Offline} RL agents learn from past interactions given by such a dataset without direct interactions with the environment~\citep{DBLP:journals/corr/abs-2005-01643}.
\emph{Safe policy improvement}~(SPI) is a specific offline RL problem that asks to improve the performance of an existing policy with a probabilistic correctness guarantee, using only the offline dataset and the \emph{behavior policy} that collected that dataset~\citep{DBLP:conf/nips/GhavamzadehPC16,DBLP:conf/icml/ThomasTG15}.
SPI with baseline bootstrapping~\citep[SPIBB;][]{DBLP:conf/icml/LarocheTC19} is a standard algorithm to solve the SPI problem. 

The offline nature and the desired improvement with guarantees of SPI are often at odds with each other. 
In particular, ensuring that the improvement guarantee holds requires a substantial amount of data to be available.
Moreover, a typical assumption is that the environment is grounded in the Markov decision process~\citep[MDP;][]{DBLP:books/wi/Puterman94} formalism, which often leads to intractably large state spaces, requiring even larger datasets for offline RL to be effective.

\begin{figure}[t]
    \centering
    \resizebox{0.95\columnwidth}{!}{
    \begin{tikzpicture}[thick,
squarenode/.style={
        draw, text centered, shape=rectangle, rounded corners, inner sep=3pt,
        minimum width=2cm,
        minimum height=2cm,
        align=center
	},
icon/.style={
        draw=none, text centered,
        minimum width=0.7cm,
        minimum height=0.7cm
},
fitsquare/.style= {
        draw, rounded corners, inner sep=3pt,
        minimum width=3cm,
        minimum height=3.5cm,
},
->/.style = {-Stealth,thick}%
]

    \node[draw=none,minimum width=2.8cm] (datacollection) at (0,0) {Data Collection};

    \node[icon, below left=0.5cm and -1.0cm of datacollection] (collectabs) {\large\color{caccess}$\phi$};
    
    \node[icon, below left=2cm and -1.0cm of datacollection] (cglobe) {\color{cunknown}\Large\faGlobe};
    
    \node[icon, below right=1.0cm  and -0.6cm of datacollection] (pib) {\color{cknown}$\abs{\pi}_B$};

    \draw (cglobe) edge[->, bend left=20]node[right] (sr) {${\color{cunknown}s},{\color{cknown}r}$} (collectabs);
    \draw (collectabs) edge[->, bend left = 45]node[above](zr) {${\color{cknown}\abs{s}},{\color{cknown}r}$} (pib);
    \draw (pib) edge[->, bend right = -45]node[below](a) {\color{cknown}$a$} (cglobe);

    \node[fitsquare,fit=(cglobe) (pib) (zr) (a) (datacollection)] (collection) {};

    \node[squarenode] (dataset) at (3.5,0.1) {Abstract \\ Dataset \\ ${\color{cknown}\abs{\data}}$};

    \node[squarenode] (learning) at (3.5,-2.9) {Learn \\ Improved \\ Policy \\ ${\color{cknown}\abs{\pi}_I}$};

    \node[draw=none,minimum width=2.8cm] (deployment) at (7,0) {Deployment};

    \node[icon, below left=0.5cm and -1.0cm of deployment] (deployabs) {\large\color{caccess}$\phi$};
    
    \node[icon, below left=2cm and -1.0cm of deployment] (dglobe) {\color{cunknown}\Large\faGlobe};
    \node[icon, below right=1.0cm  and -0.6cm of deployment] (dpii) {\color{cknown}$\pi_I$};

    \draw (dglobe) edge[->,bend left=20]node[right](dsr){${\color{cunknown}s},{\color{cknown}r}$} (deployabs);
    \draw (deployabs) edge[->, bend left = 45]node[above](dzr) {${\color{cknown}\abs{s}},{\color{cknown}r}$} (dpii);
    \draw (dpii) edge[->, bend right = -45]node[below](da) {${\color{cknown}a}$} (dglobe);

    \node[fitsquare,fit=(dglobe) (dpii) (dzr) (da) (deployment)] (dcollection) {};

    \draw[->] (collection.north) |-node[xshift=1.2cm,above]{$[\langle {\color{cknown}\abs{s}_t},{\color{cknown}a_t},{\color{cknown}r_t},{\color{cknown}\abs{s}_t'} \rangle]$} ([yshift=0.6cm]dataset.west);

    \draw[->] (dataset.south) -- (learning.north);

    \draw[->] ([yshift=-0.8cm]learning.east) -|node[xshift=-1.2cm,below] {${\color{cknown}\abs{\pi}_I}$} (dcollection.south);

    \draw[->,dashed] (pib.south) |- ([yshift=0.2cm]learning.west);
    
\end{tikzpicture}
    }
    \caption{Schema of %
    offline RL from abstracted observations, based on the standard overview for offline RL~\citep{DBLP:journals/corr/abs-2005-01643}. 
    During data collection, ground states %
    from the environment are transformed into abstract states through the abstraction function $\phi$.
    From the abstract dataset, an improved policy is learned and then deployed.
    Colors indicate what is unknown ({\color{cunknown}orange}; environment, ground states $s$) %
    and black-box access ({\color{caccess}blue}; abstraction function $\phi$).
    }
    \label{fig:rlao:overview}
\end{figure}
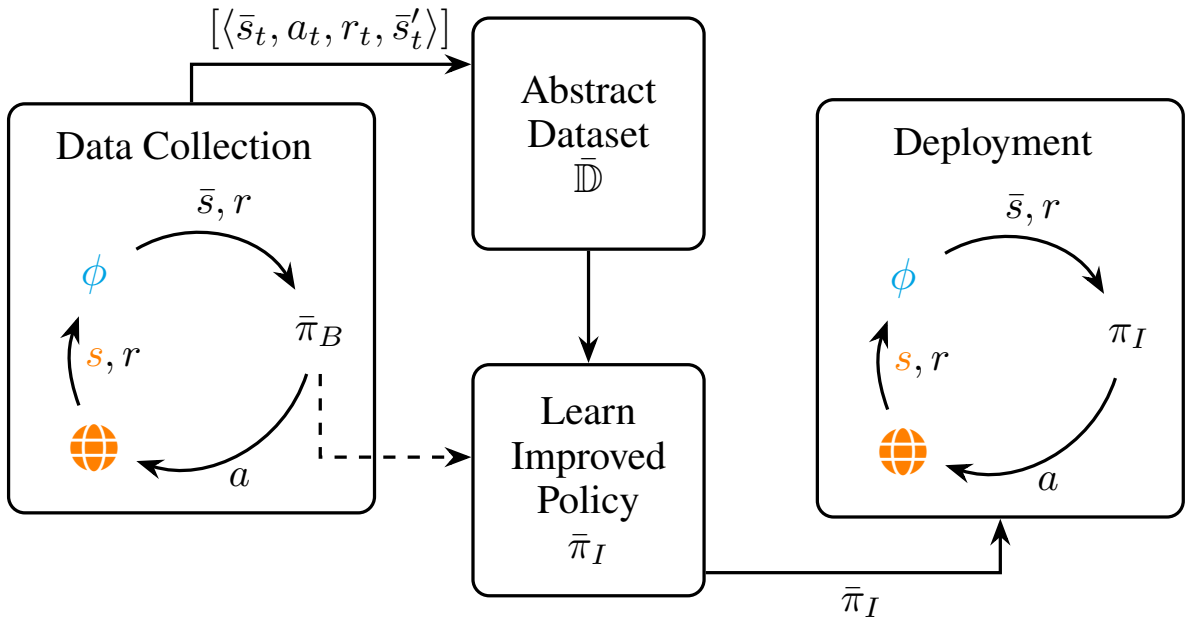

\emph{Abstraction} is a principled technique commonly used to make planning in large models more tractable by reducing the state space or discretizing continuous domains~\citep{DBLP:journals/jair/BadingsRAPPSJ23,DBLP:conf/uai/DeanGL97,DBLP:conf/icml/AbelHL16}, as notably applied to airborne collision avoidance systems~\citep{kochenderfer2012next,kochenderfer2015decision}.
Recent results in \emph{RL from abstracted observations} show that it is possible to derive formal guarantees on \emph{online} RL algorithms in this abstracted setting~\citep{DBLP:journals/tmlr/StarreLCO23}.
Applying abstraction to (tabular) RL poses a fundamental challenge: observations from abstracted domains no longer obey the Markov property and are, as a result, not independent and identically distributed (\emph{i.i.d.}) random variables.
Instead, abstract environments induce partial observability, and the proofs of guarantees for standard SPI methods, such as SPIBB, do not hold.
\Cref{fig:rlao:overview} illustrates the offline RL setting with abstracted observations.

\paragraph{Contributions.}
 This paper provides a principled analysis and understanding of the use of abstraction in offline RL.
We base our results on the assumption that an abstraction is given along with the behavior policy, and provide the first formal reliability guarantees for SPI for abstracted datasets.
Specifically, we contribute:
\begin{contributionenum}
    \item \textbf{Tighter bounds.} We reformulate and improve on the original proofs for SPIBB, tightening the standard improvement bound (\Cref{thm:standard:spibb}).
    Our result is compatible with Theorems 3 and 4 of \citet{DBLP:conf/ijcai/WienhoftSSDB023}. Combining our \Cref{thm:standard:spibb} with their Theorem 4 yields the tightest known bound for SPIBB to date.
    \label{c:reformulate}
    \item \label{c:abs_guarantees} 
    \textbf{SPI guarantees with abstracted observations.}
    Building upon \Cref{c:reformulate}, we bring SPIBB to the setting of abstracted observations. We derive an \emph{end-to-end guarantee} on the performance of the improved policy, using only the abstract dataset. 
    That is, we compute a new policy from the abstract dataset that is guaranteed to outperform the behavior policy with high probability \emph{in the ground MDP}, subject to a specified admissible loss (\Cref{thm:spibb:over:abstract}).
    \item \label{c:empirical} 
    \textbf{Validation beyond toy problems.} The experimental evaluation shows how 
    using a suitable abstraction improves the data efficiency and scalability of SPI(BB).
    Besides standard benchmarks for SPI methods with hard guarantees, we also apply our abstraction-based SPIBB algorithm on a very large epidemiological model for managing the COVID-19 pandemic~\citep{DBLP:journals/eswa/ReymondHWRARHMHNL24,BECovidEpidemics2021}. 
    The results show that abstraction makes (tabular) SPI in such models tractable, whereas guaranteed SPI approaches without abstraction are unattainable in such environments.
\end{contributionenum}
Our theoretical results 
(\cref{c:reformulate,c:abs_guarantees}) build upon universal abstraction bounds~\citep{DBLP:conf/uai/DeanGL97,DBLP:conf/icml/AbelHL16,DBLP:conf/isaim/LiWL06,DBLP:journals/tmlr/StarreLCO23} and significantly expand the applicability of abstraction in (offline) RL settings.
Additionally, they generalize earlier SPI work to partially observable environments~\citep{DBLP:conf/aaai/SimaoS023} and shed light on why these methods achieve strong performance in practice.

\section{Background}\label{sec:background}
We use standard notation for %
the natural and real numbers: $\bN$ and $\bR$, respectively.
For a finite set $X$, we write $|X|$ for the size of $X$.
A discrete probability distribution over a finite set $X$ is a function $\mu \colon X \to [0,1] \subset \bR$ with $\sum_{x \in X} \mu(x) = 1$.
We write $\cD(X)$ for the set of all probability distributions over $X$.
We write $\ind{b}$ for the indicator function with value $1$ when the expression $b$ is true, and $0$ when false.

\begin{definition}[MDP]
  An MDP is a tuple  $\tup{S, s_\iota,A,P,R,\gamma}$, where $S$ is a finite set of states; $s_\iota \in S$ the initial state; $A$ a finite set of actions; $P \colon S \times A \to \cD(S)$ the probabilistic transition function; $R \colon S \times A \to [-\Rmax, \Rmax] \subset \bR$ the bounded reward function; and $\gamma \in [0,1)$ the discount factor.
\end{definition}

A memoryless policy is a function $\pi \colon S \to \cD(A)$, and $\Pi$ is the set of all memoryless policies.
The objective is to maximize the expected cumulative discounted reward.
That is, we seek a policy $\pi$ that maximizes $\bE [\sum_{t=0}^\infty \gamma^t r_t]$, where $r_t$ is the reward collected under $\pi$ at time $t$.
For MDPs, %
there exists an optimal memoryless deterministic policy $\pi^*$, that can be computed efficiently using standard methods such as value or policy iteration, or linear programming~\citep{DBLP:books/wi/Puterman94}.
The (standard) state and state-action value functions of a policy $\pi$ in MDP $M$ are denoted by $V_M^{\pi} \colon S \to \bR$ and $Q_M^\pi \colon S \times A \to \bR$, respectively. 
The \emph{performance} of a policy $\pi$ in MDP $M$ is the value of $\pi$ in $M$ in the initial state $s_\iota$, denoted by $\rho(\pi, M) = V_M^{\pi}(s_\iota)$.
An optimal policy and the optimal value function are denoted $\pi^*$ and $V_M^*$, respectively.

\subsection{Abstraction}\label{sec:background:abstraction}

Abstraction is a principled technique to compress models~\citep{DBLP:conf/uai/DeanGL97,DBLP:journals/ai/GivanDG03}.
In general, an abstraction function maps states from a concrete model to a smaller abstract state space while preserving some desired property.
We focus on \emph{approximate model similarity abstraction}~\citep{DBLP:conf/isaim/LiWL06}, also known as \emph{approximate stochastic bisimulation}~\citep{DBLP:journals/ai/GivanDG03,DBLP:conf/uai/DeanGL97}.
This type of abstraction clusters states together when they approximately behave the same, \ie, they are close in terms of their transition and reward dynamics.

Fix an MDP $M = \tup{S, s_\iota, A, P, R, \gamma}$.
Let $\phi \colon S \to \abs{S}$ be an abstraction function that maps states from $S$ to an abstract state space $\abs{S}$. 
It is convenient to associate with an abstract state $\abs{s} \in \abs{S}$, the set of states to which it corresponds. Hence, we abuse notation to write $\abs{s} = \{ s \in S \mid \phi(s) = \abs{s} \}$.
A \emph{weighing function} is a function $\omega \colon S \times A \to \bR$ such that $\forall s \in S, a \in A \colon 0 \leq \omega(s,a) \leq 1$ and $\sum_{x \in \abs{s}} \omega(x,a) = 1$.

When constructing an abstraction for a \emph{given} ground MDP $M$, a weighing function $\omega$ is chosen by the designer, and together with the abstraction function $\phi$, the abstract MDP $\abs{M}_{\omega}$ of $M$ can be defined.
\begin{definition}[Abstract MDP]\label{def:abstract:MDP}
    Let $M = \tup{S, s_\iota,A,P,R,\gamma}$ be an MDP, $\phi$ an abstraction function, and $\omega$ a weighing function.
    The abstract MDP is defined as $\abs{M}_\omega = \tup{\abs{S}, \abs{s}_{\iota}, A, \abs{P}_\omega, \abs{R}_\omega, \gamma}$ with $\abs{S} = \{ \phi(s) \mid s \in S \}$, $\abs{s}_{\iota} = \phi(s_\iota)$, and $\forall \abs{s}, \abs{s}' \in \abs{S}, a \in A$: 
    \begin{align*}
         \abs{P}_\omega(\abs{s}' \mid \abs{s}, a) ={} &\textstyle \sum_{s \in \abs{s}} \omega(s,a) \sum_{s' \in \abs{s}'} P(s' \mid s, a), \\
          \abs{R}_\omega(\abs{s},a) ={} &\textstyle \sum_{s \in \abs{s}} \omega(s,a)R(s,a).
    \end{align*}
    A policy for an abstract MDP is a function $\abs{\pi} \colon \abs{S} \to \cD(A)$
\end{definition}
The abstract MDP $\abs{M}$ behaves approximately similarly to $M$ in terms of 
the value of an arbitrary abstract policy on both MDPs~\citep{DBLP:journals/tmlr/StarreLCO23}.
\begin{lemma}\label{lemma:abstraction:performance:bound}
Let $M = \tup{S, s_\iota, A, P, R, \gamma}$ and $\abs{M}_{\omega} = \tup{\abs{S}, \abs{s}_{\iota}, A, \abs{P}_\omega, \abs{R}_\omega, \gamma}$ be an MDP and its abstraction.
Assume we have the following guarantees on the quality of the abstraction.
$\forall \abs{s}, \abs{s}' \in \abs{S}, a \in A, s \in \abs{s}$:
    \begin{align*}
         & | \abs{P}_\omega(\abs{s}' \given \abs{s}, a) - \Pr(\abs{s}' \given s, a) | \leq \eta_P, \\
         &| \abs{R}_\omega(\abs{s}, a) - R(s,a) | \leq \eta_R,
    \end{align*}
where $\Pr(\abs{s}' \given s, a) = \sum_{s' \in \abs{s}'} P(s' \given s, a)$.
Then for any abstract policy $\abs{\pi}$ and state $s \in \abs{s}$, we have
    \begin{equation}
    | V_M^{\abs{\pi}}(s) - {V}_{\abs{M}_{\omega}}^{\abs{\pi}}(s) | \leq \frac{\eta_R}{1-\gamma} + \frac{\gamma \eta_P |\abs{S}| \Rmax}{(1-\gamma)^2}.\label{eq:abstraction:performance:bound}
    \end{equation}
\end{lemma}

\section{Safe Policy Improvement}\label{sec:background:spi}

Safe policy improvement (SPI) is an offline RL problem that asks to find a new policy that outperforms a given baseline policy using only a dataset, often collected under that same baseline policy, and that baseline policy.
In fully observable MDPs, the dataset $\data$ consists of tuples of states, actions, rewards, and successor states derived from sampling an MDP:
\[
\data = \{ \tup{s_t, a_t, r_t, s'_{t}} \mid t = 1, \dots, n \}.
\]
The SPI problem is then formally defined as follows.
\begin{problem}[SPI problem]\label{problem:spi}
Given a dataset $\data$ from an MDP $M$, a baseline policy $\pib \colon S \to \cD(A)$, an improved policy $\pii \colon S \to \cD(A)$ is a policy that with high probability $1-\delta$ outperforms $\pib$ up to an admissible loss $\zeta$:
\begin{align}
    \Pr ( \perf(\pii, M) \geq \perf(\pib,M) - \zeta ) \geq 1 - \delta. \label{eq:spi:problem}
\end{align}
Then, $\pii$ is called a \emph{$\zeta$-safe policy improvement over $\pib$}, and the SPI problem is to find an optimal improved policy.
\end{problem}

\subsection*{SPI with Baseline Bootstrapping}
Safe policy improvement with baseline bootstrapping~\citep[SPIBB;][]{DBLP:conf/icml/LarocheTC19} is the most commonly used algorithm to solve the SPI problem.
It has recently been improved with tighter performance guarantees~\citep{DBLP:conf/ijcai/WienhoftSSDB023} and extended to several other settings beyond standard MDPs, among which are partially observable environments~\citep{DBLP:conf/aaai/SimaoS023} and multi-agent settings~\citep{DBLP:conf/icml/0002ZCSSF24}.
We first review standard SPIBB as in~\citep{DBLP:conf/icml/LarocheTC19}, and then briefly discuss the theoretical improvements~\citet{DBLP:conf/ijcai/WienhoftSSDB023} makes.

Given a dataset $\data$, the number of occurrences of a state-action pair and transition, and the total reward observed in a state-action pair are denoted, respectively, by
\begin{align*}
\cnt_{\data}(s,a) &\textstyle {}= \sum_{t=1}^{n} \ind{s_t=s \wedge a_t = a},\\
\cnt_{\data}(s,a,s') &\textstyle {}= \sum_{t=1}^{n} \ind{s_t=s \wedge a_t=a \wedge s'_{t} = s'}, \\
\acc_{\data}(s,a) &\textstyle {}= \sum_{\tup{s_t,a_t,r_t,\cdot} \in \data}r_t \cdot \ind{s_t = s \wedge a_t = a}.
\end{align*}
A maximum likelihood estimate (MLE) MDP $\mlemdp = \tup{S, s_\iota, A, \mleP, \mleR, \gamma}$ can be computed from $\data$ by computing for all $s,s' \in S, a \in A$ occurring in $\data$:
\begin{align*}
&\tilde{P}(s' \given s, a) = \frac{\cnt_{\data}(s,a,s')}{\cnt_{\data}(s,a)}, \quad
&\mleR(s,a) = \frac{\acc_{\data}(s,a)}{\cnt_{\data}(s,a)}.
\end{align*}
All state-action pairs not %
in the dataset are assigned a self-loop of probability $1$: $\cnt_{\data}(s,a) = 0 \implies \mle{P}(s \given s, a) = 1$.

SPIBB solves the SPI problem from \Cref{eq:spi:problem} through a constrained policy iteration.
Define a set $\cU$ of state-action pairs that are \emph{uncertain}, \ie, %
pairs of which the number of samples %
in $\data$ is below a specified threshold $\Nwedge$:
\begin{equation}
\label{eq:uncertainty_set}
\cU = \{ \tup{s,a} \in S \times A \mid \cnt_{\data}(s,a) < \Nwedge  \}.
\end{equation}
The set of all policies satisfying the constraint of following $\pib$ in uncertain state-action pairs is denoted by 
$
\Pib = \{\pi \given \forall \tup{s,a} \in \cU \colon \pi(a \given s) = \pib(a \given s)\}$.

The improved policy $\pii$ is computed through a constrained variant of policy iteration~\citep{DBLP:books/wi/Puterman94} starting from $\pi_B$.
As in standard policy iteration, the current policy $\pi$ is evaluated, yielding the state-action values $Q^\pi_{\mle{M}}$ of the MLE-MDP $\mle{M}$ under the current policy. 
In the improvement step, every state-action pair in $\cU$ is assigned the same probability mass as the behavior policy $\pi_B$, while the remaining probability mass is concentrated on the action that maximizes the $Q$-value in that state. 
Formally, let $\Afree(s) = \{a \in A \given \tup{s,a} \not\in \cU\}$ denote the non-bootstrapped actions at state $s$. 
The next policy $\pi'$ is computed, for all $\tup{s,a}$, as
\begin{align}
   \pi'(a \given s) =
&\begin{cases}
        \pib(a \given s) & \text{if } \tup{s,a} \in \cU, \\
        \sum\limits_{a' \in \Afree(s)
        } \!\!\!\!\!\!\!\!\!
        \pib(a' \given s) & \text{if } a = \argmax\limits_{a' \in \Afree(s) 
        } Q^\pi_{\tilde{M}}(s,a'), \\
        0 & \text{ otherwise}.
    \end{cases}
    \raisetag{\baselineskip}
\label{eq:spibb:policy:iter}
\end{align}

Any intermediate policy $\pi'$ is guaranteed to belong to $\Pi_B$, and the SPIBB algorithm converges to an optimal policy $\pii \in \Pib$ for the MLE-MDP.
SPIBB also achieves the desired $\zeta$-safe policy improvement of $\pii$ over $\pib$ for the ground truth MDP $M$ defined in \Cref{eq:spi:problem}, where
\begin{align}
&\zeta = {\frac{2(1+\gamma)\epsilon\Rmax}{(1-\gamma)^2}}
- \perf(\pii,\mlemdp) + \perf(\pib,\mlemdp), \notag \\
&\text{with } 
\epsilon = \epsilonnmin \label{eq:zeta:standard:spibb}.
\end{align}

These standard results on SPIBB are due to~\cite{DBLP:conf/icml/LarocheTC19}.
We now tighten the standard bound for $\zeta$ in \Cref{eq:zeta:standard:spibb} to the following.
\begin{theorem}[Tighter SPIBB bound]\label{thm:standard:spibb}
    Let $M$ be an MDP environment, $\pib$ a behavior policy, and $\pii$ an optimal policy in $\Pib$.
    Then $\pii$ is a $\zeta$-safe policy improvement over $\pib$ with high probability $1-\delta$, as defined in \Cref{problem:spi}, where
        \begin{align}
    &\zeta = \zetaepsilonbound +  \perf(\pib,\mlemdp) - \perf(\pii,\mlemdp),
\notag \\
    &\text{with } \epsilon = \epsilonnmin.
    \end{align}
\end{theorem}
In \Cref{appx:spibb:proofs}, we reformulate and modify the original proof.
Our argument, in contrast to that of~\citet{DBLP:conf/icml/LarocheTC19}, does not rely on semi-MDPs, and only reasons over standard discounted MDPs.
Furthermore, we leverage a recent result from the RL literature on performance bounds between MDPs~\citep{DBLP:conf/rlc/LobelP24} to tighten $\zeta$ as a function of $\epsilon$.
Our modified proof not only tightens $\zeta$, but also lays the necessary groundwork for applying SPIBB in abstract MDPs.

\paragraph{Smaller admissible loss $\zeta$.}
\citet{DBLP:conf/ijcai/WienhoftSSDB023} present two techniques to tighten the admissible loss $\zeta$.
We briefly summarize their results here, and discuss whether they are also applicable to our setting with abstracted observations at the end of \Cref{sec:offline:rl:abstract:observations}.
Their first technique limits the branching factor, \ie, the number of successor states of each state-action pair, by transforming the underlying MDP. 
Using the knowledge of the limited branching factor together with the Weissman bound~\citep{weissman2003inequalities}, as also used in the original SPIBB algorithm, the new bound becomes
    \begin{align}
    &\zeta_{2s} = \zetaepsilontsbound + \perf(\pib,\mlemdp) - \perf(\pii,\mlemdp),\notag \\
    &\text{with } \epsilon_{2s} = \epsilonnmints.   \label{eq:zeta:2s}
    \end{align}
Whenever $2^{|S|} > 4|S||A|$, $\zeta_{2s}$ is guaranteed to be tighter than $\zeta$, \ie, $\zeta_{2s} \leq \zeta$.
Notably, this technique relies solely on modifying the underlying MDP structure (and thus the dataset), without altering any of the proof methods behind SPIBB.
Their second technique further exploits the limited branching factor by using the inverse incomplete beta function~\citep{temme1992asymptotic} instead of the Weissman bound.
As such, this technique modifies the underlying statistics used to prove the correctness of SPIBB.
In particular, the dataset is assumed to be the result of a Bernoulli experiment, which requires that the samples are independent and identically distributed (i.i.d.). 
Note that both techniques of~\citet{DBLP:conf/ijcai/WienhoftSSDB023} tighten the $\epsilon$ used in $\zeta$, while \Cref{thm:standard:spibb} tightens $\zeta$ as a function of $\epsilon$.
Hence, \Cref{thm:standard:spibb} can be used in combination with the results of~\citet{DBLP:conf/ijcai/WienhoftSSDB023}, leading to the tightest known bounds for standard SPIBB yet.

\section{Offline RL From Abstracted Observations}\label{sec:offline:rl:abstract:observations}

In RL settings, the MDP $M$ is not known.
Yet, abstraction techniques may still be applied.
As argued in the introduction, abstractions may be applied in practice when the states are comprised of high-dimensional features or  continuous domains.
In \emph{RL from abstracted observations}~\citep[][]{DBLP:journals/tmlr/StarreLCO23}, we assume access to the abstraction function $\phi$ and know its quality parameters $\eta_P$ and $\eta_R$ (see \Cref{lemma:abstraction:performance:bound}).
The dataset is derived from sampling the ground MDP $M$, where all states $s_t$ and $s'_t$ are only observed through the abstraction function, \ie, $\abs{s}_t = \phi(s_t)$ and $\abs{s}'_t = \phi(s'_t)$, yielding
\[
\abs{\data} = \{ \tup{\abs{s}_t, a_t, r_t, \abs{s}'_{t}} \mid t=1, \dots, n \}.
\]
Even though the agent cannot observe the ground states, we may intuitively think of an underlying ground dataset $\data$ that we do not observe but which specifies a ground state $s_t$ for each observed abstract state $\abs{s}_t$.
As a consequence, we can think of an implied weighing function $\omega$ and thus an implied abstract transition function $\abs{P}_{\omega}$.
Given a ground state $s$ and action $a$, %
the implied weighing function $\tilde{\omega}$ is
\[
\textstyle
\tilde{\omega}(s,a) = \frac{1}{\cnt_{\abs{\data}}(\phi(s),a)} \sum_{t=1}^{n} \ind{s_t = s \wedge a_t = a},
\]
which is a valid weighing function itself by construction.
Together with the ground transition function $P$, the following abstract transition function is then implied by $\tilde{\omega}$:
\[
\textstyle
\abs{P}_{\tilde{\omega}}(\abs{s}' \given \abs{s},a) = \sum_{s \in \abs{s}} \tilde{\omega}(s,a) \sum_{s' \in \abs{s}'} P(s' \given s,a ).
\]
Note that $\tilde{\omega}$ depends on the dataset $\abs{\data}$ and is thus an empirical quantity used only for the theoretical analysis. Also, $\abs{P}_{\tilde{\omega}}$ depends on both $\tilde{\omega}$ and the ground MDP transition function $P$, which is unknown in RL settings.
We can, however, obtain a straightforward maximum likelihood estimate from the abstract dataset, given by
\begin{align}
\textstyle
    &\mle{\abs{P}}(\abs{s}' \given \abs{s},a) = \frac{\cnt_{\abs{\data}}(\abs{s}, a, \abs{s}')}{\cnt_{\abs{\data}}(\abs{s}, a)}, \quad
    \mle{\abs{R}}(\abs{s},a) = \frac{\acc_{\abs{\data}}(\abs{s},a)}{\cnt_{\abs{\data}}(\abs{s},a)}. \label{eq:mle:abs:mdp}
\end{align}

We can give a formal guarantee that the \emph{empirical} abstract transition function $\mle{\abs{P}}$ will be close to $\abs{P}_{\tilde{\omega}}$ with high probability.
A key observation from~\citet{DBLP:journals/tmlr/StarreLCO23} is that the random variables forming abstracted observations are neither independent nor identically distributed.
As such, standard concentration inequalities like Hoeffding's inequality~\citep{hoeffding1963probability} or the Weissman bound~\citep{weissman2003inequalities} may no longer be applied when working with abstracted observations.
Instead, they derive the following bound %
using a martingale difference sequence and the Hoeffding-Azuma lemma~\citep{hoeffding1963probability,azuma1967weighted}.
\begin{theorem}[\citealt{DBLP:journals/tmlr/StarreLCO23}]\label{thm:abstract:l1}
    If the agent has access to the abstraction function $\phi$ and uses it to collect data for  abstract state-action pairs $\tup{\abs{s},a}$ by acting in an MDP $M$  following an abstract policy $\abs{\pi}$, then, if we write $n = \cnt_{\abs{\data}}(\abs{s},a)$: 
    \[
    \Pr ( \norm{\tilde{\abs{P}}(\cdot \mid \abs{s}, a) - \abs{P}_{\mle{\omega}}(\cdot \mid \abs{s}, a) } \leq \epsilon  ) 
    \geq 1 - 2^{|\abs{S}|} e^{-\frac{1}{8} n \epsilon^2}.
    \]
\end{theorem}

\subsection*{SPIBB From Abstracted Observations}
We now detail our main contribution: 
we extend SPIBB to work on datasets consisting of abstracted observations.
In particular, we demonstrate how to achieve an \emph{end-to-end} $\zeta^*$-safe policy improvement on the underlying ground MDP.
In the following, let $M$ be an MDP, $\abs{M}$ an abstraction of $M$ with abstraction quality parameters $\eta_P$ and $\eta_R$.
Let $\abs{\pi}_B$ and $\abs{\pi}$ be memoryless policies on the abstract MDP $\abs{M}$, and assume access to an abstract dataset $\abs{\data}$.
We now formulate our goal:

\begin{problem}[SPI problem from abstracted observations]\label{problem:spi:abstract}
For an unknown ground MDP $M$, abstraction of known quality ${\eta_P, \eta_R}$, abstract behavior policy $\abs{\pi}_B$, confidence parameter $\delta$, and admissible performance loss $\zeta^*$, find an abstract policy $\abs{\pi}_I$ such that $\abs{\pi}_I$ is an optimal $\zeta^*$-safe policy improvement over $\abs{\pi}_B$ \emph{in the ground MDP} $M$. 
That is,
\[
    \Pr ( \rho(\abs{\pi}_I, M) \geq \rho(\abs{\pi}_B, M) - \zeta^*  ) \geq 1 - \delta.
\]
\end{problem}

We approach \Cref{problem:spi:abstract} in two steps.
We first give guarantees with respect to the implied abstract MDP through \Cref{thm:abstract:SPIBB}, and then derive the improvement guarantee for the ground MDP $M$, solving \Cref{problem:spi:abstract}.

Recall that from the abstract dataset $\abs{\data}$, we can construct a maximum likelihood estimate $\tilde{\abs{M}} = \tup{\abs{S}, \sinit, A, \mle{\abs{P}}, \mle{\abs{R}}, \gamma}$, which is in itself just a standard MDP.
Hence, SPIBB's constrained policy iteration may still be applied, but its theoretical analysis needs to be adapted since we are dealing with (non-Markovian) abstract states instead.
We only need to consider adaptations to (the proof of) \Cref{thm:standard:spibb}, which states that SPIBB guarantees a safe policy improvement.

\begin{theorem}[SPIBB on abstract MDPs]\label{thm:abstract:SPIBB}
Let $\mle{\abs{M}}$ be the abstract MLE-MDP estimated from $\abs{\data}$, and $\abs{M}_{\tilde{\omega}}$ be its implied abstract MDP.
Let $\abs{\Pi}_B$ be the set of policies that follow $\abs{\pi}_B$ for all state-action pairs $\tup{\abs{s},a} \in \abs{\cU}$. 
Then $\abs{\pi}_I$ is a $\abs{\zeta}$-approximate safe policy improvement over $\abs{\pi}_B$ with high probability $1-\delta$, \ie,
$
\Pr ( \rho(\abs{\pi}_I, \abs{M}_{\tilde{\omega}}) \geq \rho(\abs{\pi}_B, \abs{M}_{\tilde{\omega}}) - \abs{\zeta}   ) \geq 1 - \delta
$, where
\begin{align}
&\abs{\zeta} = \zetaepsilonboundabs + \perf(\abs{\pi}_B, \mle{\abs{M}}) - \perf(\abs{\pi}_I, \mle{\abs{M}}), \notag \\
&\text{with } \abs{\epsilon} = \epsilonnminabs. \label{eq:abstract:spibb:zeta}
\end{align}
\end{theorem}
The proof follows the same structure as \Cref{thm:standard:spibb}, but now using \Cref{thm:abstract:l1} instead of the standard Weissman bound~\citep{weissman2003inequalities}, 
and can be found in \Cref{appx:abspibb:proofs}.
The key difference with the original $\zeta$ in SPIBB is the factor $\nicefrac{8}{\Nwedge}$ instead of $\nicefrac{2}{\Nwedge}$, which is precisely due to the change in the underlying concentration inequality used.

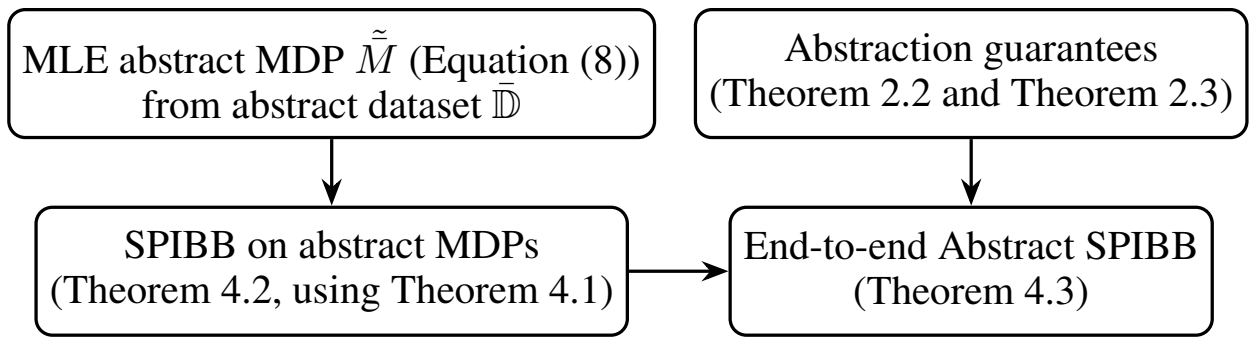
\begin{figure}[t]
    \centering
    \resizebox{\columnwidth}{!}{
    \begin{tikzpicture}[
squarenode/.style={rectangle, draw, rounded corners=4, thick, minimum size=5mm, minimum width=3.2cm, minimum height=1.1cm, align=center},
squarenodedashed/.style={rectangle, dashed, draw, rounded corners=4, thick, minimum size=5mm, minimum width=3.2cm, minimum height=0.8cm, align=center},
splitnode/.style={rectangle split,rectangle split parts=2, draw, rounded corners=4, thick, minimum size=5mm, minimum width=3.2cm, minimum height=0.8cm, align=center},
->/.style = {-Stealth,thick}%
]

\node[squarenode] at (0,1.7) (MLE) {MLE abstract MDP $\mle{\abs{M}}$ (\Cref{eq:mle:abs:mdp}) \\ from abstract dataset $\abs{\data}$};

\node[squarenode] at(0,0) (thm_abstract_spibb) {SPIBB on abstract MDPs \\ (\Cref{thm:abstract:SPIBB}, using \Cref{thm:abstract:l1})};

\node[squarenode] at(5.5,1.7) (abs_guarantees) {Abstraction guarantees \\ (\Cref{def:abstract:MDP} and \Cref{lemma:abstraction:performance:bound})};

\node[squarenode] at(5.5,0) (thm_result) {End-to-end Abstract SPIBB \\ (\Cref{thm:spibb:over:abstract})};

\draw[->] (MLE) -- (thm_abstract_spibb);
\draw[->] (thm_abstract_spibb) -- (thm_result);
\draw[->] (abs_guarantees) -- (thm_result);

\end{tikzpicture}
    }
    \caption{Outline of the proof structure for \Cref{thm:spibb:over:abstract}.}
    \label{fig:thm:end:to:end:proof:overview}
\end{figure}

Having shown how to achieve the desired SPI guarantee in abstract MDPs, we now show how to achieve an \emph{end-to-end SPI guarantee} for a standard MDP through an abstraction.
\begin{theorem}[End-to-end guarantee for abstract SPIBB]\label{thm:spibb:over:abstract}
    Let $M$ be an unknown MDP environment that is abstracted into an unknown abstract MDP $\abs{M}$, but with known abstraction parameters $\eta_P$ and $\eta_R$.
    Let $\abs{\pi}_B$ be the abstract behavior policy, $\abs{\data}$ an abstract dataset, and $\abs{\pi}_I$ be an improved abstract policy on $\abs{M}$ with admissible loss $\abs{\zeta}$ and high confidence $1-\delta$ such that \Cref{thm:abstract:SPIBB} holds.
    Then, with high confidence $1-\delta$ and admissible loss $\zeta^*$, we have the following improvement guarantee on the original MDP $M$:
    \[
        \Pr \left( \rho(\abs{\pi}_I, {M}) \geq \rho(\abs{\pi}_B, {M}) - \zeta^*   \right) \geq 1 - \delta,
    \]
    where $\zeta^* = \abs{\zeta} + 2\abs{\eta}$, with $\abs{\zeta}$ being the admissible loss from performing SPIBB on $\abs{M}$ as defined in \Cref{thm:abstract:SPIBB},~\Cref{eq:abstract:spibb:zeta}, 
    and $\abs{\eta}$ is the bound on the performance loss incurred from the abstraction from \Cref{lemma:abstraction:performance:bound},~\Cref{eq:abstraction:performance:bound}.
\end{theorem}
The proof of this theorem, along with $\zeta^*$ in its expanded form, can be found in \Cref{appx:abspibb:proofs} 
and follows from a combination of \Cref{thm:abstract:SPIBB} and \Cref{lemma:abstraction:performance:bound}, as outlined in \Cref{fig:thm:end:to:end:proof:overview}.
We incur an additional loss of $2\abs{\eta}$ as both $\abs{\pi}_B$ and $\abs{\pi}_I$ incur an abstraction error bounded by \Cref{lemma:abstraction:performance:bound}.

\begin{remark}\label{remark:abstract:policy:limitation}
    Both the behavior policy and the improved policy operate on the abstract state space.
    As such, bootstrapped policies on the ground state space may outperform all optimal abstract bootstrapped policies.
\end{remark}

\paragraph{Smaller admissible loss $\zeta$. }
The construction that limits the branching factor of~\citet{DBLP:conf/ijcai/WienhoftSSDB023} also applies to abstract MDPs, as it only introduces auxiliary states and does not influence the use of \Cref{thm:abstract:SPIBB}.
Hence, we have the following direct corollary.
\begin{corollary}\label{cor:spibb:over:abstract:2s}
    From \Cref{thm:spibb:over:abstract} it follows that with high confidence $1-\delta$ and admissible loss $\zeta^*_{2s}$, we also have the following improvement guarantee on the original MDP $M$:
    \[
        \Pr ( \rho(\abs{\pi}_I, {M}) \geq \rho(\abs{\pi}_B, {M}) - \zeta_{2s}^*   ) \geq 1 - \delta,
    \]
    where $\zeta_{2s}^* = \abs{\zeta}_{2s} + 2\abs{\eta}$, with $\abs{\zeta}_{2s}$ given by 
\begin{align}
&\abs{\zeta}_{2s} = \zetaepsilonboundabsts + \perf(\abs{\pi}_B, \mle{\abs{M}}) - \perf(\abs{\pi}_I, \mle{\abs{M}}), \notag \\
&\text{with } \abs{\epsilon}_{2s} = \epsilonnminabsts. \label{eq:abstract:spibb:zetats}
\end{align}
    
\end{corollary}
The proof of this corollary follows immediately from noting that any abstract MDP is itself also a regular MDP, and thus Theorem 3 of~\citet{DBLP:conf/ijcai/WienhoftSSDB023} can be applied.
The second technique, based on the inverse incomplete Beta function, does not apply.
It assumes the samples are \emph{i.i.d.}, which is not the case in the abstract setting.%

\paragraph{Contextualizing prior work.}
One prior extension of SPIBB is of particular interest in the light of abstraction.
~\citep{DBLP:conf/aaai/SimaoS023} extends SPIBB to operate in partially observable domains, \ie, POMDPs.
They apply SPIBB on finite-memory policies, 
assuming that the environment is bisimilar to a larger fully observable MDP.
That is, the POMDP is an \emph{exact} abstraction of a larger, yet still finite, fully observable MDP.
As a consequence, a certain memory size is sufficient to fully memorize the relevant behaviors of the environment.
Their empirical evaluation considered environments where their assumption did not hold, and hence, the abstraction was not exact, showing reliable improvements in the policies nonetheless.
The results in this paper shed light on why their approach was still reliable in practice, even when their theoretical guarantees were not met.
A precise analysis of their empirical results is out of reach at this moment, however, as it is unclear how to obtain the abstraction quality parameters $\eta_P$ and $\eta_R$ when abstracting infinite horizon POMDPs into finite MDPs.

\begin{figure*}[t]
    \centering
    \includegraphics[width=0.7\textwidth]{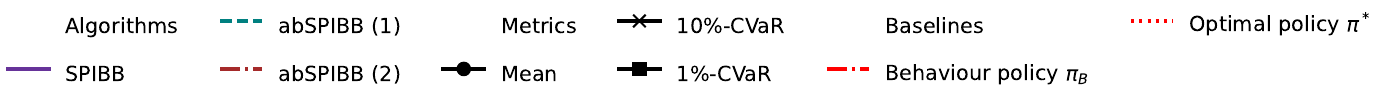}\\
    
    \begin{subfigure}{0.3\textwidth}
    \includegraphics[width=\textwidth]{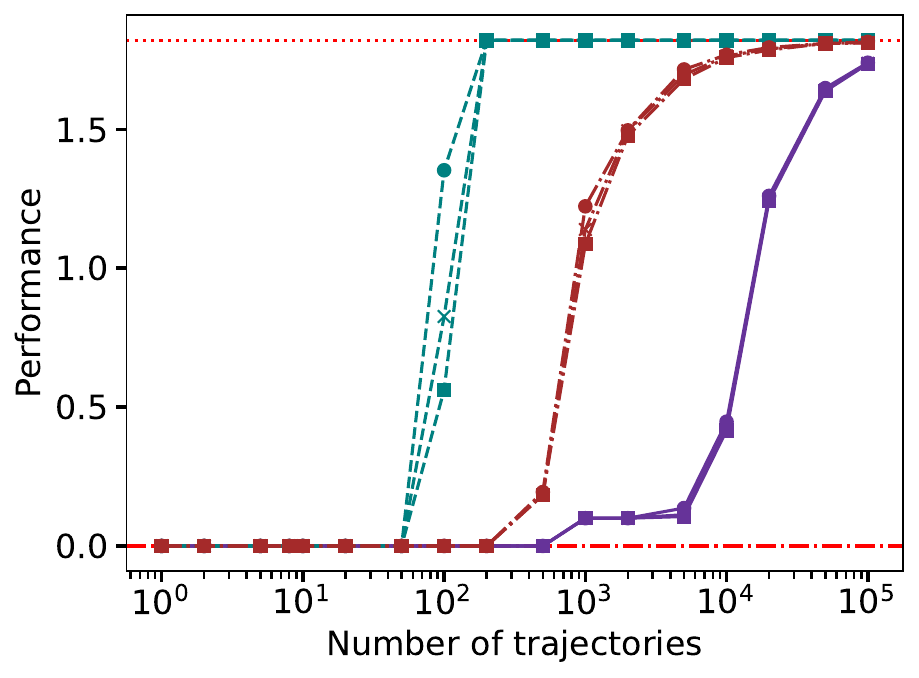}
        \caption{RPS (large), $\Nwedge=200$.}
        \label{fig:rps:a:200}
    \end{subfigure}
        \begin{subfigure}{0.3\textwidth}
    \includegraphics[width=\textwidth]{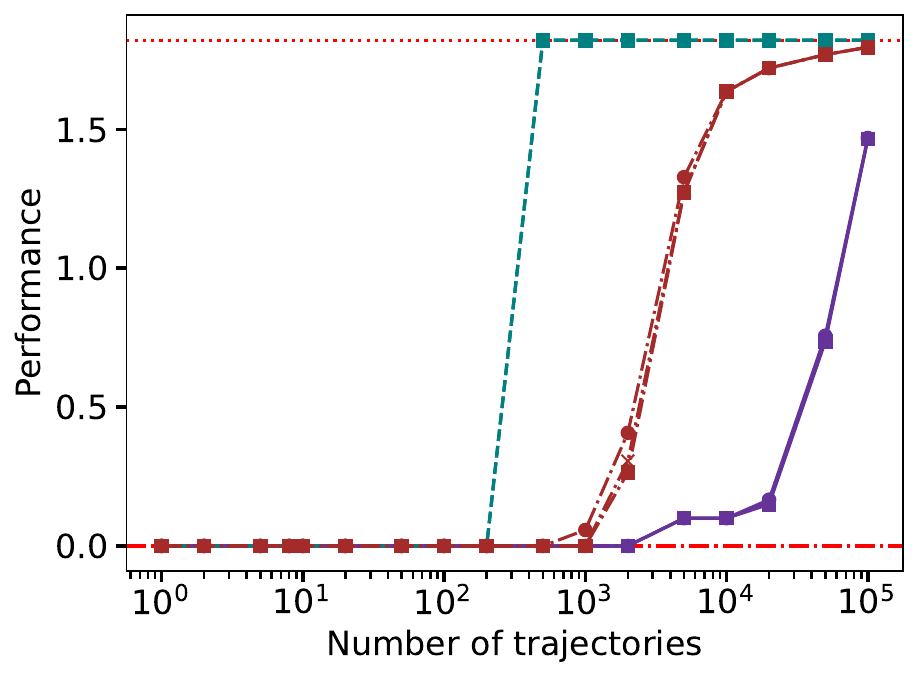}
        \caption{RPS (large), $\Nwedge=700$.}
        \label{fig:rps:a:700}
    \end{subfigure}
        \begin{subfigure}{0.3\textwidth}
    \includegraphics[width=\textwidth]{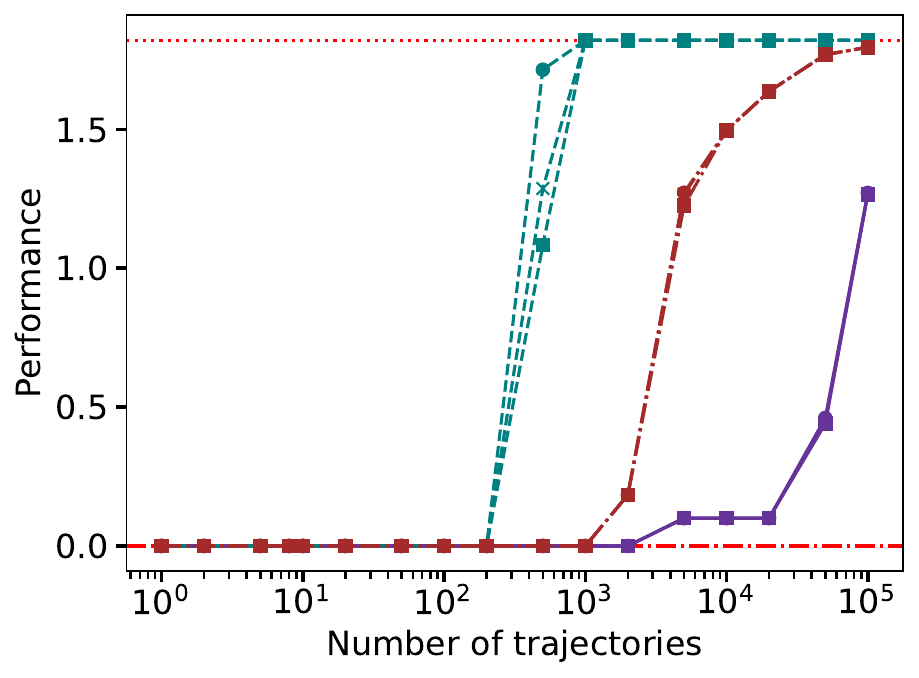}
        \caption{RPS (large), $\Nwedge=1000$.}
        \label{fig:rps:a:1000}
    \end{subfigure}

    \begin{subfigure}{0.3\textwidth}
    \includegraphics[width=\textwidth]{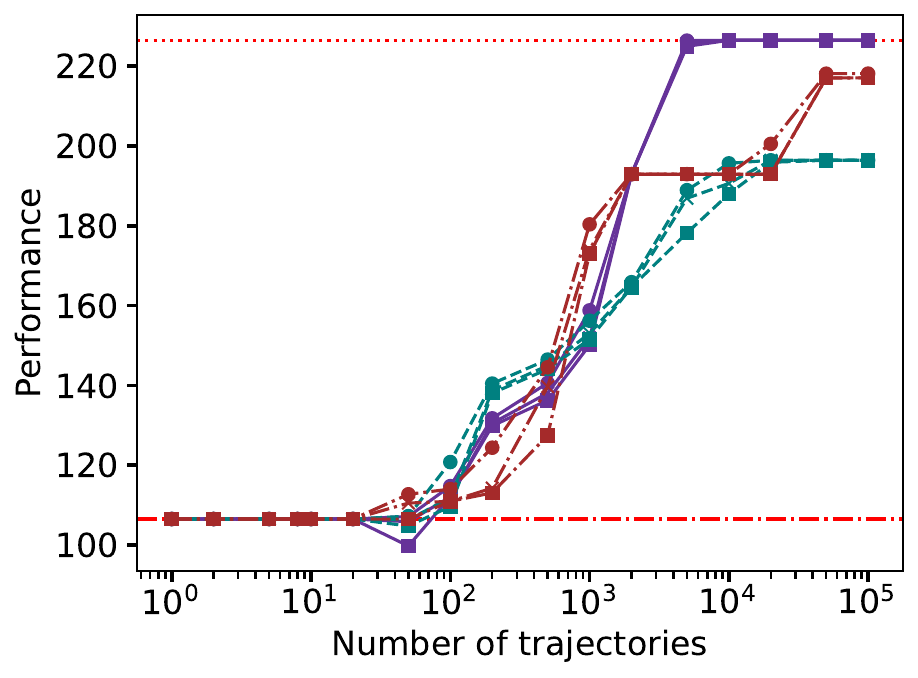}
        \caption{Waterfall (small), $\Nwedge=200$.}
        \label{fig:wf:s:200}
    \end{subfigure}
        \begin{subfigure}{0.3\textwidth}
        \includegraphics[width=\textwidth]{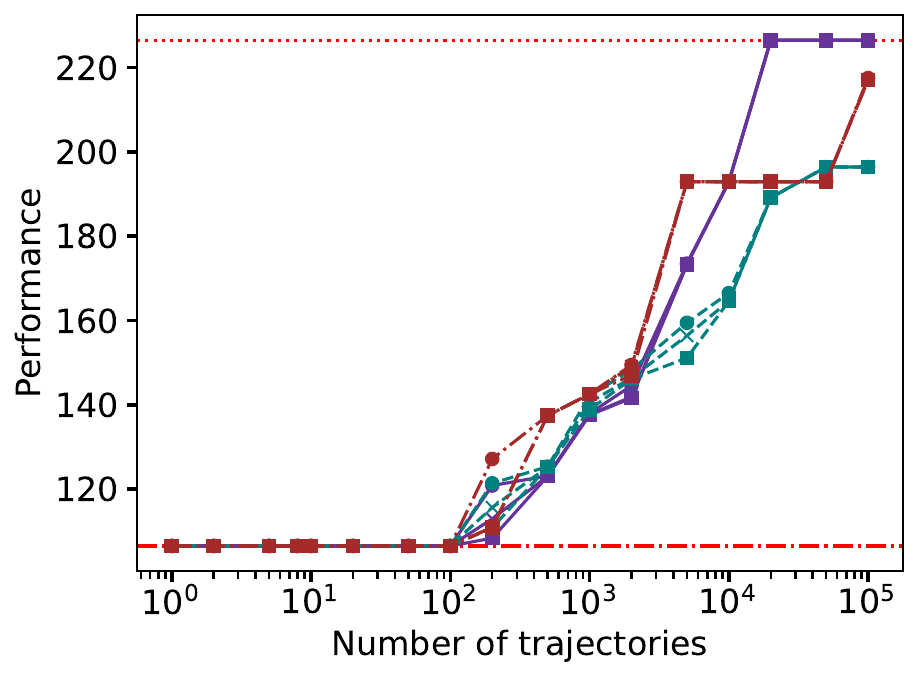}
        \caption{Waterfall (small), $\Nwedge=700$.}
        \label{fig:wf:s:700}
    \end{subfigure}
        \begin{subfigure}{0.3\textwidth}
        \includegraphics[width=\textwidth]{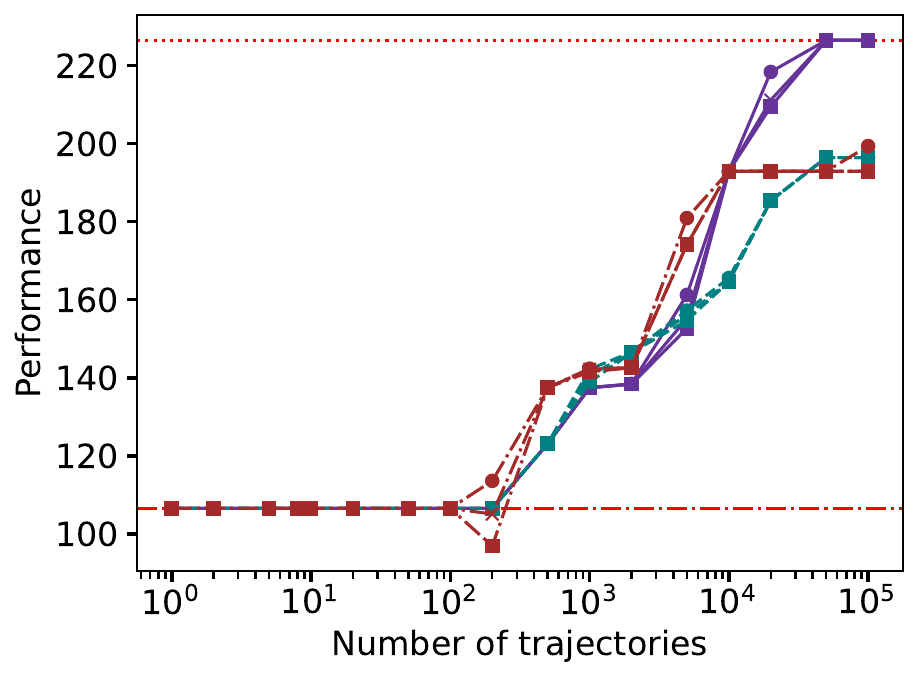}
        \caption{Waterfall (small), $\Nwedge=1000$.}
        \label{fig:wf:s:1000}
    \end{subfigure}
    
    \begin{subfigure}{0.3\textwidth}
    \includegraphics[width=\textwidth]{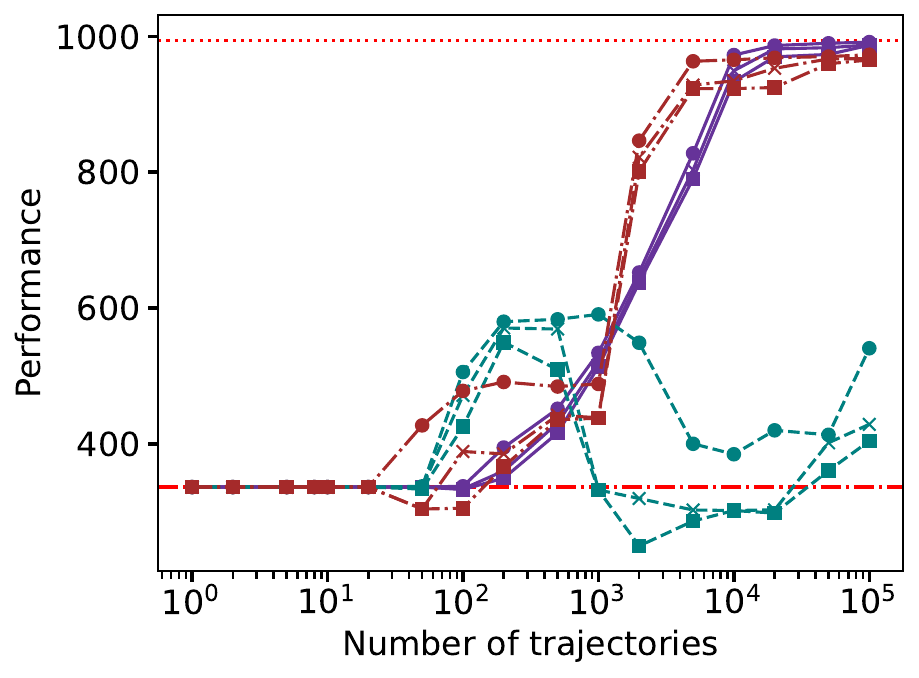}
        \caption{Waterfall (large), $\Nwedge=200$.}
        \label{fig:wf:b:200}
    \end{subfigure}
        \begin{subfigure}{0.3\textwidth}
        \includegraphics[width=\textwidth]{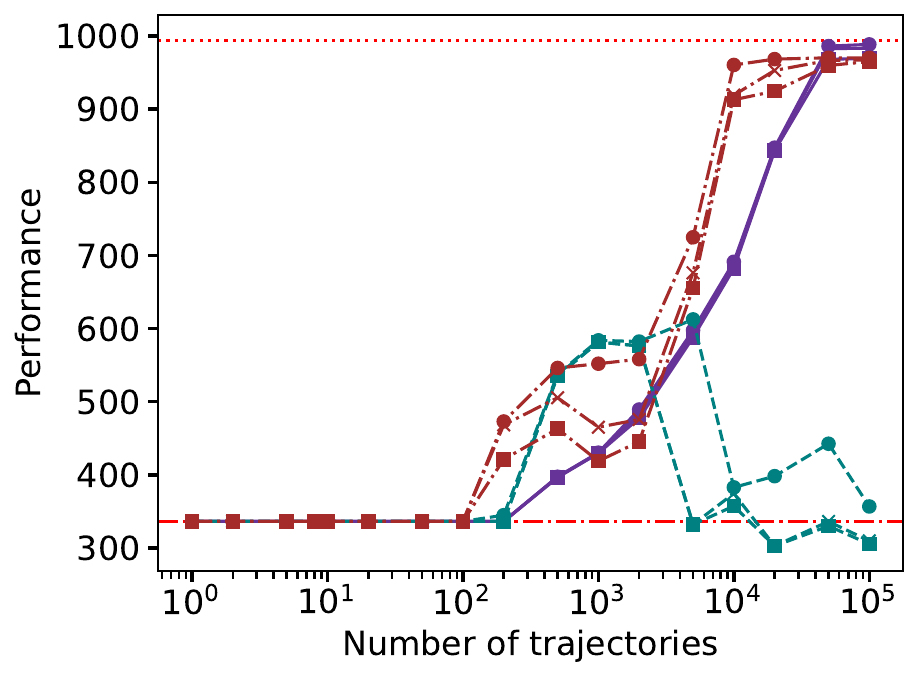}
        \caption{Waterfall (large), $\Nwedge=700$.}
        \label{fig:wf:b:700}
    \end{subfigure}
        \begin{subfigure}{0.3\textwidth}
        \includegraphics[width=\textwidth]{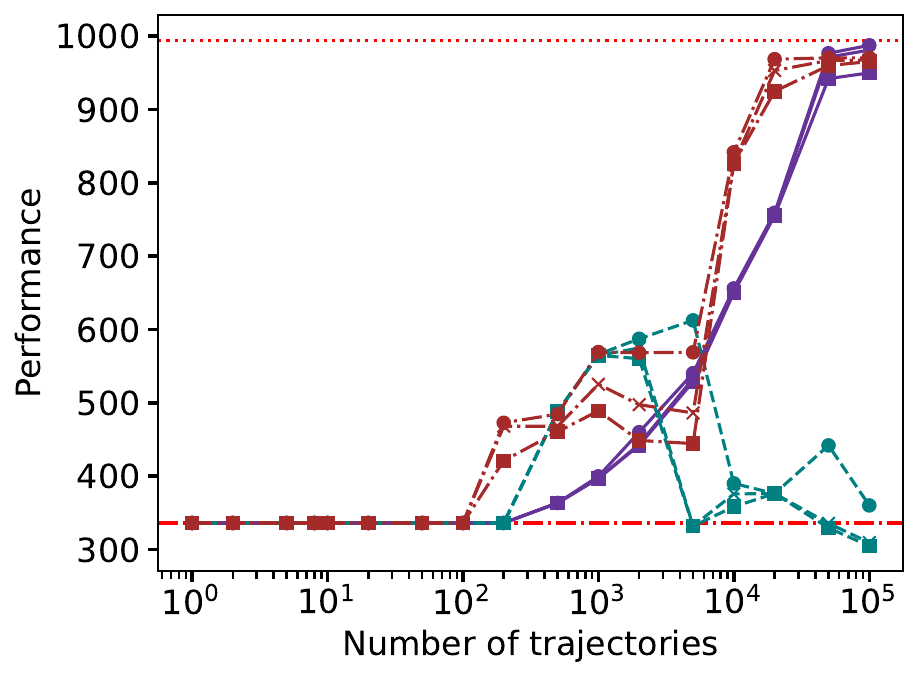}
        \caption{Waterfall (large), $\Nwedge=1000$.}
        \label{fig:wf:b:1000}
    \end{subfigure}
    \caption{Comparison of standard SPIBB with two abstractions on the RPS and Waterfall benchmarks for different $\Nwedge$.}
    \label{fig:ex:standard:benchmarks}
\end{figure*}

\section{Experimental Evaluation}\label{sec:experiments}

We design our empirical evaluation around the following three research questions:
\begin{questionenum}
\item \label{q:comparison} \textbf{Solution quality.} How does abstraction influence the performance of improved policies found by SPIBB?
\item \label{q:efficiency} \textbf{Data efficiency size.} Can abstraction make SPIBB more data efficient? 
\item \label{q:scale} \textbf{Scalability.} Can abstraction scale SPIBB to environments whose size was previously intractable?
\end{questionenum}
We first apply our method to standard benchmarks previously used to evaluate SPI(BB) approaches, then investigate scalability through a special case study.
The implementation is available at~\citep{experiments_zenodo}.

\subsection{Standard Guaranteed SPI Benchmarks}

We compare standard SPIBB from a dataset of ground state observations with two abstractions, denoted \emph{abSPIBB} (1) and (2).
We use two standard SPI benchmarks, \emph{Waterfall}~\citep{DBLP:conf/icann/HansU09,DBLP:conf/icaart/SchollDOU22}, in a small and larger variation, and \emph{Rock-Paper-Scissors (RPS)}, which comes in three sizes~\citep[][]{Engelen2025pSPIBB}.
As standard in SPIBB evaluations, we treat $\Nwedge$ as a hyperparameter and consider three values: $\Nwedge \in \{200,700,1000\}$.
We repeat each experiment $512$ times and report the mean performance of the computed policies, as well as their $10\%$ and $1\%$ Conditional Value at Risk~\citep[CVaR;][]{rockafellar2000optimization}.
All experiments were run on heterogeneous HPC clusters with nodes that each have $4$ Intel Xeon CPUs with clock speeds between $2.2\,$GHz and $2.7\,$GHz and $4\,$GB of RAM.

\emph{Waterfall} consists of a river flowing toward a waterfall, with the water's velocity and turbulence varying across the river. 
The agent's goal is to get as close to the waterfall as possible. 
Abstraction (1) merges states that have a similar distance to the waterfall.
Abstraction (2) merges states that have similar velocity and turbulence.
\emph{RPS} consists of different rounds of rock-paper-scissors. 
The opponent plays stochastically 
with a bias towards beating the previous action of the agent. 
The states are triples (round, score, previous action). 
Abstraction (1) merges states that share the same previous action, ignoring the round number and score. 
Abstraction (2) merges states that share the same previous action and score, only ignoring the round number.
The quality of the abstraction can be computed using linear real arithmetic,
which yields tighter bounds for abstraction (2) than for (1) for both models.
Full details are in \Cref{apx:ex:standard:benchmarks}.%

\paragraph{Results and discussion.}
The results can be found in \Cref{fig:ex:standard:benchmarks}.
Since the results obtained for the three variations of the RPS benchmark are very similar, we only show the first variation here and include the other two in \Cref{apx:ex:standard:benchmarks}.
From the results on RPS (\Cref{fig:rps:a:200,fig:rps:a:700,fig:rps:a:1000}) we observe that using a suitable abstraction can significantly improve the data efficiency of SPIBB, yielding improved policies for datasets about two orders of magnitude smaller compared to standard SPIBB.
We also note that the coarser abstraction (1) allows SPIBB to make improvements earlier than the finer abstraction (2), since the $\Nwedge$ threshold is satisfied earlier due to the abstraction clustering more states together.
From the results on the Waterfall models, however, we note that the quality of the abstraction can have significant effects. 
On the small Waterfall (\Cref{fig:wf:s:200,fig:wf:s:700,fig:wf:s:1000}), both abstractions do not increase the data efficiency, and the abstract policies fail to attain the optimum of standard SPIBB, due to the abstract policy space being a subset of all policies (recall \Cref{remark:abstract:policy:limitation}).
The results on the large Waterfall model show that abstraction (2) slightly improves data efficiency while achieving almost the same optimal performance as standard SPIBB.
Yet, abstraction (1) completely fails to improve the policy over the behavior policy (note that, theoretically, the improvement guarantee is satisfied for the given value of $\Nwedge$).
These results show that the quality of the abstraction is vital for obtaining reliable improvements in practice.

\subsection{COVID-19 Management Case Study}
To investigate the scalability enabled through abstraction, we apply SPIBB on an abstraction of an epidemiological model of the COVID-19 pandemic in Belgium~\citep{BECovidEpidemics2021,DBLP:journals/eswa/ReymondHWRARHMHNL24}.
Interventions, \eg, closing schools or workplaces, may lead to a change in transmissions. 
A (negative) reward is obtained for each infection or hospitalization, combined with the social costs of reducing education, work, or leisure.
Following the intuition that we want to \emph{flatten the curve}, optimizing the discounted reward is meant to result in
limiting the number of infections and deaths while taking into account the reduction in social contact.

We emphasize the size of this compartmental model.
The susceptible population
is $m=11,476,272$ (approximately the population of Belgium in 2020).
Each individual can be assigned to  \emph{compartments} describing their state with respect to the pathogen and their age group, %
yielding a rough bound on the number of states in the environment: $|S| < 910^{m}$.
It should be clear that, even with small values of $\Nwedge$ and large amounts of data, no interesting fraction of transitions would be sampled sufficiently many times for SPIBB to be effective. Moreover, tabular policy iteration is intractable on such large state spaces.
We thus combine similar compartments and scale down the population to obtain an abstracted state space bounded by $|S| < 99^{8}$ (see \Cref{apx:ex:covid}).%

The behavior policy selects actions uniformly at random.
We set $\Nmin = 35$, as this value is (a) small enough to allow SPIBB to improve based on the datasets we generate, yet (b) sufficiently large to ensure empirically safe improvements~\citep{DBLP:conf/ijcai/WienhoftSSDB023}.
We generate eight datasets from different seeds as follows.
We simulate the environment for $30$k trajectories.
We additionally sample each action of the $1000$ most frequent states $50$ times, yielding a dataset of  $1,\!180,\!000$ transitions per seed.
We limit abSPIBB to at most $50$ policy-improvement steps. 
In practice, only $3$ to $5$ improvement steps were applied before convergence. 
The performance of both the baseline and the improved policy is evaluated empirically across $100$ trajectories.

\begin{figure}[t]
    \centering
    \hfill
    \includegraphics[width=0.45\linewidth]{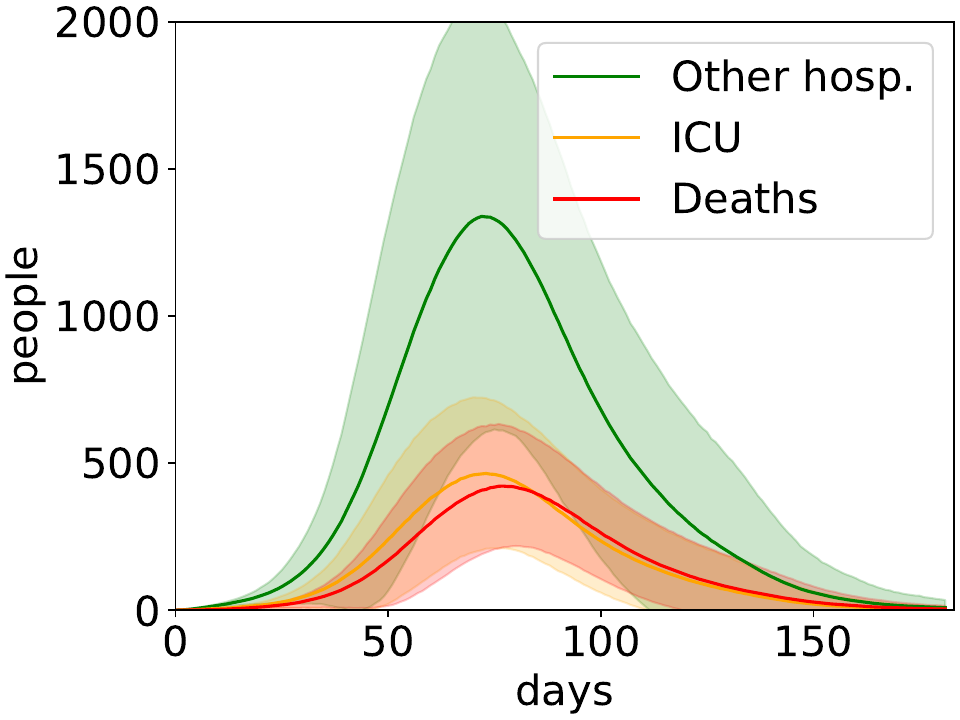}
    \includegraphics[width=0.45\linewidth]{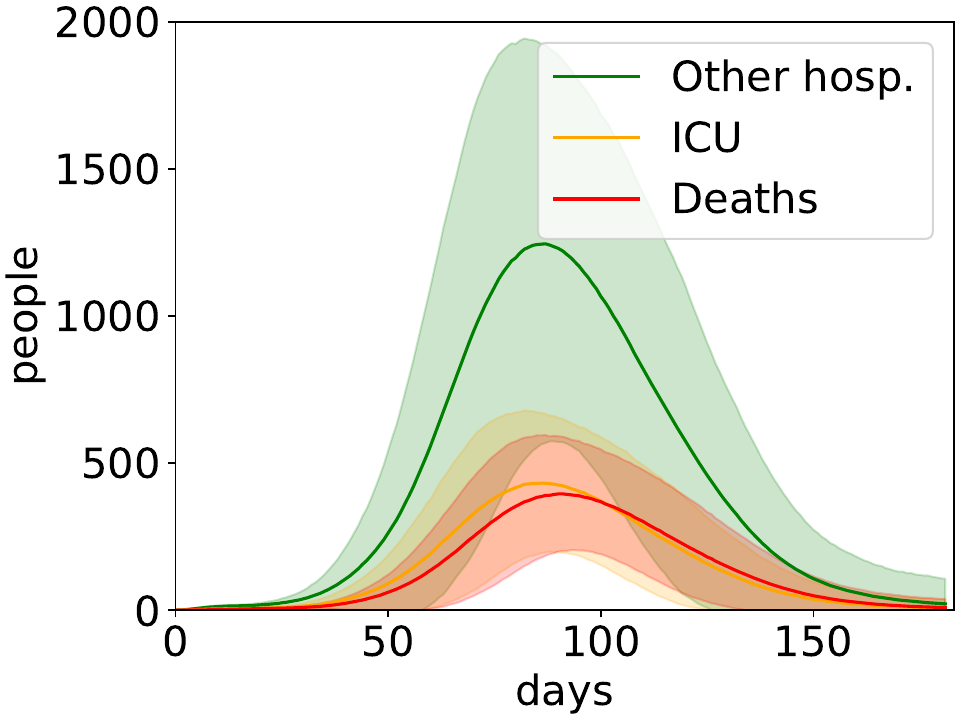}
    \hfill
    \caption{%
    The random policy (left) versus abSPIBB (right).}
    \label{fig:random:versus:abspibb}
\end{figure}

\begin{table}[t]
    \small
    \centering
    \begin{tabular}{l|cc}
    \toprule
        Policies & Max Avg. Deaths ($+\sigma$) & Peak day ($+\sigma$) \\
    \midrule
        Random (mean) & 424.89 (637.76) & 77.5 (74.625)  \\
        abSPIBB (mean) & \textbf{399.92} (\textbf{606.34})  & \textbf{91.13} (\textbf{86.38}) \\     
    \bottomrule
    \end{tabular}
    \caption{Comparison of the highest number of deaths (lower is better) and on what day the peak occurs (later is better) of \Cref{fig:random:versus:abspibb}. Value plus standard deviation between parentheses.
    }
    \label{tab:epi-improved-pos}
\end{table}

\paragraph{Results and discussion.}
\Cref{fig:random:versus:abspibb} and \Cref{tab:epi-improved-pos} summarize the mean performance of the random baseline and the improved policy found through abSPIBB across four different seeds (\ie, four different datasets).
We see that the improved policy (abSPIBB) leads to fewer deaths on average and shifts the peak of the pandemic by almost $15$ days, giving governments more time to prepare.
These results also highlight that abstraction makes tabular RL methods such as SPIBB feasible
in large-scale environments.
Besides the random baseline, we also use proximal policy optimization (PPO) from Stable-Baselines3~\citep{DBLP:journals/jmlr/RaffinHGKED21}.
PPO yields a near-optimal behavior policy, leaving no room for SPIBB to improve. 
We emphasize that this experiment is included only for reference, since obtaining a behavior policy via an online RL algorithm is fundamentally inconsistent with the offline RL setting. 
Training such a policy requires access to the environment or a simulator, neither of which is available in the SPI setting. Nevertheless, we include a comparison to PPO in the complete evaluation in \Cref{apx:ex:covid}.%

\section{Related Work}\label{sec:related:work}

The abstraction quality assumed in \Cref{lemma:abstraction:performance:bound},
is a form of \emph{global bounds}, as they hold \emph{under all policies}.
These global bounds are a standard assumption in many works that employ abstraction in MDPs~\citep{DBLP:conf/uai/DeanGL97,DBLP:journals/tmlr/StarreLCO23,DBLP:conf/icml/AbelHL16,DBLP:conf/isaim/LiWL06}.
In contrast, local bounds, \ie, bounding the distance under a fixed policy, have successfully been employed in deep RL settings~\citep{DBLP:conf/aaai/DelgrangeN022,DBLP:conf/iclr/DelgrangeN023}, but are less general.
For an overview of abstraction and the key challenges involved in (model-based) RL settings, we refer to~\citep{DBLP:conf/bnaic/StarreLO22}. 

The scalability and data efficiency of SPI has also been studied extensively.
Besides the work of~\citet{DBLP:conf/ijcai/WienhoftSSDB023} already mentioned, 
~\citep{DBLP:conf/aaai/SimaoS19,DBLP:conf/ijcai/SimaoS19} investigate factored state representations, while in~\citep{Engelen2025pSPIBB} parametric dependencies are exploited, all to further improve data efficiency.
Orthogonally,~\citet{DBLP:conf/icml/Castellini0ZSFS23,DBLP:journals/jair/BianchiCZSSF25} consider the \emph{computational} efficiency of SPIBB by replacing its policy iteration scheme with Monte Carlo tree search.

\section{Conclusion}\label{sec:conclusion}

We introduced the first SPI for abstracted datasets that satisfies probabilistic correctness guarantees. 
Abstractions of sufficient quality improve data efficiency for SPI, effectively enabling the computation of improved policies on smaller datasets and large-scale environments.
Our experimental evaluation highlights how abstraction can be used to apply SPI to a real-world epidemiological model.

\section*{Acknowledgments}
Thanks to Wim Vanroose for his input on sparse linear algebra solvers, and to the anonymous reviewers for their feedback. Guillermo P\'{e}rez, Kasper Engelen and Marnix Suilen were supported by the Belgian FWO-FNRS ``SynthEx'' (G0AH524N) project, Marnix Suilen was also supported by the Belgian FWO Junior Postdoctoral Fellowship ``IDEAS in POMDPs'' (12ALH27N), and
Nils Jansen by the ERC Starting Grant ``DEUCE''
(101077178).

\bibliography{bibliography}

\clearpage
\newpage
\onecolumn
\appendix

\section{Proofs for Standard SPIBB (Section 3)}
\label{appx:spibb:proofs}

In this section, we prove the main theorem of SPIBB (\Cref{thm:standard:spibb}) again, but this time avoiding the use of semi-MDPs as used in the original proof by \citet{DBLP:conf/icml/LarocheTC19}.

Given an MDP $M = \tup{S, s_\iota,A,P,R,\gamma }$, behavior policy $\pib$, and unknown state-action pairs $\cU$, we define the bootstrapped MDP $\tup{S_B, s_\iota, A_B, P_B, R_B, \Gamma_B}$, that chooses an action with probability $\pib(a \given s)$ in state $s$ when $\tup{s,a} \in \cU$, as follows:

\begin{definition}\label{def:bootstrapped:mdp}
For an MDP $M = \tup{S,\sinit,A,P,R,\gamma}$, behavior policy $\pib$, and uncertainty set $\cU$, we define the bootstrapped MDP 
    $M_{B} = \tup{S_B,s_\iota,A_B,P_B,R_B,\Gamma}$ with
    \begin{itemize}
        \item $S_B = S \cup \Sboot =  \{\sboot \mid s \in S\} \cup \Sfree = \{\sfree \mid s \in S\}$.
        \item $A_B = A \cup \{\tau\}$.
        \item 
        We transform the MDP such that after each state $s \in S$, a single, silent action $\tau$ occurs with transitions to intermediate states $\Sboot$ and $\Sfree$, essentially `stuttering' the model.
        Given uncertain state-action pairs $\cU$, we define the bootstrapped and free actions at a state $s$ as
        \begin{align*}
        &\Afree(s) = \{a \in A \mid \tup{s,a} \notin \cU\},\\
        &\Aboot(s) = \{a \in A \mid \tup{s,a} \in \cU\}.
        \end{align*}

        From $\Sboot$, again only a silent action is possible, with transitions to the successor states of the bootstrapped actions.
        From $\Sfree$, the non-bootstrapped actions are available.
        That is, for each state $s \in S$, we have the following transitions to either $\Sboot$ or $\Sfree$:
        \begin{align*}
        &P_B(\sboot \given s, \tau ) = \sum_{a \in \Aboot(s)} \pib(a \given s), 
        \\
        &P_B(\sfree \given s, \tau) = 1 - \sum_{a \in \Aboot(s)} \pib(a \given s),  
        \\
        &\forall a \in A \colon P_B(\sboot \given s, a) = 0, \\
        &\forall a \in A \colon P_B(\sfree \given s, a) = 0.
        \end{align*}
        From $\Sboot$ and $\Sfree$ we then have the following transitions to successor states $s' \in S$:
        \begin{align*}
        &P_B(s' \given \sboot, \tau) = \sum_{a \in \Aboot(s)} P(s' \given s, a),\\
        &\forall a \in A \colon P_B(s' \given \sboot, a)  = 0,\\
        &\forall a \in \Afree(s) \colon P_B(s' \given \sfree, a) = P(s' \given s, a), \\
        &\forall a \in \{\tau\} \cup \Aboot(s) \colon P_B(s' \given \sfree, a) = 0.
        \end{align*}
        \item Rewards shift to the free and bootstrapped states:
        \begin{align*}
            &\forall a \in A_B \colon R_B(s,a) = 0, \\
            &\forall a \in \Afree(s) \notin \cU \colon R_B(\sfree, a) = R(s,a),\\
            &\forall a \in A_B \setminus \Afree(s) \colon R_B(\sfree, a) = 0,\\
            &R_B(\sboot, \tau) = \sum_{a \in \Aboot} R(s,a),\\
            &\forall a \in A \colon R_B(\sboot,a) = 0.
        \end{align*}
        \item Finally, we have the state-dependent discount factor $\Gamma \colon S \to [0,1]$, such that 
        \[
        \Gamma(s) = \begin{cases}
            1 & s \in S, \\
            \gamma & s \in \Sfree \cup \Sboot.
        \end{cases}
        \]
    \end{itemize}
\end{definition}
The size increase of $M_B$ compared to $M$ is $3|S|$ and $|A|+1$. 
Note, however, that the number of enabled actions is still bounded by $|A|$ and the number of successor states of any state-action pair by $|S|$. 
Hence, in terms of connectivity, $M_B$ equals $M$.

\begin{theorem}[Correctness]\label{thm:bootstrapped:correctness}
    Optimizing a policy $\pi$ on a bootstrapped MDP $M_B$ converges to a policy $\pi^* \in \Pi_B$.
\end{theorem}
\begin{proof}
    Convergence: $M_B$ is an MDP with state-dependent discount factors $0$ and $\gamma$. 
    Since we have $0 \leq \gamma < 1$, the Bellman equation for maximizing the discounted reward in this MDP is still a contraction mapping, ensuring convergence. 
    
    Correctness: By construction, any policy computed on $M_B$ can only choose an action at a state that is non-bootstrapped.
    With probability $\sum_{a \in \Afree} \pib(a \given s)$ that action gets chosen, while with probability $\sum_{a \in \Aboot, s' \in S} \pib(a \given s) \cdot P(s' \given s, a)$ the successor state of bootstrapped actions is determined, ensuring $\pi^* \in \Pi_B$. 
\end{proof}

\begin{lemma}[PAC guarantee on bootstrapped MLE-MDP]\label{lemma:bootstrapped:pac}
Consider the environment's bootstrapped MDP $M_B$ and its maximum likelihood estimate $\mlemdp_B$ from the dataset.
If in every state-action pair we have 
\[
\sqrt{\frac{2}{\cnt_{\data}(s,a)} \log \frac{|S_B||A_B|2^{|S_B|}}{\delta}} \leq \epsilon,
\]
then with high probability $1-\delta$ we have
\begin{align*}
&\forall \tup{s,a} \in S_B \times A_B \colon 
\norm{P_B(s,a) - \mle{P}_B(s,a)} \leq \epsilon, \quad \text{ and } \quad |R_B(s,a) - \mle{R}_B(s,a)| \leq \epsilon \Rmax.
\end{align*}
\end{lemma}
\begin{proof}
        The proof follows that of Proposition 9 of~\citet{DBLP:conf/nips/GhavamzadehPC16}, which we include here for completeness.
    By the Weissman bound~\citep{weissman2003inequalities}, we have that for each state-action pair $\tup{{s},a} \in {S_B} \times A_B$ with $m = \cnt_{{\data}}({s},a)$
    \[
    \Pr( \norm{P_B(\cdot \given {s}, a) - \mle{{P}}_B(\cdot \given {s}, a)} \geq \epsilon ) \leq (2^{|{S_B}| - 2}) \exp(-\frac{1}{2}\cnt_{{\data}}({s}, a) \epsilon^2).
    \]
    Using $\epsilon = e({s},a)$, we rewrite
    \begin{align*}
        &\Pr \left( \norm{P_B(\cdot \given {s}, a) - \mle{{P}}_B(\cdot \given {s}, a)} \geq \sqrt{\frac{2}{\cnt_{{\data}}({s}, a)} \log \frac{|{S_B}||A_B|2^{|{S_B}|}}{\delta}} \right) \\
        &\qquad \leq (2^{|{S_B}|} - 2) \exp \left(-\frac{1}{2}\cnt_{{\data}}({s}, a) \frac{2}{\cnt_{{\data}}({s}, a)} \log \frac{|{S_B}||A_B|2^{|{S_B}|}}{\delta} \right) \\
        & \qquad = (2^{|{S_B}|} - 2) \exp \left(- \log \frac{|{S_B}||A_B|2^{|{S_B}|}}{\delta} \right) \\
        & \qquad \leq 2^{|{S_B}|} \exp \left(- \log \frac{|{S_B}||A_B|2^{|{S_B}|}}{\delta} \right) \\
        & \qquad = \frac{\delta}{|{S_B}||A_B|}.
    \end{align*}
    Since this holds for each $\tup{{s}, a} \in {S_B} \times A_B$, we sum over all state-action pairs to obtain that 
    \begin{equation}\label{eq:appx:spibb:prob:bounded}
    \forall \tup{s,a} \in S_B \times A_B \colon 
    \Pr( \norm{P_B(\cdot \given s, a) - \mle{P}_B(\cdot \given s, a)  } \geq e(s,a) ) \leq \delta.
    \end{equation}
    The reward function is known to be deterministic and bounded. 
    Hence, when estimating the rewards, we either estimate the reward precisely, \ie, $\mle{R}_B(s,a) = R_B(s,a)$ for all state-action pairs such that $\cnt_{\data}(s,a) > 0$.
    Only when a state-action pair has not been sampled at all, the estimated rewards deviate and are set to $0$.
    From \Cref{eq:appx:spibb:prob:bounded} it then follows that we also have 
    \[
    \forall \tup{s,a} \in S_B \times A_B \colon \Pr(|R_B(s,a) - \mle{R}_B(s,a)| \geq e(s,a)\Rmax) \leq \delta.
    \]
    The desired result follows.
\end{proof}

We may tighten the bound assumed in \Cref{lemma:bootstrapped:pac} to the same bound used in the original SPIBB proof of~\citet{DBLP:conf/icml/LarocheTC19} as follows.
\begin{corollary}\label{cor:bootstrapped:pac:tight}
If in every state-action pair we have
\[
\sqrt{\frac{2}{\cnt_{\data}(s,a)} \log \frac{|S_B||A_B|2^{|S_B|}}{\delta}} \leq \epsilon,
\]
then we also have
\[
\sqrt{\frac{2}{\cnt_{\data}(s,a)} \log \frac{2|S||A|2^{|S|}}{\delta}} \leq \epsilon,
\]
and with high probability $1-\delta$ we have
\begin{align*}
&\forall \tup{s,a} \in S_B \times A_B \colon
\norm{P_B(s,a) - \mle{P}_B(s,a)} \leq \epsilon, \quad \text{ and } \quad
|R_B(s,a) - \mle{R}_B(s,a)| \leq \epsilon \Rmax.
\end{align*}
\end{corollary}
\begin{proof}
First, we note from the construction of the bootstrapped MDP, we have the following state and action space sizes: $|S_B| = 3|S|$ and $|A_B| = |A|+1$.

In the bootstrapped MDP $M_B$, each state has at most $|A|$ actions, as all actions may be free at a state $s \in \Sfree$, and $\tau$ is only used in the original states $s \in S$. Hence, we may instead of introducing a fresh action $\tau$ reuse one of the actions $a \in A$ without further consequence.

Similarly, the number of successor states at each state-action pair in $M_B$ remains bounded by $|S|$.

Finally, at every state $s \in S$, the transition function is fully determined by the behavior policy $\pib$, which is known. 
Hence, the true bootstrapped MDP $M_B$ and its MLE $\mle{M}_B$ coincide at states $s \in S$, thus there is no uncertainty in estimating the transitions of these states.
The union bound used in the last step of the proof of \Cref{lemma:bootstrapped:pac} thus only needs to sum over $\Sboot \cup \Sfree$, instead of over all states $|S_B|$.

Together, these observations yield the stated tighter bound, which is also equal to the bound in the original SPIBB proof.
\end{proof}

There is a well-known simulation lemma~\citep[see, \eg, ][]{DBLP:journals/jcss/StrehlL08,DBLP:journals/ml/KearnsS02}, which states that two MDPs that are close in terms of transition and reward functions also have a bound on the difference between their Q-values under any policy.
Recently, a tighter version of this simulation lemma was published~\citep{DBLP:conf/rlc/LobelP24}, which we will use in our proofs.
Note that any reward function mapping to $[-\Rmax,\Rmax]$, as we have, can be shifted and rescaled into one mapping to $[0,1]$ as follows.
Let $\hat{R} \colon S \times A \to [0,1]$ be the scaled reward function, defined by
\[
\hat{R}(s,a) = \frac{R(s,a) + \Rmax}{2\Rmax}.
\]

\begin{lemma}[Improved simulation lemma~\citep{DBLP:conf/rlc/LobelP24}]\label{lemma:bootstrapped:simulation:lemma:tight}
    For two MDPs $M_i = \tup{S, \sinit, A, P_i, \hat{R}_i, \gamma}$, $i \in \{1,2\}$, with rewards in range $[0,1]$, such that for all $s \in S, \pi \in \Pi \colon \norm{P_1^\pi(s) - P_2^\pi(s)} \leq \epsilon_P$ and $\norm{\hat{R}_1^\pi - \hat{R}_2^\pi}{\infty} \leq \epsilon_R$, where $P_i^\pi$ and $\hat{R}_i^\pi$ are the transition matrix and reward vector of MDP $M_i$ under policy $\pi$, defined by
    \[
    P_i^\pi(s,s') = \sum_{a \in A} \pi(a \given s) P_i(s' \given s ,a), \quad R_i^\pi(s) = \sum_{a \in A} \pi(a \given s) R(s,a).  
    \]
    Then, 
    under all memoryless policies $\pi$ we have the following bound on the difference in state-values $V$ under $\pi$:
    \[
    \forall s \in S, \pi \in \Pi \colon |V_1^{\pi}(s) - V_2^{\pi}(s)| \leq \frac{1}{1-\gamma} - \frac{1-\epsilon_R}{1-\gamma(1-\nicefrac{\epsilon_P}{2})}.
    \]
    For two bootstrapped MDPs with rewards in range $[0,1]$, the same result directly applies.
\end{lemma}
\noindent
We now translate \Cref{lemma:bootstrapped:simulation:lemma:tight} to our setting.
\begin{corollary}\label{cor:bootstrapped:simulation:lemma:tight}
    For two MDPs $M_i = \tup{S, \sinit, A, P_1, R_1, \gamma}$, $i \in \{1,2\}$, such that for all $\tup{s,a} \in S \times A \colon \norm{P_1(s,a) - P_2(s,a)} \leq \epsilon$ and $|R_1(s,a) - R_2(s,a)| \leq \epsilon \Rmax$, under all memoryless policies $\pi$ we have the following bound on the difference in state-values $V$:
    \[
    \forall s \in S, \pi \in \Pi  \colon |V_1^{\pi}(s) - V_2^{\pi}(s)| \leq 2\Rmax \left( \frac{1}{1-\gamma} - \frac{1-\nicefrac{\epsilon}{2}}{1-\gamma(1-\nicefrac{\epsilon}{2})} \right) = \Delta.
    \]
    For two bootstrapped MDPs, the same bound follows immediately.
\end{corollary}
\begin{proof}
    For any memoryless randomized policy $\pi \colon S \to \cD(A)$ and state $s \in S$, we derive the following using the standard axioms on norms:
    \begin{align*}
        \forall s \in S, \pi \in \Pi \colon \norm{P_1^\pi(s) - P_2^\pi(s)} &= \norm{ \sum_{a \in A} \pi(a \given s) \Big( P_1(s,a) - P_2(s,a) \Big) }{1} \\
        & \leq \sum_{a \in A} \norm{\pi(a \given s) \Big( P_1(s,a) - P_2(s,a) \Big)}{1} \\
        & = \sum_{a \in A} \pi(a \given s) \norm{ P_1(s,a) - P_2(s,a) } \\
        & \leq \sum_{a \in A} \pi(a \given s) \epsilon = \epsilon.
    \end{align*}
    Similarly, for any memoryless randomized policy $\pi$, we also have
    \begin{align*}
        \forall \pi \in \Pi \colon \norm{R_1^\pi - R_2^\pi}{\infty} &= \norm{\sum_{a \in A} \pi(a \given \cdot) \Big( R_1(\cdot,a) - R_2(\cdot,a) \Big)}{\infty} \\
        & = \max_{s \in S} (|\sum_{a \in A} \pi(a \given s) \Big(R_1(s,a) - R_2(s,a) \Big)|) \\
        & \leq \max_{s \in S} (\sum_{a \in A} |\pi(a \given s) (R_1(s,a) - R_2(s,a))|) \\
        & = \max_{s \in S} (\sum_{a \in A}  |\pi(a \given s)| |R_1(s,a) - R_2(s,a)|) \\
                & = \max_{s \in S} (\sum_{a \in A}  \pi(a \given s) |R_1(s,a) - R_2(s,a)|) \\
                & \leq \max_{s \in S, a \in A} (1 |R_1(s,a) - R_2(s,a)|) \leq \epsilon \Rmax.
    \end{align*}
    Thus, we can apply \Cref{lemma:bootstrapped:simulation:lemma:tight} with $\epsilon_P = \epsilon$ and $\epsilon_R = \nicefrac{\epsilon}{2}$ to two (bootstrapped) MDPs in our setting, and then rescale the resulting value bound by $2\Rmax$.
\end{proof}
\noindent
Using \Cref{cor:bootstrapped:simulation:lemma:tight}, we can complete our updated correctness proof for SPIBB.
\begin{lemma}[]\label{lemma:performance:bound:qvalues}
    Let $M_B$ be the bootstrapped environment MDP and $\mlemdp_B$ be its bootstrapped MLE-MDP.
    Let $\pi$ be an arbitrary policy, and $\pii^*$ be an optimal policy for $M$ constrained to follow the behavior policy $\pib$ in uncertain state-action pairs.
    That is, $\pii^*$ is an optimal policy resulting from the constrained policy iteration algorithm \Cref{eq:spibb:policy:iter}.
    Then, with high probability $1-\delta$ the difference in performance between $\pii$ and $\pi$ on $M$ is bounded by
    \[
    \perf(\pii^*,M_B) - \perf(\pi,M_B) \geq \perf(\pii,\mlemdp_B) - \perf(\pi, \mlemdp_B) - 
    2\Delta
    \]
\end{lemma}

\begin{proof}
The proof unfolds the definition of the performance and applies \Cref{cor:bootstrapped:simulation:lemma:tight}.
    \begin{align*}
        |\perf(\pii^*,M_B) - \perf(\pii^*, \mlemdp_B)| = |V_{M_B}^{\pii^*}(\sinit) - V_{\mlemdp_B}^{\pii^*}(\sinit)|
        \leq
        \Delta
    \end{align*}
Similarly, we also have
    \begin{align*}
        |\perf(\pi,M_B) - \perf(\pi, \mlemdp_B)| = |V_{M_B}^{\pi}(\sinit) - V_{\mlemdp_B}^{\pi}| 
        \leq \Delta
    \end{align*}
Combining the above, we derive the stated bound:
    \[
    \perf(\pii^*,M) - \perf(\pi,M) \geq \perf(\pii,\mlemdp) - \perf(\pi, \mlemdp) - 
    2\Delta
    \]
\end{proof}

We now prove \Cref{thm:standard:spibb} from the main text.
\begin{theorem}[SPI guarantee]\label{thm:SPIBB}
    Let $M$ be an MDP environment, $\pib$ a behavior policy, and $\pii$ be an optimal policy that follows $\pib$ for state-action pairs in $\cU$.
    Then $\pii$ is a $\zeta$-safe policy improvement over $\pib$ with high probability $1-\delta$, where
    \[
    \zeta = %
    2\Delta
    - \perf(\pii,\mlemdp) + \perf(\pib,\mlemdp).
    \]
\end{theorem}

\begin{proof}
    Naturally, $\pib$ satisfies the constraint of following $\pib$ in uncertain state-action pairs, so \Cref{lemma:performance:bound:qvalues} can be applied.
    It follows that we have
    \[
    \perf(\pii,M) - \perf(\pi,M) \geq \perf(\pii,\mlemdp) - \perf(\pi, \mlemdp) - %
    2\Delta
    \]
    Using $\Delta = \Deltafull$, we obtain
    \begin{align*}
    &\zeta = \zetaepsilonbound +  
    \perf(\pib,\mlemdp) - \perf(\pii,\mlemdp), \text{ with } \epsilon = \epsilonnmin,
    \end{align*}
    where $\Nwedge$ is the hyperparameter controlling the number of samples required at each state-action pair.
\end{proof}

\section{Proofs for SPIBB from Abstracted Observations (Section 4)}\label{appx:abspibb:proofs}

In this section, we prove \Cref{thm:abstract:SPIBB,thm:spibb:over:abstract}.

\subsection{Proof \Cref{thm:abstract:SPIBB}}

The proof of \Cref{thm:abstract:SPIBB} is identical to the proof for \Cref{thm:standard:spibb}, except for that we need to replace \Cref{lemma:bootstrapped:pac} with the following lemma.

\begin{lemma}
    Let $\cM(\mle{\abs{M}},e)$ be the set of abstract MDPs close to the abstract MLE-MDP $\mle{\abs{M}}$\footnote{Such a set of MDPs is also known as a robust MDP with an $L_1$ uncertainty set, see~\citep{DBLP:journals/jcss/StrehlL08,DBLP:conf/birthday/SuilenBB0025}.}, such that
    \[
    \norm{{\abs{P}}(\cdot \given \abs{s},a) - \mle{\abs{P}}(\cdot \given \abs{s}, a)}{1} \leq e(\abs{s},a) \quad \text{and} \quad 
    |\mle{\abs{R}}(\abs{s},a) - \abs{R}(\abs{s},a)| \leq e(\abs{s},a)\cdot \Rmax,
    \]
    and 
    \[
    e(\abs{s}, a) = \sqrt{\frac{8}{\cnt_{\abs{\data}}(\abs{s}, a)} \log \frac{|\abs{S}||A|2^{|\abs{S}|}}{\delta}}.
    \]
    Then with probability greater than or equal to $1-\delta$, the implied abstract MDP $\abs{M}_{\mle{\omega}} = \tup{\abs{S}, \sinit, A, \abs{P}_{\mle{\omega}}, \abs{R}_{\mle{\omega}}, \gamma}$ lies within the set of MDPs, \ie, $\abs{M} \in \cM(\mle{\abs{M}},e)$.
\end{lemma}
\begin{proof}
    From \Cref{thm:abstract:l1} we have that for each abstract state-action pair $\tup{\abs{s},a} \in \abs{S} \times A$ with $n = \cnt_{\abs{\data}}(\abs{s},a)$
    \[
    \Pr( \norm{\abs{P}_{\mle{\omega}}(\cdot \given \abs{s}, a) - \mle{\abs{P}}(\cdot \given \abs{s}, a)}{1} \geq \epsilon ) \leq  2^{|\abs{S}|} \exp \left(-\frac{1}{8}\cnt_{\abs{\data}}(\abs{s}, a) \epsilon^2 \right).
    \]
    Using $\epsilon = e(\abs{s},a)$, we rewrite
    \begin{align*}
        &\Pr \left( \norm{\abs{P}_{\mle{\omega}}(\cdot \given \abs{s}, a) - \mle{\abs{P}}(\cdot \given \abs{s}, a)}{1} \geq \sqrt{\frac{8}{\cnt_{\abs{\data}}(\abs{s}, a)} \log \frac{|\abs{S}||A|2^{|\abs{S}|}}{\delta}} \right) \\
        &\qquad \leq 2^{|\abs{S}|} \exp \left(-\frac{1}{8}\cnt_{\abs{\data}}(\abs{s}, a) \frac{8}{\cnt_{\abs{\data}}(\abs{s}, a)} \log \frac{|\abs{S}||A|2^{|\abs{S}|}}{\delta} \right) \\
        & \qquad = 2^{|\abs{S}|} \exp \left(- \log \frac{|\abs{S}||A|2^{|\abs{S}|}}{\delta} \right) \\
        & \qquad = \frac{\delta}{|\abs{S}||A|}.
    \end{align*}
    Following the same reasoning as in the proof of \Cref{lemma:bootstrapped:pac}, we obtain
    \begin{align*}
        \forall \tup{\abs{s},a} \in \abs{S} \times A \colon & \Pr(\norm{\abs{P}_{\mle{\omega}}(\cdot \given \abs{s}, a) - \mle{\abs{P}}(\cdot \given \abs{s}, a)  }{1} \geq e(\abs{s},a)) \leq \delta, \\
        & \Pr(|\abs{R}(\abs{s},a) - \mle{\abs{R}}(\abs{s},a) | > e(\abs{s},a) \Rmax) \leq \delta
    \end{align*}
    and thus we have that with high probability $1-\delta$ the implied abstract MDP is close to the abstract MLE-MDP: $\abs{M}_{\mle{\omega}} \in \cM(\mle{\abs{M}},e)$.
\end{proof}

\subsection{Proof \Cref{thm:spibb:over:abstract}}

\begin{proof}
    Assume that $\abs{\pi}_I$ is a $\zeta$-safe policy improvement over $\abs{\pi}_B$ in the implied abstract MDP $\abs{M}_{\mle{\omega}}$.
    That is, following \Cref{thm:abstract:SPIBB},
    \[
     \rho(\abs{\pi}_I, \abs{M}_{\mle{\omega}}) \geq \rho(\abs{\pi}_B, \abs{M}_{\mle{\omega}}) -  \zeta \quad \implies \quad \rho(\abs{\pi}_I, \abs{M}_{\mle{\omega}}) - \rho(\abs{\pi}_B, \abs{M}_{\mle{\omega}}) \geq  - \zeta.
    \]
    
    From \Cref{lemma:abstraction:performance:bound}, we have the following bound on abstract values of an arbitrary abstract policy $\abs{\pi}$ by:
    \begin{equation}
    \label{eq:abs:bound:abstract:policy}
        |\rho(\abs{\pi}, M) - \rho(\abs{\pi}, \abs{M}) | \leq  
        \frac{\eta_R}{1-\gamma} + \frac{\gamma \eta_P |\abs{S}| \Rmax}{(1-\gamma)^2} = \abs{\eta}.
    \end{equation}
    For ease of reading, we write $\abs{\eta}$ for the right hand side of the inequality \Cref{eq:abs:bound:abstract:policy}.
    We have the following general inequality for absolute values:
    \begin{align*}
    &|x - y| \leq c \implies -c \leq x - y \leq c,
    \end{align*}
    and thus
    \begin{equation}\label{eq:abstract:performance:bound}
        \rho(\abs{\pi}, M) - \rho(\abs{\pi}, \abs{M})  \geq  
        -\frac{\eta_R}{1-\gamma} - \frac{\gamma \eta_P |\abs{S}| \Rmax}{(1-\gamma)^2} = -\abs{\eta}.
    \end{equation}
    Applying \Cref{eq:abstract:performance:bound} on both the improved policy and behavior policy yields the following two inequalities:
    \begin{align*}
        &\rho(\abs{\pi}_I, M) \geq \rho(\abs{\pi}_I, \abs{M}_{\mle{\omega}}) - \abs{\eta}, \\
        &\rho(\abs{\pi}_B, M) \geq \rho(\abs{\pi}_B, \abs{M}_{\mle{\omega}}) - \abs{\eta}.
    \end{align*}
    We then rewrite
    \begin{align*}
        &\rho(\abs{\pi}_I, \abs{M}_{\mle{\omega}}) \geq \rho(\abs{\pi}_B, \abs{M}_{\mle{\omega}}) - \zeta \\
        &\implies \rho(\abs{\pi}_I, {M}) \geq \rho(\abs{\pi}_B, \abs{M}_{\mle{\omega}}) - \zeta - \abs{\eta} \\
        &\implies \rho(\abs{\pi}_I, {M}) \geq \rho(\abs{\pi}_B, {M}) - \zeta - \abs{\eta} - \abs{\eta} \\
        &\implies \rho(\abs{\pi}_I, {M}) \geq \rho(\abs{\pi}_B, {M}) - \zeta - 2\abs{\eta}\\
        &\implies \rho(\abs{\pi}_I, {M}) \geq \rho(\abs{\pi}_B, {M}) - \zeta^*.
    \end{align*}
    Hence, we have with high probability $1-\delta$ that $\abs{\pi}_I$ is a $\zeta^*$-safe policy improvement over $\abs{\pi}_B$ on the ground MDP $M$, where
    \begin{align*}
    \zeta^* &= \zeta +2\abs{\eta} = 
    \zetaepsilonboundabs
    - \rho(\abs{\pi}_I, \mle{\abs{M}}) + \rho(\abs{\pi}_B, \mle{\abs{M}})  + \frac{2 \eta_R}{1-\gamma} + \frac{2 \gamma \eta_P |\abs{S}| \Rmax}{(1-\gamma)^2},
    \end{align*}
    with $\abs{\epsilon} = \epsilonnminabs$
\end{proof}

\subsection{Proof \Cref{cor:spibb:over:abstract:2s}}

Assume \Cref{thm:spibb:over:abstract} holds.
Then, with high confidence $1-\delta$ and admissible loss $\zeta^*$, we also have the following improvement guarantee on the original MDP $M$:
\[
        \Pr ( \rho(\abs{\pi}_I, {M}) \geq \rho(\abs{\pi}_B, {M}) - \zeta_{2s}^*   ) \geq 1 - \delta,
\]
where $\zeta_{2s}^* = \abs{\zeta}_{2s} + 2\abs{\eta}$, with $\zeta_{2s}$ given analogously to \Cref{eq:zeta:2s}, except with a factor $\nicefrac{8}{\Nwedge}$ in the square root instead of $\nicefrac{2}{\Nwedge}$, \ie,
\[
\zeta_{2s}^* = \zetaepsilonboundabsts
+ \frac{2 \eta_R}{1-\gamma}  + \frac{2 \gamma \eta_P |\abs{S}| \Rmax}{(1-\gamma)^2}  - \rho(\abs{\pi}_I, \mle{\abs{M}}) + \rho(\abs{\pi}_B, \mle{\abs{M}}),
\]
with $\abs{\epsilon}_{2s} = \epsilonnminabsts$.
\begin{proof}
The corollary follows directly from applying Theorem 3 of~\citep{DBLP:conf/ijcai/WienhoftSSDB023}, together with \Cref{thm:abstract:l1} instead of the standard Weissman bound as also done in the proof of \Cref{thm:spibb:over:abstract}.
\end{proof}
\section{Computing the Abstraction Quality}\label{appx:abspibb:bounds_checker}

The quality of an abstraction is measured by the bounds $\eta_P$ and $\eta_R$, as given in \Cref{lemma:abstraction:performance:bound}.
In practice, these bounds need to be computed for a given ground MDP and an abstraction.
We design the following procedure that iteratively finds tighter values for $\eta_P$ and $\eta_R$ for a given MDP and abstraction function under an (approximately) worst-case weighing function.

Consider an MDP with states $S$ and actions $A$, and consider a set of abstract states $\abs{S}$. As a slight abuse of notation, we will consider abstract states to be sets of states, such that $\abs{s} \subseteq S$ for all  $\abs{s} \in \abs{S}$. 
Let $\omega = (\omega_{s,a})_{s \in S, a \in A}$ be variables that encode the weighing function, such that $\omega(s,a) = \omega_{s,a}$. 
Whether the safety guarantees from \cref{lemma:abstraction:performance:bound} are violated can be written as a logical query
\[
\exists \omega : F(S, \abs{S}, A, \eta_P, \eta_R),
\]
which asks whether there exists a weighing function $\omega$ for which the bounds do not hold for some action $a$, abstract states $\abs{s}$ and $\abs{s}'$ and concrete state $s \in \abs{s}$.

The logical formula $F$ can be written as 
\begin{align}
F &= F_1 \land F_2, \text{where} \\
F_1 &= \underbrace{\sum_{x \in \abs{s}} \omega(x,a) = 1 \land \bigwedge_{x \in \abs{s}} \omega(s,a) \geq 0}_{\text{$\omega$ forms a valid weighing function}} \\
F_2 &= \bigvee_{\abs{s}, \abs{s}', a, s \in \abs{s}} F_3 \lor F_4, \text{ where } \\
F_3 &= \underbrace{\Bigg\lvert \sum_{x \in \abs{s}} \omega_{x,a} \sum_{y \in \abs{s}'} P( y \mid x, a ) - \sum_{y \in \abs{s}'} P(y \mid s, a) \Bigg\rvert > \eta_P}_{\text{Bound on the transition function difference is violated}} \\
F_4 &= \underbrace{\Bigg\lvert \sum_{x \in \abs{s}} \omega_{x,a}R(x,a) - R(s,a) \Bigg\rvert > \eta_R}_{\text{Bound on the reward function difference is violated}}
\end{align}

Note that bounds on an absolute value $\lvert x \rvert > \eta$ can be re-written as $(x > \eta) \lor (-x > \eta)$.
Minimizing the quantities $\eta_P$ and $\eta_R$ can be done through binary search, iteratively choosing smaller $\eta_P$ and $\eta_R$, starting from $\eta_P = 1$ and $\eta_R = 2\Rmax$. 
At each iteration of this procedure, the logical query can be decided using an SMT-solver that supports linear real arithmetic (LRA), such as the Z3 solver~\citep{DBLP:conf/tacas/MouraB08}.

\section{Full Experimental Evaluation}\label{apx:experiments}
In this appendix, we detail our full experimental evaluation.
Just as in the main text, we split the evaluation between standard benchmarks and the COVID-19 case study.

\subsection{Standard Benchmarks}\label{apx:ex:standard:benchmarks}

\subsection*{Environments and Their Abstractions}

We provide detailed descriptions of the standard benchmarks and the abstractions we use.

\paragraph{Rock-paper-scissors (RPS).} We use the RPS benchmark from~\citep{Engelen2025pSPIBB}, modified into three different sizes: large, medium, and small. 
The large variant is the original model and consists of $20$ rounds of rock-paper-scissors. 
The medium and small versions consist of $5$ and $3$ rounds, respectively. 
In each round, the agent chooses one of three actions: rock, paper, and scissors. 
The opponent is a stochastic player modeled by the environment, stochastically choosing three outcomes: rock, paper, and scissors. 
The rewards of the three outcomes are determined by which actions dominate one another. 
The outcome probabilities are biased towards the outcome (rock, paper, or scissors) that beats the action of the agent in the previous round. 
The agent can win the game by exploiting this bias to predict what move the stochastic opponent will play next.

\paragraph{Waterfall model.} The waterfall benchmark from~\citep{DBLP:conf/icann/HansU09} was similarly modified into an original, small, variant, and a new, larger, variant. 
The small variant consists of a $5 \times 5$ grid, resulting in $25$ states. 
The larger variant was extended into a $15 \times 15$ grid, resulting in $225$ states. The benchmark consists of a river moving towards a waterfall. 
The left side of the river has high velocity, but low stochasticity, while the right side of the river has low velocity, but is highly stochastic. The agent floats on this river and can choose one of five actions (stay, left, right, go against the flow, or follow the flow) to prevent falling into the waterfall. 
Higher rewards are obtained by staying as close as possible to the waterfall without falling in.

\paragraph{RPS abstractions.} For the RPS benchmarks, we developed two abstractions. A coarse one (1) and a finer one (2). 
Abstraction (1) consists of merging all states that have the same previous action. 
In abstraction (2), all states that have the same previous action and the same score are merged. 
Note that the states in the original RPS benchmark are tuples of (score, previous action, round). 
In both abstractions, the round numbers are thus ignored, leading to generalization across rounds.

\paragraph{Waterfall abstractions.} For the Waterfall benchmarks, we developed the following two abstractions. 
In the first abstraction, we merge states that (a) have identical velocity and turbulence and (b) share a similar distance to the waterfall. 
We thus abstract the distance to the waterfall, while leaving the velocity and turbulence unchanged. 
In the second abstraction, we merged states that (a) have identical distance to the waterfall and (b) have similar velocities and turbulence. 
In that case, we abstract the velocity and turbulence, leaving the distance to the waterfall unchanged.

For each abstraction, we computed the quality bounds $\eta_P \in [0, 1]$ and $\eta_R \in [0, \Rmax]$ via the logical encodings as described in \Cref{appx:abspibb:bounds_checker}.
The quality of each abstraction can be seen in \Cref{tab:abstractions}, while
\Cref{tab:benchmarks} below lists all benchmarks, their sources, and sizes.

\begin{table}[t]
    \centering
    \begin{tabular}{ll|ccc}
    \toprule
        Benchmark & source & traj. length & $|S|$ & $|A|$ \\
    \midrule
        RPS (large) & \cite{Engelen2025pSPIBB} & 22 & 1321 & 3 \\
        RPS (medium) & this paper & 7 & 106 & 3 \\
        RPS (small) & this paper & 5 & 46 & 3 \\
        Waterfall (large) & this paper & 100 & 225 & 5 \\
        Waterfall (small) & \cite{DBLP:conf/icann/HansU09} & 50 & 25 & 5 \\
    \bottomrule
    \end{tabular}
    \caption{Sizes and trajectory lengths for each benchmark.}
    \label{tab:benchmarks}
\end{table}

\begin{table}[t]
    \centering
    \begin{tabular}{l|rrr}
    \toprule
        Benchmark & $\eta_P$ & $\eta_R$ & $\Rmax$\\
    \midrule
        RPS abs. (1) & $1.0$ & $\approx 0.00078$ & 0.1 \\
        RPS abs. (2) & $\approx 0.4$ & $\approx 0.00078$ & 0.1 \\ 
        Waterfall large abs. (1) & $1.0$ & $\approx 13.74$ & $\approx 13.71$ \\
        Waterfall large abs. (2)   & $\approx 0.71$ & $\approx 5$ & $\approx 13.71$ \\
        Waterfall small abs. (1)  & $\approx 0.91$ & $\approx 3$ & $3.36\dots$ \\
        Waterfall small abs. (2)  & $\approx 0.57$ & $\approx 0.79$ & $3.36\dots$ \\
    \bottomrule
    \end{tabular}
    \caption{The quality bounds for each abstraction.}
    \label{tab:abstractions}
\end{table}

\subsection*{Setup}

The setup of the experimental evaluation is as follows.

\paragraph{Behavior policy.} 
We use a uniformly random policy as the behavior policy. 
This policy samples trajectories of the specified length in \Cref{tab:benchmarks} for each environment, generating datasets of a desired size.
These datasets are then abstracted using the abstraction function $\phi$ of the given environment with its specified abstraction, yielding a dataset of abstracted observations.

\paragraph{Infrastructure.} 
We repeat each experiment for $512$ seeds. 
Multiple values for $\Nwedge$ were used with $\Nwedge \in \{200,700,1000\}$. 
The discount factor was $0.99$ for all environments. 
All experiments were run on heterogeneous HPC clusters with nodes that each have 4 Intel Xeon CPUs with clock speeds between $2.2\,$GHz and $2.7\,$GHz and $4\,$GB. The experiments were split across 8 such nodes per benchmark.

\subsection*{Results}

\begin{figure*}[t]
    \centering
    \includegraphics[width=0.7\textwidth]{figures/legend.pdf}\\
    \begin{subfigure}{0.32\textwidth}
    \includegraphics[width=\textwidth]{figures/rps_a_200_511_cvar.pdf}
        \caption{RPS (large), $\Nwedge=200$.}
        \label{fig:apx:rps:a:200}
    \end{subfigure}
        \begin{subfigure}{0.32\textwidth}
    \includegraphics[width=\textwidth]{figures/rps_a_700_511_cvar.pdf}
        \caption{RPS (large), $\Nwedge=700$.}
        \label{fig:apx:rps:a:700}
    \end{subfigure}
        \begin{subfigure}{0.32\textwidth}
    \includegraphics[width=\textwidth]{figures/rps_a_1000_511_cvar.pdf}
        \caption{RPS (large), $\Nwedge=1000$.}
        \label{fig:apx:rps:a:1000}
    \end{subfigure}

    \begin{subfigure}{0.32\textwidth}
    \includegraphics[width=\textwidth]{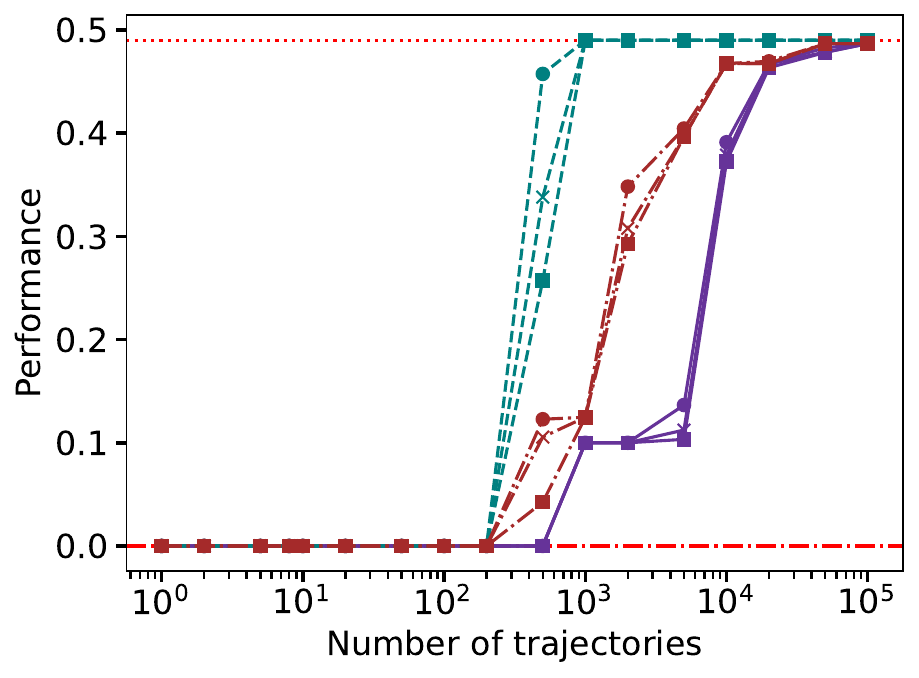}
        \caption{RPS (medium), $\Nwedge=200$.}
        \label{fig:apx:rps:b:200}
    \end{subfigure}
        \begin{subfigure}{0.32\textwidth}
    \includegraphics[width=\textwidth]{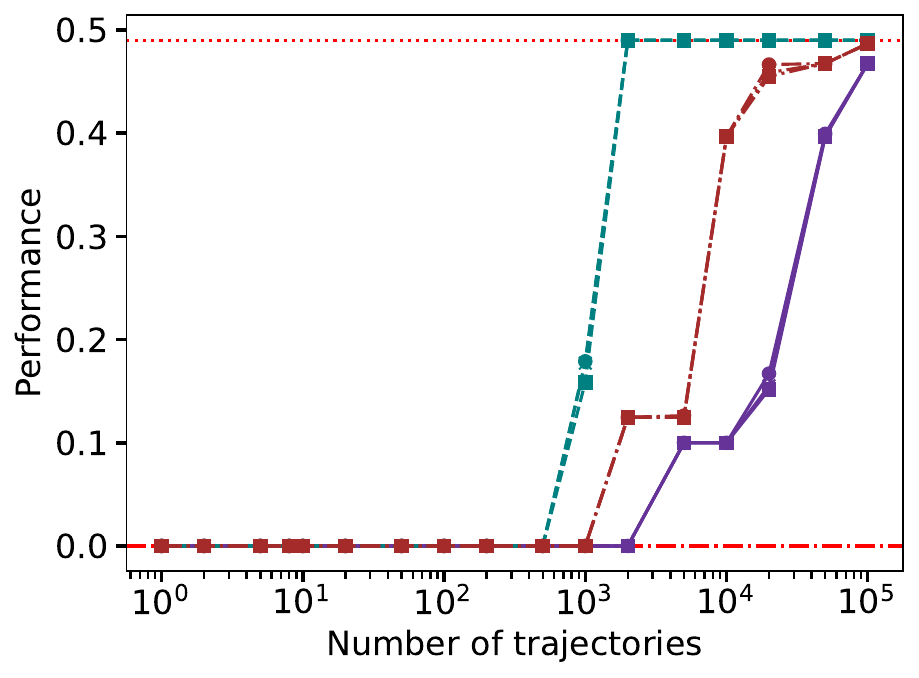}
        \caption{RPS (medium), $\Nwedge=700$.}
        \label{fig:apx:rps:b:700}
    \end{subfigure}
        \begin{subfigure}{0.32\textwidth}
    \includegraphics[width=\textwidth]{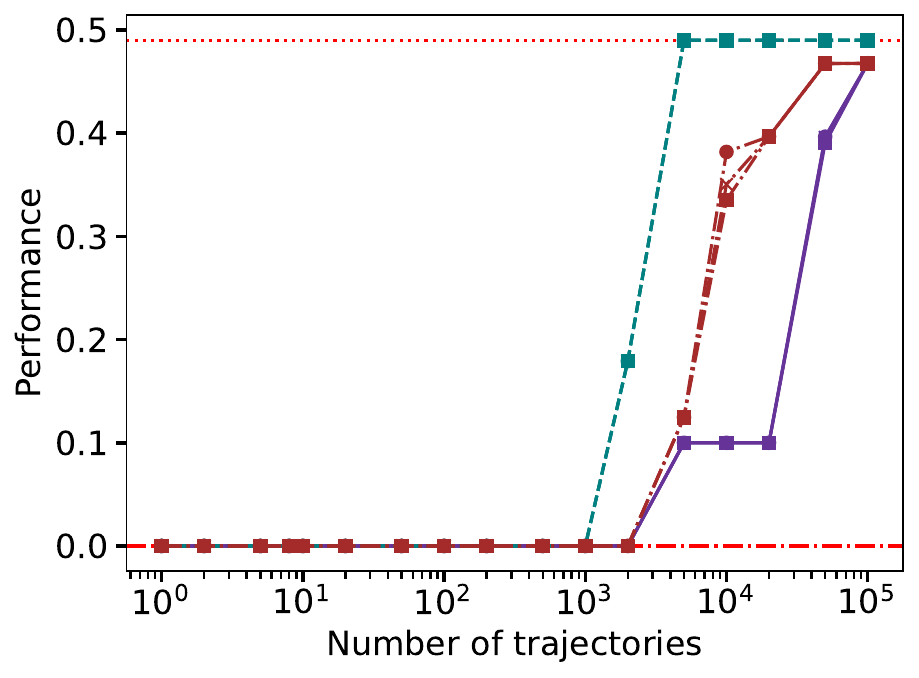}
        \caption{RPS (medium), $\Nwedge=1000$.}
        \label{fig:apx:rps:b:1000}
    \end{subfigure}

\begin{subfigure}{0.32\textwidth}
    \includegraphics[width=\textwidth]{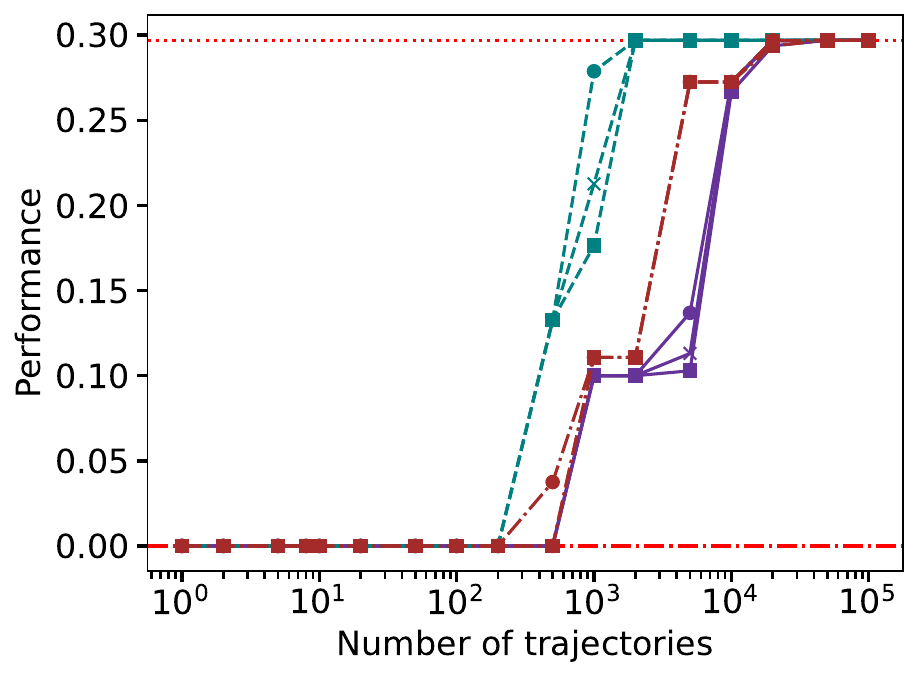}
        \caption{RPS (small), $\Nwedge=200$.}
        \label{fig:apx:rps:c:200}
    \end{subfigure}
        \begin{subfigure}{0.32\textwidth}
    \includegraphics[width=\textwidth]{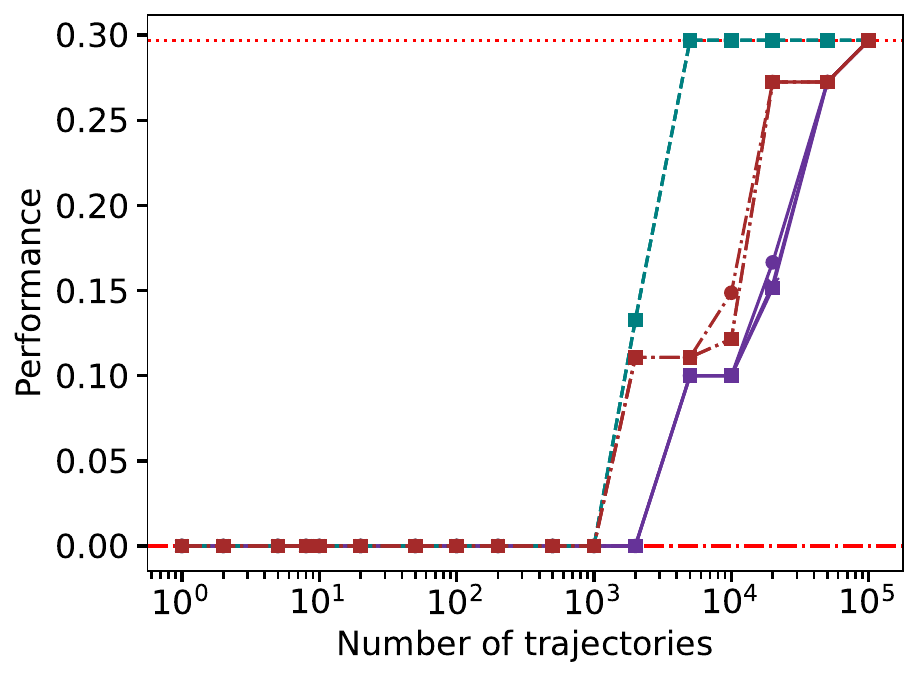}
        \caption{RPS (small), $\Nwedge=700$.}
        \label{fig:apx:rps:c:700}
    \end{subfigure}
        \begin{subfigure}{0.32\textwidth}
    \includegraphics[width=\textwidth]{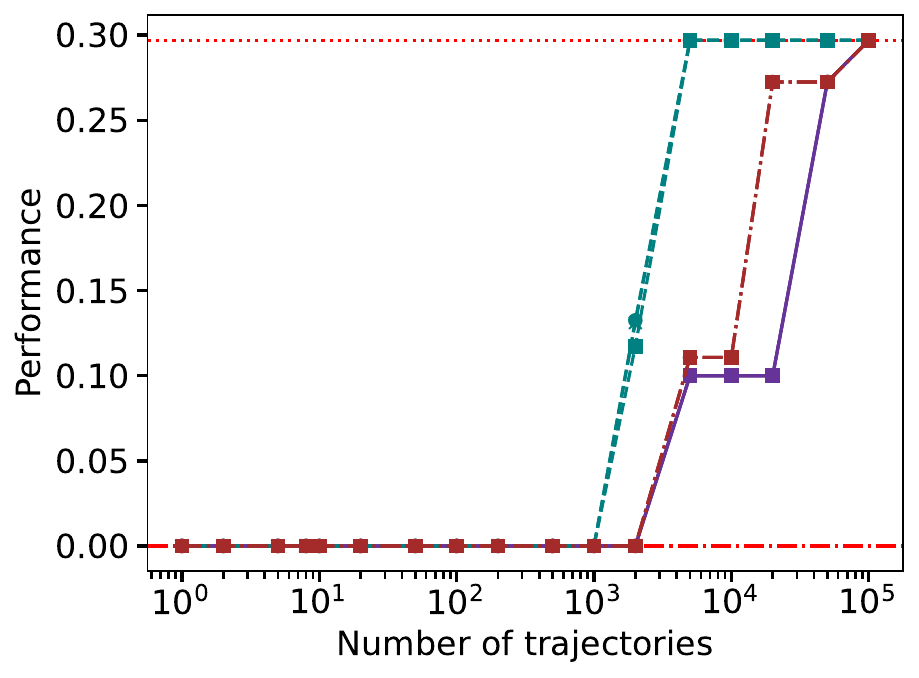}
        \caption{RPS (small), $\Nwedge=1000$.}
        \label{fig:apx:rps:c:1000}
    \end{subfigure}
    
    \caption{Comparison of SPIBB on two abstractions with standard SPIBB on three sizes of RPS.}
    \label{fig:apx:rps}
\end{figure*}

\begin{figure*}[t]
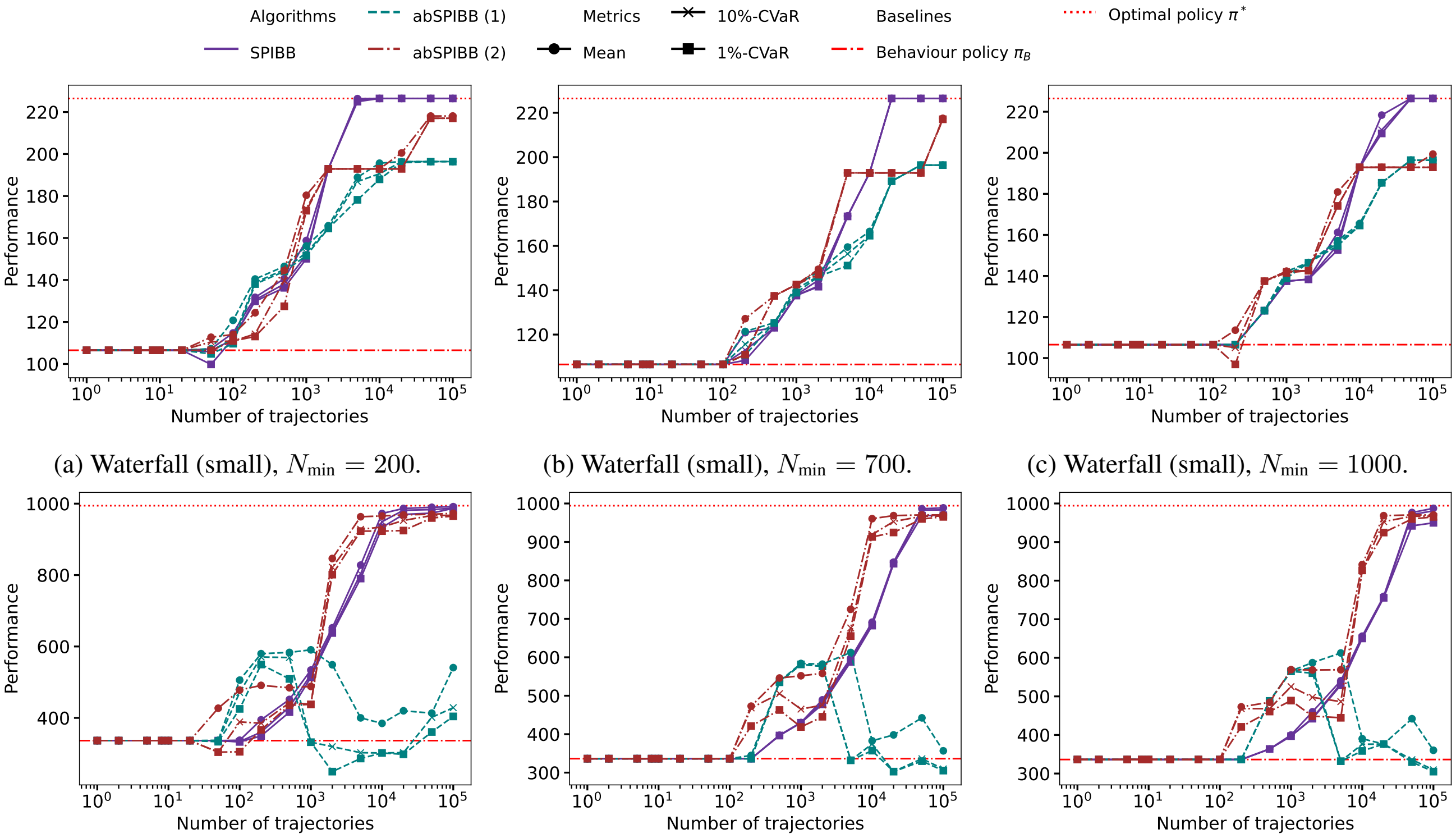

    \centering
    \includegraphics[width=0.7\textwidth]{figures/legend.pdf}\\
    \begin{subfigure}{0.32\textwidth}
    \includegraphics[width=\textwidth]{figures/waterfall_small_200_512_cvar.pdf}
        \caption{Waterfall (small), $\Nwedge=200$.}
        \label{fig:apx:wf:s:200}
    \end{subfigure}
        \begin{subfigure}{0.32\textwidth}
        \includegraphics[width=\textwidth]{figures/waterfall_small_700_512_cvar.pdf}
        \caption{Waterfall (small), $\Nwedge=700$.}
        \label{fig:apx:wf:s:700}
    \end{subfigure}
        \begin{subfigure}{0.32\textwidth}
        \includegraphics[width=\textwidth]{figures/waterfall_small_1000_512_cvar.pdf}
        \caption{Waterfall (small), $\Nwedge=1000$.}
        \label{fig:apx:wf:s:1000}
    \end{subfigure}
    \begin{subfigure}{0.32\textwidth}
    \includegraphics[width=\textwidth]{figures/waterfall_big_200_512_cvar.pdf}
        \caption{Waterfall (large), $\Nwedge=200$.}
        \label{fig:apx:wf:b:200}
    \end{subfigure}
        \begin{subfigure}{0.32\textwidth}
        \includegraphics[width=\textwidth]{figures/waterfall_big_700_512_cvar.pdf}
        \caption{Waterfall (large), $\Nwedge=700$.}
        \label{fig:apx:wf:b:700}
    \end{subfigure}
        \begin{subfigure}{0.32\textwidth}
        \includegraphics[width=\textwidth]{figures/waterfall_big_1000_512_cvar.pdf}
        \caption{Waterfall (large), $\Nwedge=1000$.}
        \label{fig:apx:wf:b:1000}
    \end{subfigure}
    
    \caption{Comparison on two different sizes of Waterfall.}
    \label{fig:apx:wf}
\end{figure*}

\Cref{fig:apx:rps,fig:apx:wf} show a comparison of the performance of improved policies found by standard SPIBB with those found through the two abstractions, denoted \emph{abSPIBB} (1) and (2), respectively.
We report the mean performance across seeds, as well as the $10\%$ and $1\%$ Conditional Value at Risk~\citep[CVaR;][]{rockafellar2000optimization}.
That is, the mean of the $10\%$ and $1\%$ worst-performing seeds.
We observe similar results across all three model sizes for RPS, noting that abstraction can increase data efficiency by two orders of magnitude.
Naturally, larger environments stand to gain more from abstraction, as also seen in the results for RPS.
For Waterfall, as noted in the main text, \Cref{sec:experiments}, the abstraction used significantly influences the performance, as abstraction may remove relevant information for optimal decision-making. 
These results are in line with the poor quality of abstraction (1) for Waterfall (large), as seen in \Cref{tab:abstractions}.
For a full discussion of the results, we refer to the main text, \Cref{sec:experiments}.

\clearpage
\newpage

\subsection{COVID-19 Management Case Study}
\label{apx:ex:covid}

We now present experiments on an epidemiological model of the early phase of the COVID-19 epidemic in Belgium~\citep{BECovidEpidemics2021}. 

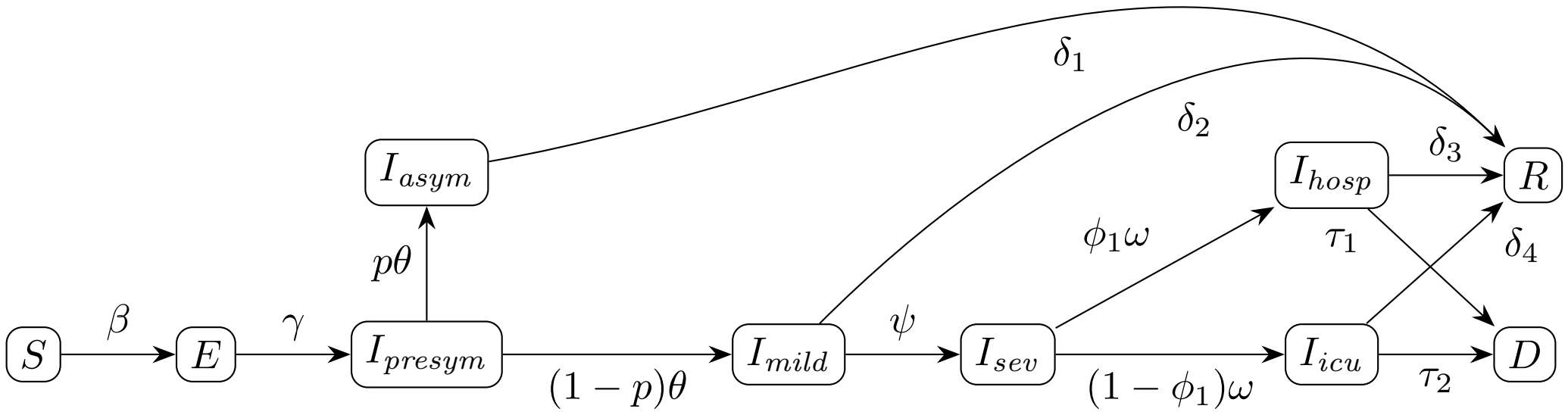
\begin{figure*}[t]
    \centering
        \begin{tikzpicture}
    \node[rectangle,rounded corners,draw](s){$S$};
    \node[rectangle,rounded corners,draw,right= of s](e){$E$};
    \node[rectangle,rounded corners,draw,right= of e](ip){$I_{\mathit{presym}}$};
    \node[rectangle,rounded corners,draw,above= of ip](ia){$I_{\mathit{asym}}$};
    \node[rectangle,rounded corners,draw,right=2cm of ip](im){$I_{\mathit{mild}}$};
    \node[rectangle,rounded corners,draw,right= of im](is){$I_{\mathit{sev}}$};
    \node[rectangle,rounded corners,draw,right=2cm of is](ii){$I_{\mathit{icu}}$};
    \node[rectangle,rounded corners,draw,above= of ii](ih){$I_{\mathit{hosp}}$};
    \node[rectangle,rounded corners,draw,right= of ih](r){$R$};
    \node[rectangle,rounded corners,draw,right= of ii](d){$D$};
    \path[->,auto]
      (s) edge node{$\beta$} (e)
      (e) edge node{$\gamma$} (ip)
      (ip) edge node{$p\theta$} (ia)
      (ip) edge node[swap]{$(1-p)\theta$} (im)
      (ia) edge[out=10] node[swap]{$\delta_1$} (r)
      (im) edge[out=45] node[swap]{$\delta_2$} (r)
      (im) edge node{$\psi$} (is)
      (is) edge node{$\phi_1\omega$} (ih)
      (is) edge node[swap]{$(1-\phi_1)\omega$} (ii)
      (ih) edge node{$\delta_3$} (r)
      (ih) edge node[pos=0.05,swap]{$\tau_1$} (d)
      (ii) edge node[swap]{$\tau_2$} (d)
      (ii) edge node[swap,pos=0.9]{$\delta_4$} (r)
      ;
  \end{tikzpicture}
    \caption{Overview of the flow of individuals in the (single-age group version of the) binomial chain for the early stages of COVID-19 in Belgium from \citet{BECovidEpidemics2021}. The vertices in this graph correspond to specializations of the classic susceptible, exposed, infectious, removed, and dead compartments; the edge labels, to parameters that affect the rate at which individuals flow from the source to the target.} 
    \label{fig:sircovid}
\end{figure*}

\subsection*{Environment and Abstraction}

The model is an adaptation of a discrete-time Markov chain obtained from a custom compartmental model (see \Cref{fig:sircovid}) where every compartment is refined into $10$ sub-compartments to partition the population based on age groups. The states of the Markov chain are vectors of natural numbers, and transition probabilities depend on model parameters and the number of infectious individuals.
\citet{DBLP:journals/eswa/ReymondHWRARHMHNL24} extended the model to add week-long interventions (\eg, closing a percentage of schools or workplaces), which then leads to a change in transmissions. 
Technically, this gives rise to an MDP whose states are $7$-tuples of vectors (each, a vector as in the previously described Markov chain), and whose actions correspond to changes in how the number of infectious individuals affects the rate of transitions from susceptible to exposed. 
A cost (negative reward) is obtained for each transition based on infection and hospitalization \emph{attack rates} $\alpha_I$ and $\alpha_H$ (the increase in the total number of infectious and hospitalized cases) and social reductions for work, school and leisure $\sigma_W$, $\sigma_S$, and $\sigma_L$~\citep{DBLP:journals/eswa/ReymondHWRARHMHNL24}.
Here, we consider a linear combination of these numbers to obtain a scalar cost to minimize:
\[
    \kappa = 3\alpha_I + 4 \alpha_H + 0.02 \sigma_W + 0.03 \sigma_S + 0.02 \sigma_L,
\]
essentially summarizing the intuition that we want to \emph{flatten the curve} of infections and deaths while (barely) taking into account the reduction in social contact.

Compared to the original environment, we further discretized the action space (from 27 to 8 possible actions per state). Intuitively, we coarsened the grid-based discretization that was already in place, for all percentages of social contact restriction. The result is a bang-bang situation where work, school and leisure are either unrestricted or restricted (hence the 8 combinations). Contrast this with the original discretization where there was an additional ``mildly restricted'' option for each.

\paragraph{Environment description.}
The total number of susceptible individuals in this model is set to $m=11,476,272$ (more or less the population of Belgium in 2020) while the infectious are set to $2,998$. We can try to get a very rough bound on the number of states of the environment via
$(13 \cdot 10 \cdot 7)^m$, where the base corresponds to $13$ compartments, $10$ age groups, and $7$ days, resulting in $|S| < 910^m$.
Unfortunately, this would assume the population does not increase. 
This assumption is known to be false for the class of models to which this one belongs, although bounds can be obtained for how much it can grow \cite{DBLP:journals/lmcs/GonzalezHLP25}. 
It should be clear that even with small values of $\Nwedge$, no interesting fraction of states or transitions would be sampled sufficiently many times for reasonable dataset sizes. 
Hence, SPIBB is not directly applicable to this environment.

\paragraph{The abstraction.}
To enable SPIBB, we abstract a state of the system as follows. 
First, we merge all subcompartments into susceptible, exposed, infectious, and recovered only (\eg all refinements of infectious compartments are collapsed into a single compartment). 
Next, we merge age groups into $[0,29]$ and $[30,\infty)$ following the intuition that studying and working populations interact and spread pathogens differently~\citep{BECovidEpidemics2021}. 
Now, to obtain a single state vector of size $4 \cdot 2$, we take the median of each compartment on the $7$ days of the week. 
Finally, we normalize populations to values in $[0,1]$ and round to tenths, \ie we keep two decimal places of precision. 
This results in a state space roughly bounded in size by $|S| < 99^{4 \cdot 2} \leq 10^{16}$.

\subsection*{Experimental Setup and Results}
We first detail the complete experimental evaluation against the random baseline, and provide details on the comparison with PPO afterward.

\subsection*{Random baseline policy}
\label{appx:behavioral-epi-rand}
We use a random policy as a behavior policy that selects one of the eight actions uniformly at random.

\paragraph{Data collection and optimizations.}
In all experiments, we simulate $26$ weeks, \ie, every week is one time step in a trajectory, where there is a nontrivial choice of action every week (\ie, so not every day). 
Recall that we fix $\Nmin = 35$. 
For the $8$ seeds, datasets, we have information about the number of states in the MLE-MDP and state-action pairs known to be (un)certain. 
In particular, if we define \emph{improving states} to be those that have at least two certain state-action pairs (\ie, one state-action pair not in $\cU$), then the dataset contains at least $1000$ improving states, since each action of the top-$1000$ most visited states is sampled an additional $50$ times.
We also have a discount factor of $0.99$. 
For this environment, based on the knowledge that it is absorbing under a fixed policy and thus its stochastic-matrix representation is triangular~\cite[Sec. 5.4]{DBLP:journals/lmcs/GonzalezHLP25}, we used a version of our implementation specialized for sparse-matrix manipulation for the experiments described below. For this, we used the \texttt{gmres} solver of the \texttt{IterativeSolvers.jl} package in Julia.
The experiments for the epidemiological benchmarks were all run on a MacBook Pro M1 with 16GB RAM running macOS Sequoia 15.7.

\begin{figure}[t]
    \centering
    \includegraphics[width=0.44\linewidth]{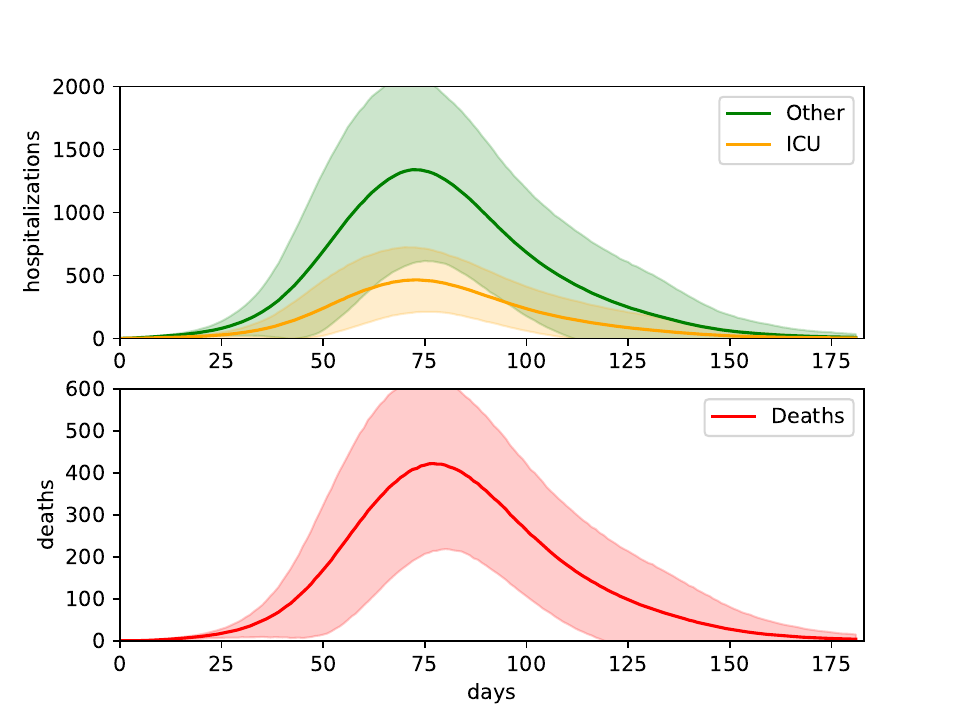}
    \includegraphics[width=0.44\linewidth]{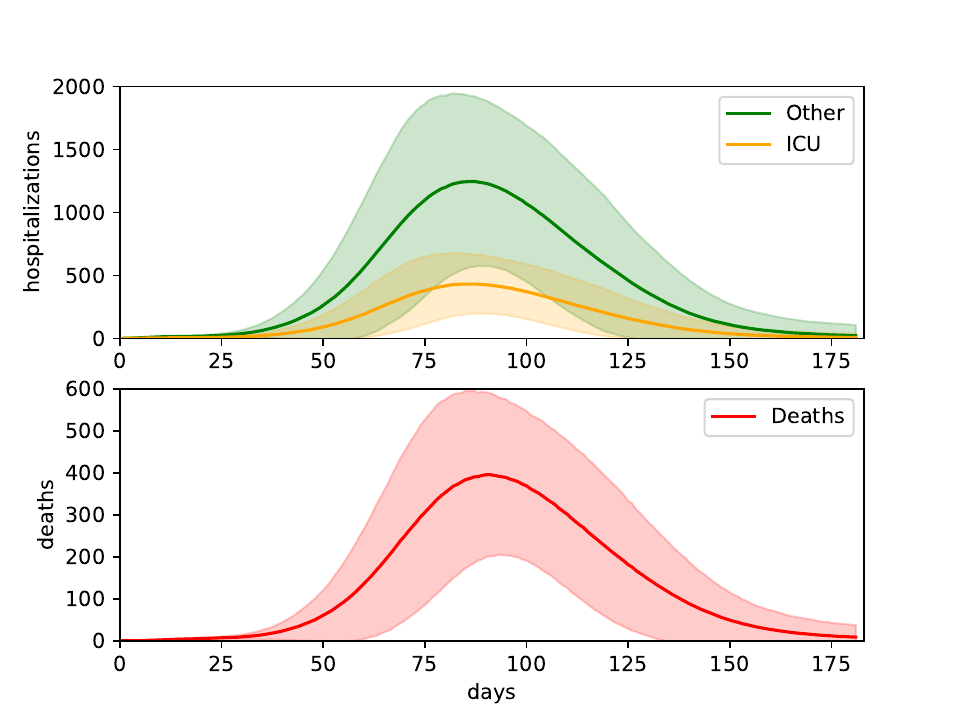}
    \caption{Comparison of the performance of the Random policy (left) versus abSPIBB (right), averaged over all eight seeds.}
    \label{fig:random:versus:abspibb:averaged}
\end{figure}

\begin{figure}[t]
    \centering
    \includegraphics[width=0.44\linewidth]{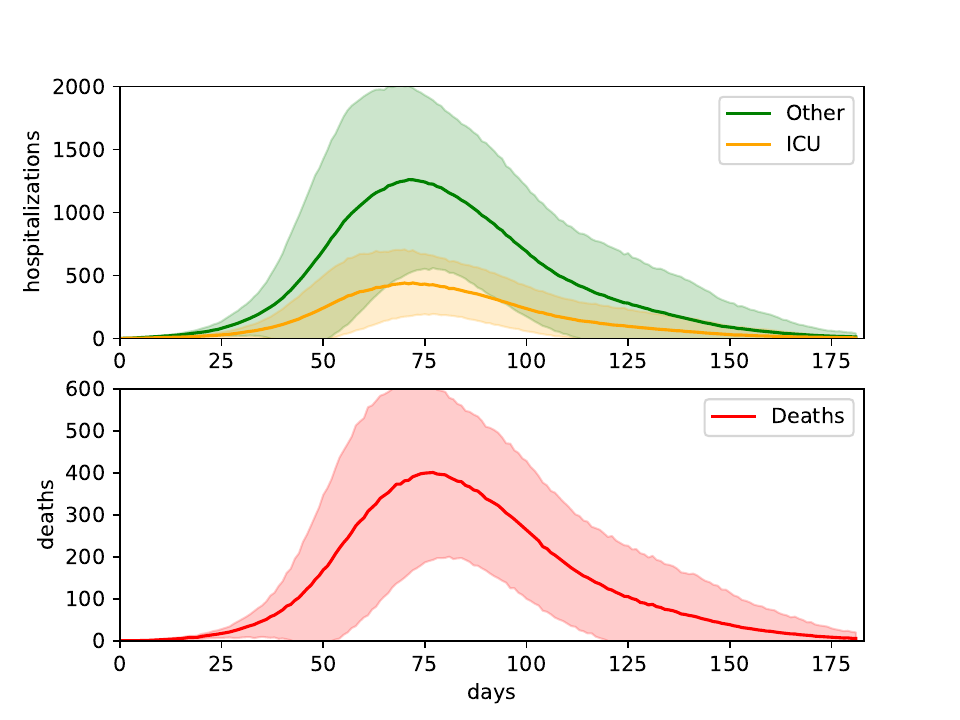}
    \includegraphics[width=0.44\linewidth]{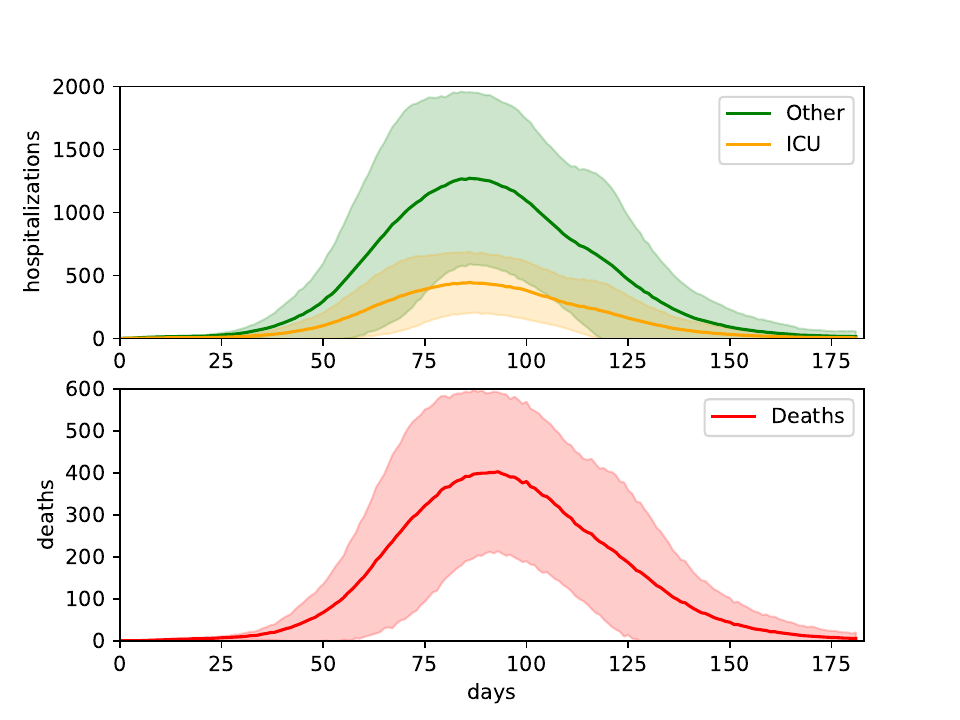}

 \includegraphics[width=0.44\linewidth]{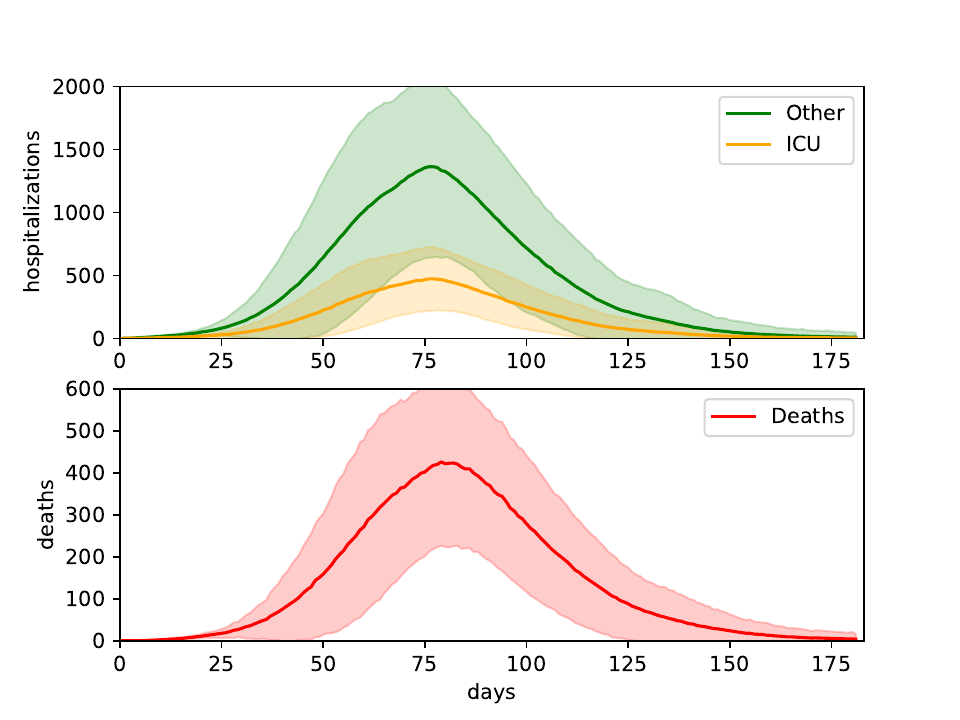}
    \includegraphics[width=0.44\linewidth]{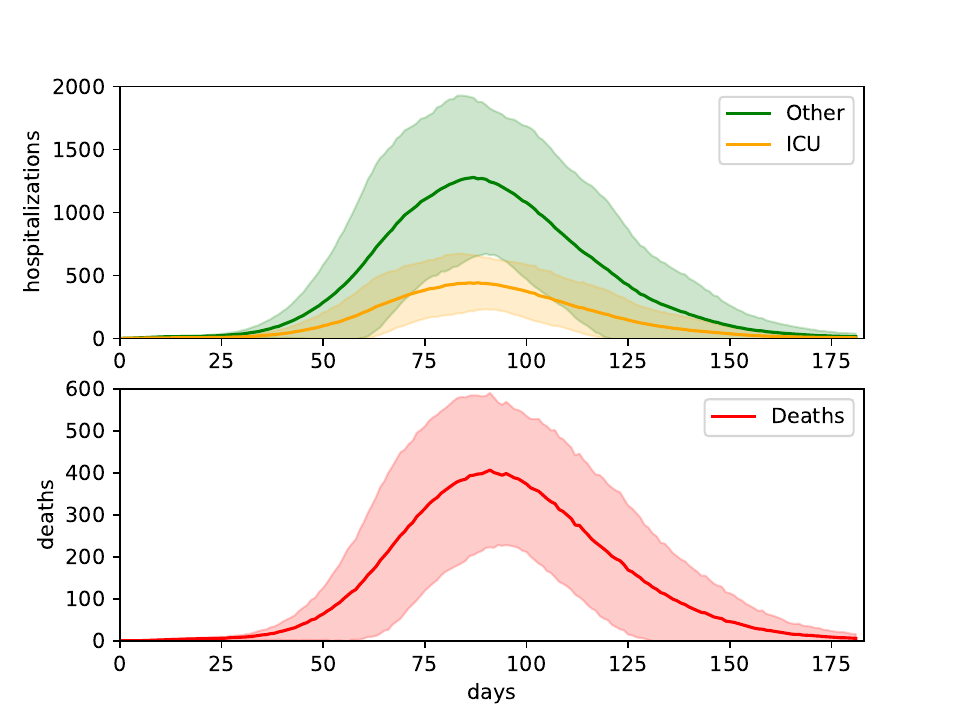}

     \includegraphics[width=0.44\linewidth]{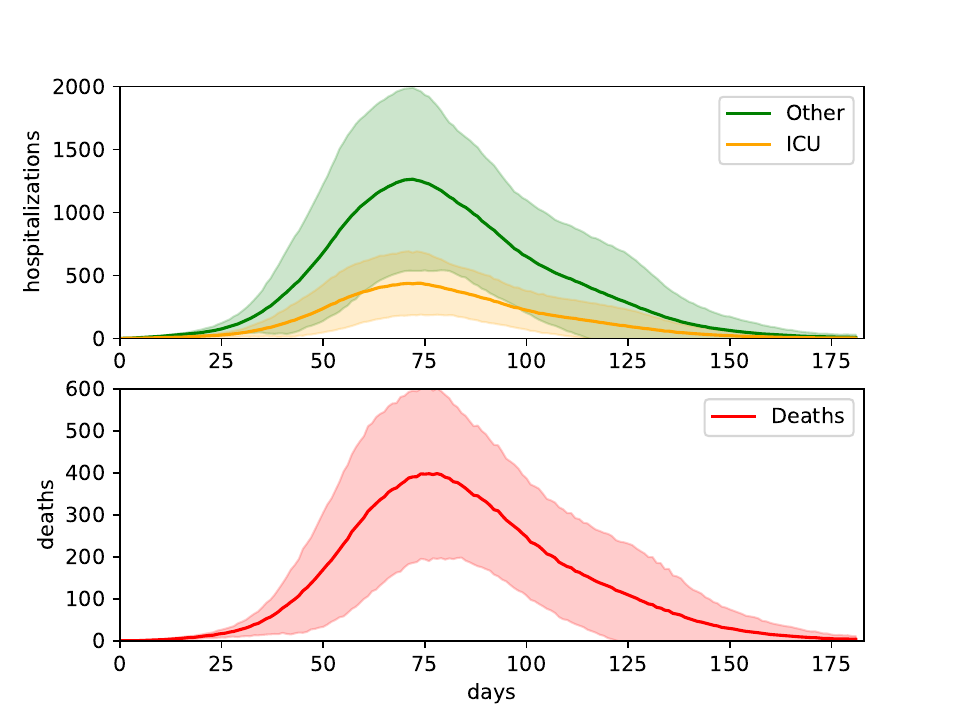}
    \includegraphics[width=0.44\linewidth]{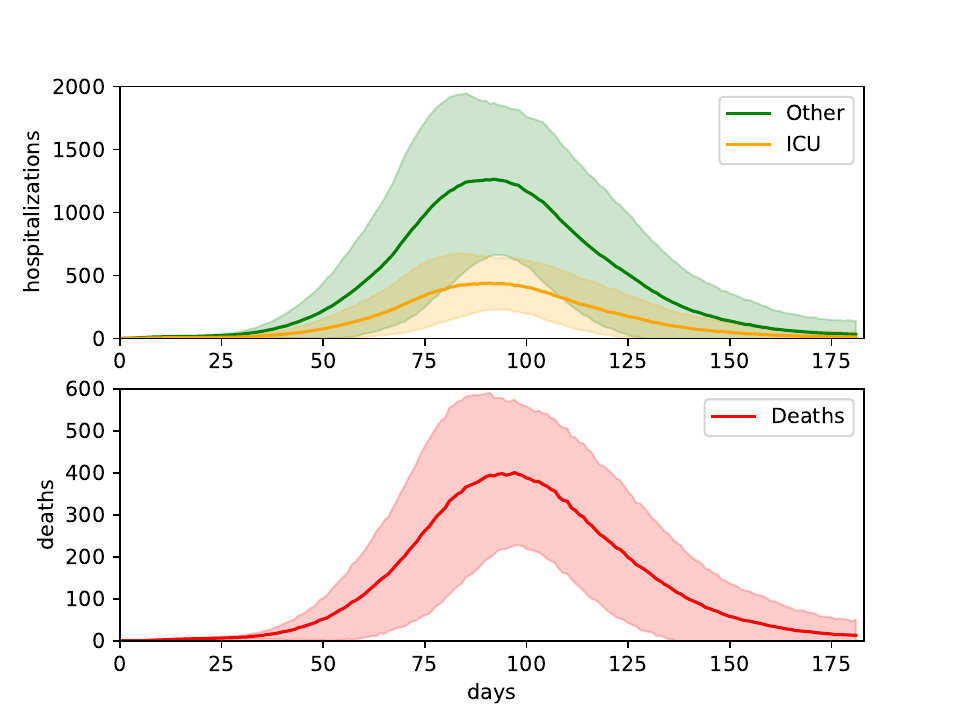}

     \includegraphics[width=0.44\linewidth]{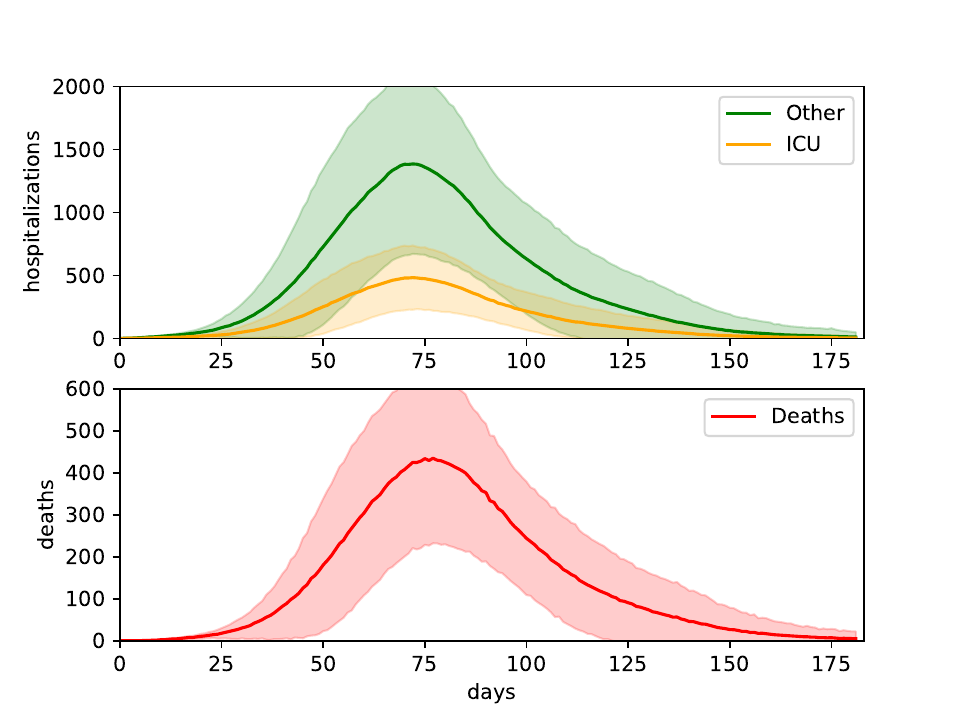}
    \includegraphics[width=0.44\linewidth]{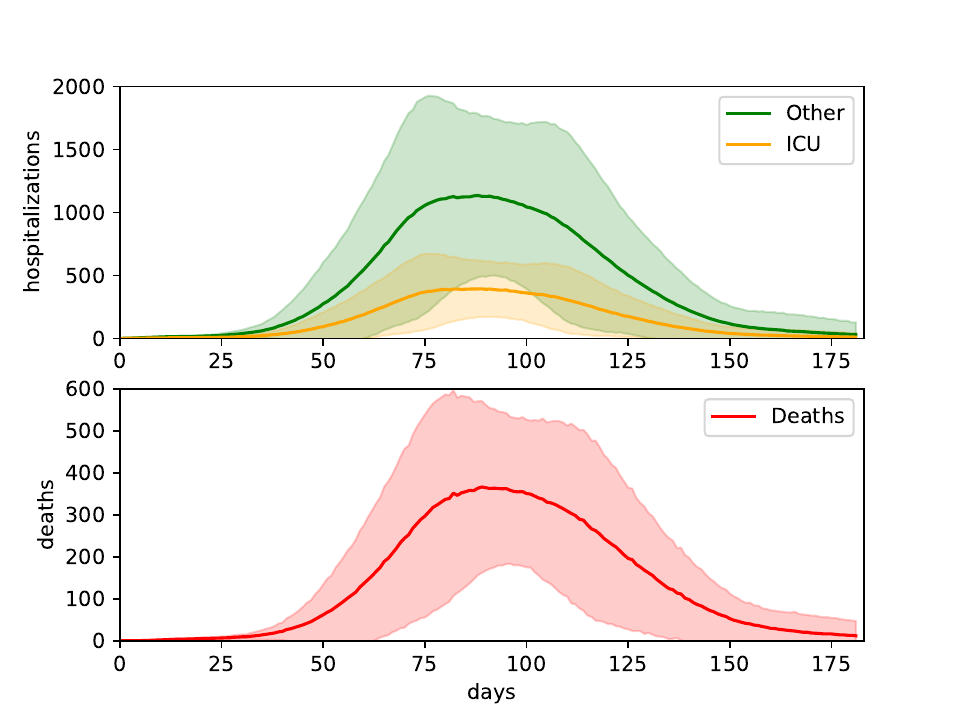}
    \caption{Comparison of the performance of the Random policy (left) versus abSPIBB (right), across the first four different seeds.}
    \label{fig:random:versus:abspibb:all:seeds1}
\end{figure}

\begin{figure}[t]
    \centering
    \includegraphics[width=0.44\linewidth]{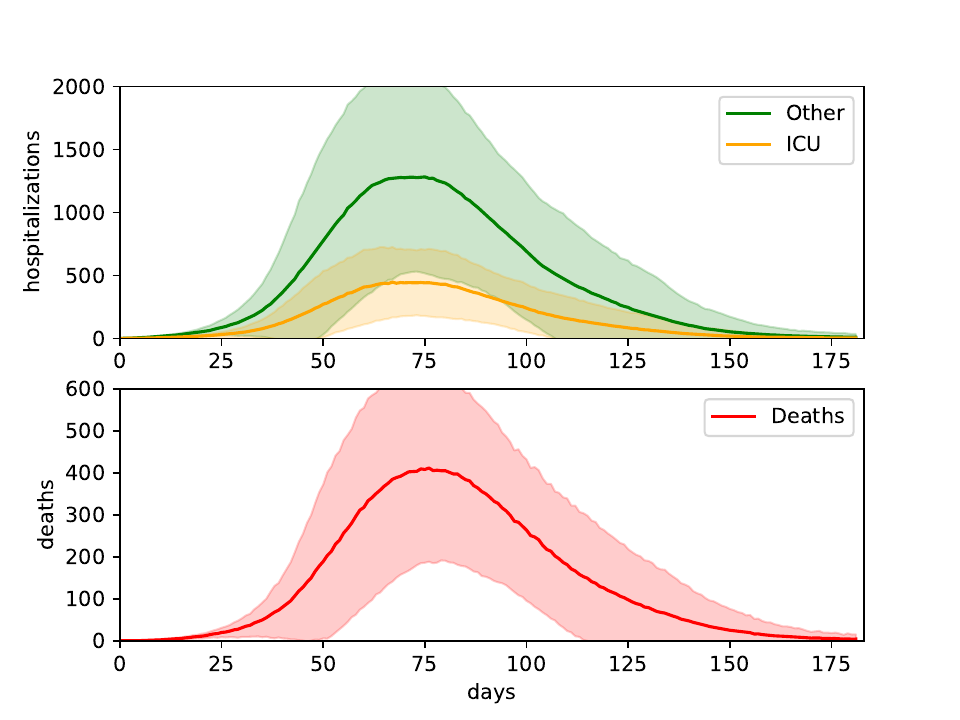}
    \includegraphics[width=0.44\linewidth]{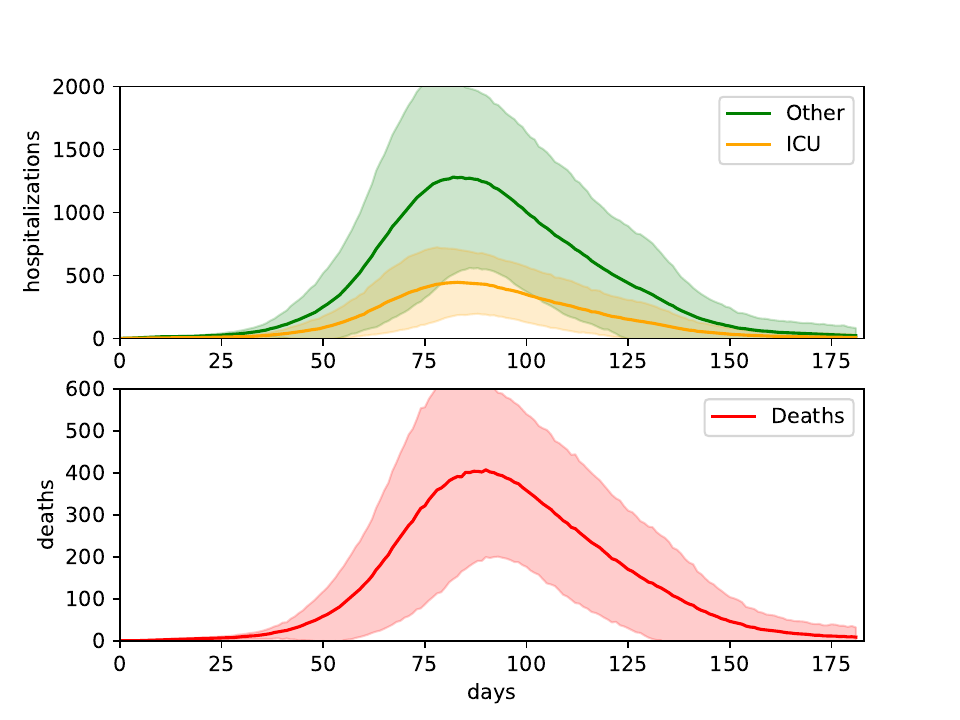}

 \includegraphics[width=0.44\linewidth]{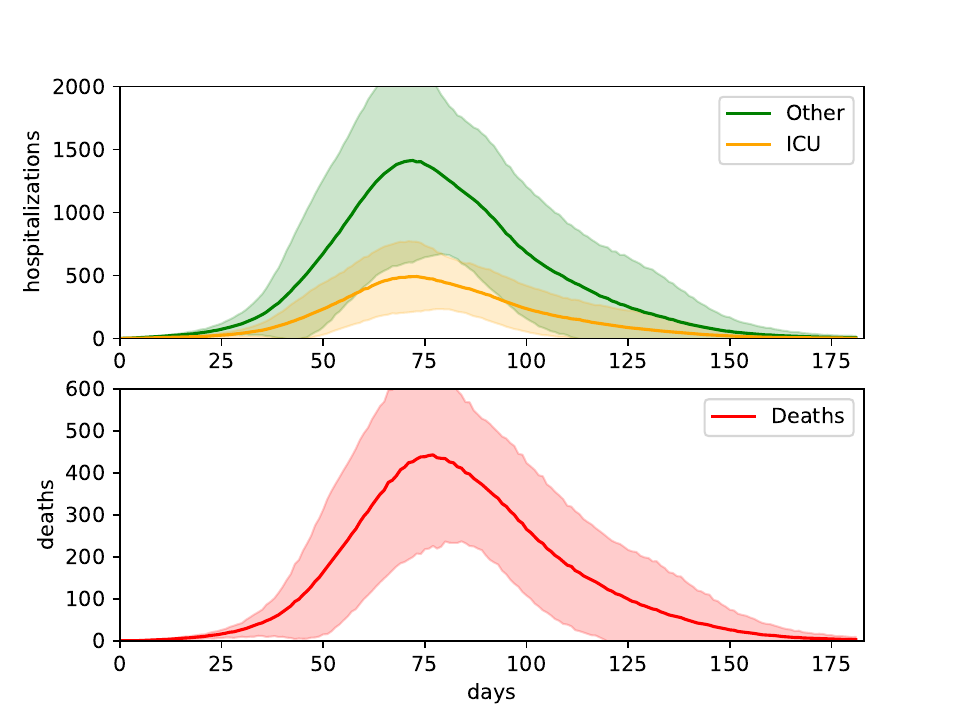}
    \includegraphics[width=0.44\linewidth]{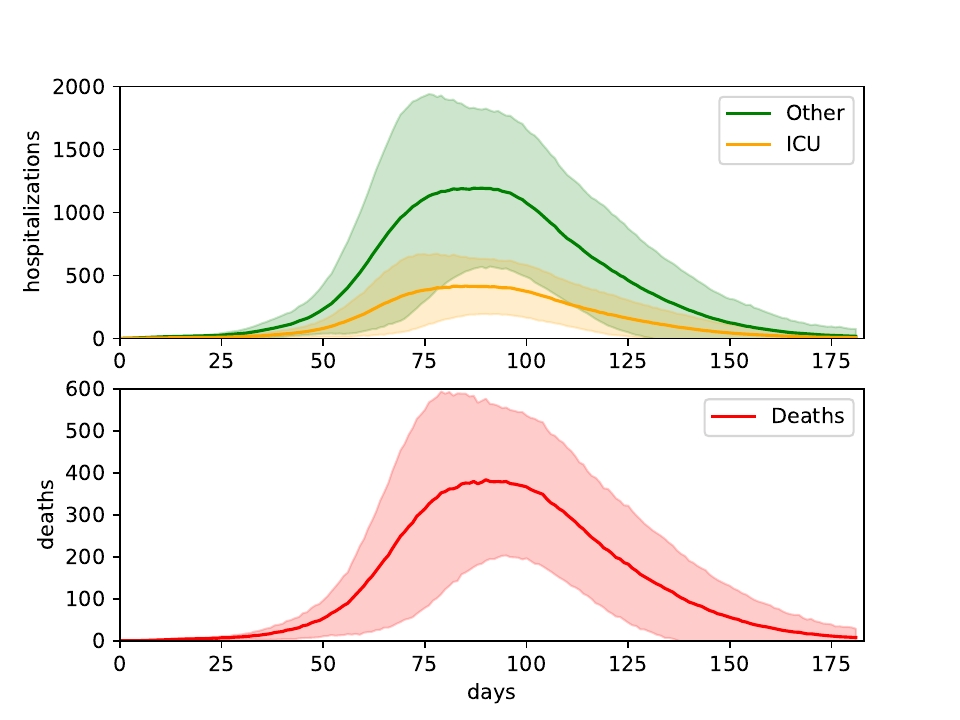}

     \includegraphics[width=0.44\linewidth]{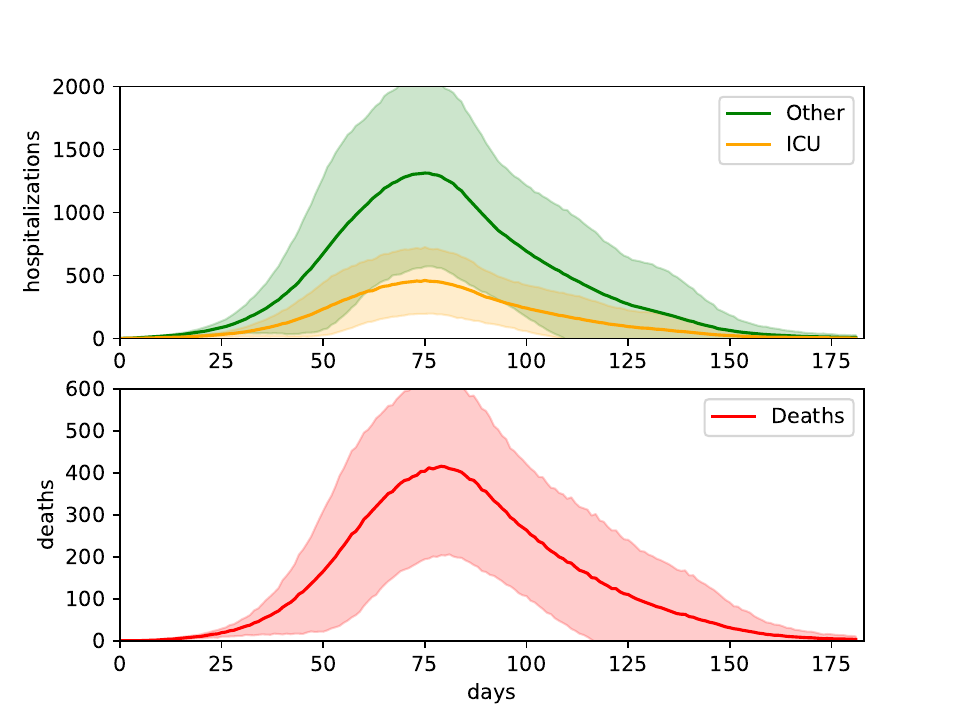}
    \includegraphics[width=0.44\linewidth]{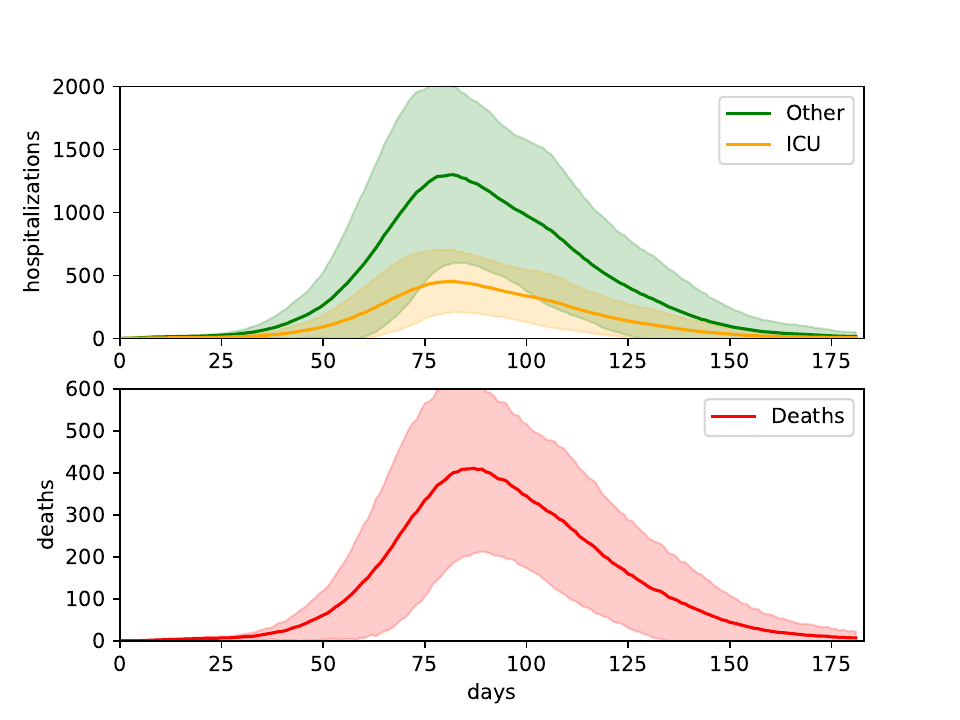}

     \includegraphics[width=0.44\linewidth]{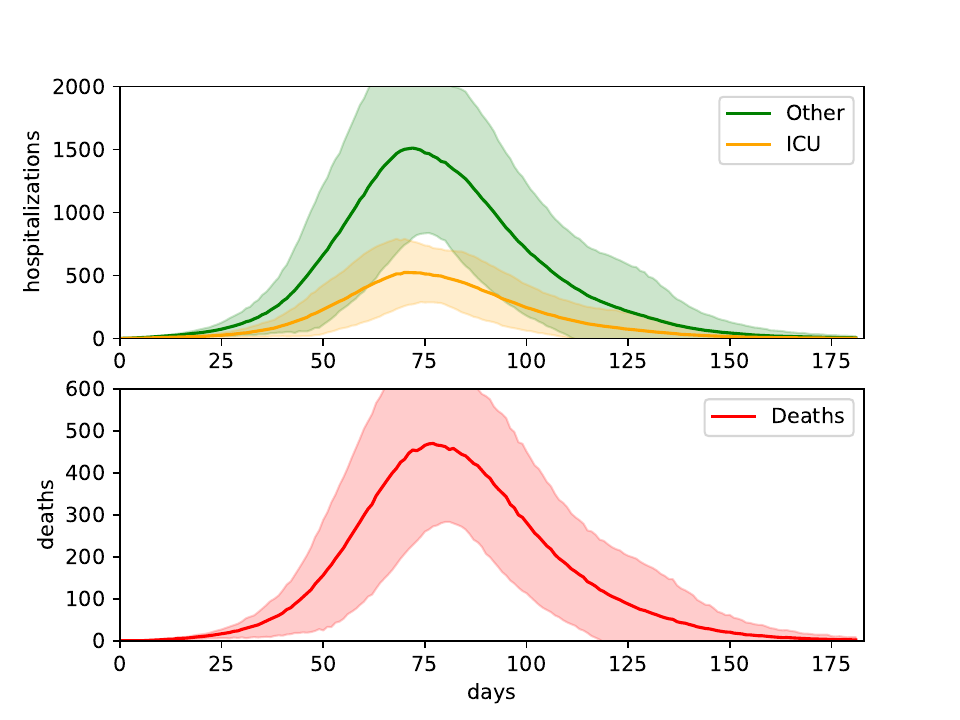}
    \includegraphics[width=0.44\linewidth]{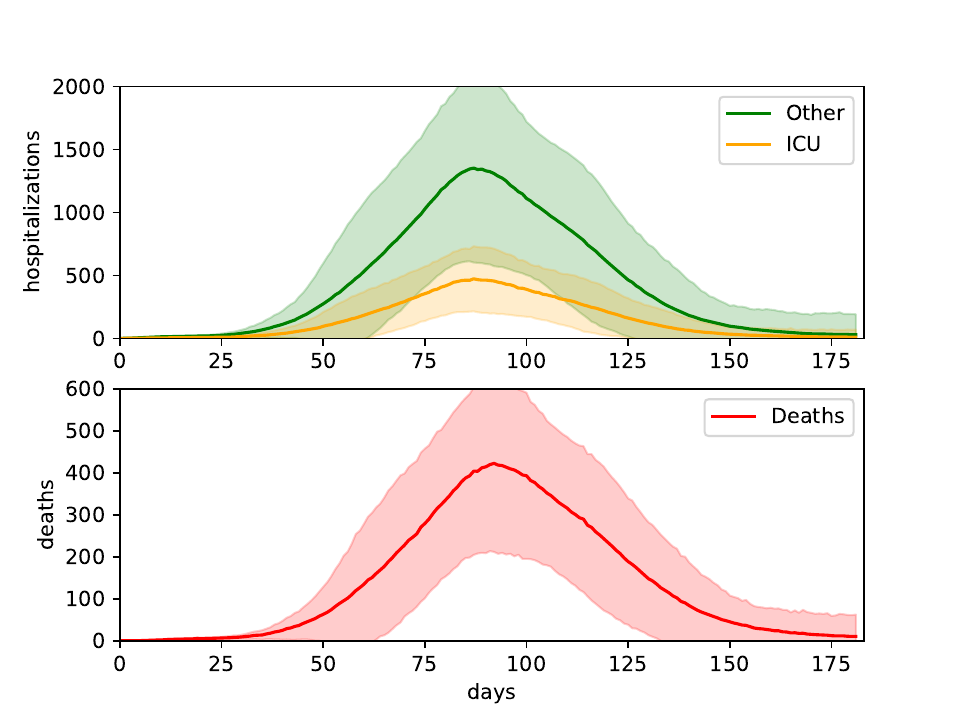}
    \caption{Comparison of the performance of the Random policy (left) versus abSPIBB (right), across the last four different seeds.}
    \label{fig:random:versus:abspibb:all:seeds2}
\end{figure}

\paragraph{Results.}\label{appx:epi-experiments}
\Cref{fig:random:versus:abspibb:averaged} and \Cref{tab:epi-improved-pos:apx} present the number of hospitalizations, ICU admissions, and deaths under the random baseline policy and the improved policies found by abSPIBB, averaged over the eight different seeds.
\Cref{fig:random:versus:abspibb:all:seeds1,fig:random:versus:abspibb:all:seeds2} present the same plots for each individual seed.
Across all seeds, and also on average, the improved policies all lead to fewer hospitalizations, ICU admissions, and deaths.
They also shift the peak of the pandemic into the future, giving governments more time to respond.
Additionally, it should be noted that environments of this size were up until now intractable. Our abstraction allows us to meaningfully sample the sizeable state-space of the COVID model. Additionally, the sparsity of the transition function makes it efficient to perform the policy evaluation step. However, the matrices we encountered are still amenable for classical solvers, given enough computational effort.

\begin{table}[h]
    \small
    \centering
    \begin{tabular}{l|cc}
    \toprule
        Policies & Max Avg. Deaths (+ Std. Dev.) & Peak day (+ Std. Dev.) \\
        \midrule
        Random (mean) & 424.89 (637.76) & 77.5 (74.625)  \\
        abSPIBB (mean) & \textbf{399.92} (\textbf{606.34})  & \textbf{91.13} (\textbf{86.38}) \\     
    \toprule
        Policies & Max Avg. Hosp. ICU (+ Std. Dev.) & Peak day (+ Std. Dev.) \\
        \midrule
        Random (mean) & 469.16 (734.24) & 72.5 (71.375)  \\
        abSPIBB (mean) & \textbf{438.24} (\textbf{693.03})  & \textbf{86.25} (\textbf{81.75}) \\     
    \toprule
        Policies & Max Avg. Hosp. non-ICU (+ Std. Dev.) & Peak day (+ Std. Dev.) \\
        \midrule
        Random (mean) & 1348.44 (2101.56) & 73.13 (70.88)  \\
        abSPIBB (mean) & \textbf{1258.70} (\textbf{1988.144})  & \textbf{86.63} (\textbf{80.88}) \\ 
    \bottomrule
    \end{tabular}
    \caption{Comparison of the highest number of deaths, the number of ICU hospitalisations, non-ICU hospitalisations (lower is better) and at what day the peak occurs (later is better) of \Cref{fig:random:versus:abspibb}. Between parentheses, we give the value plus the standard deviation.}
    \label{tab:epi-improved-pos:apx}
\end{table}

\clearpage
\newpage

\subsection*{PPO-based Behavior policy}\label{appx:behavioral-epi-ppo}
Next, we use an MlpPolicy using the implementation of proximal policy optimization (PPO) in Stable-Baselines3~\citep{DBLP:journals/jmlr/RaffinHGKED21} as behavior policy.
As mentioned in \Cref{sec:experiments}, we include this policy for reference in our experiments, as an online RL algorithm such as PPO is fundamentally incompatible with the offline RL setting of SPI.

\begin{figure}[b]
    \centering
    \includegraphics[width=0.44\linewidth]{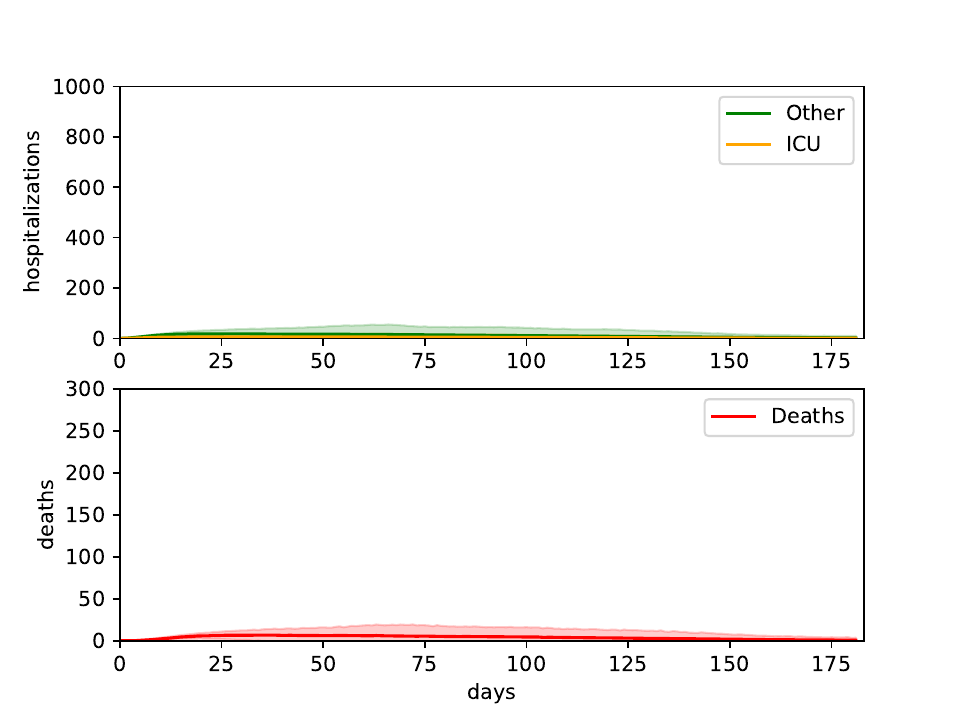}
    \includegraphics[width=0.44\linewidth]{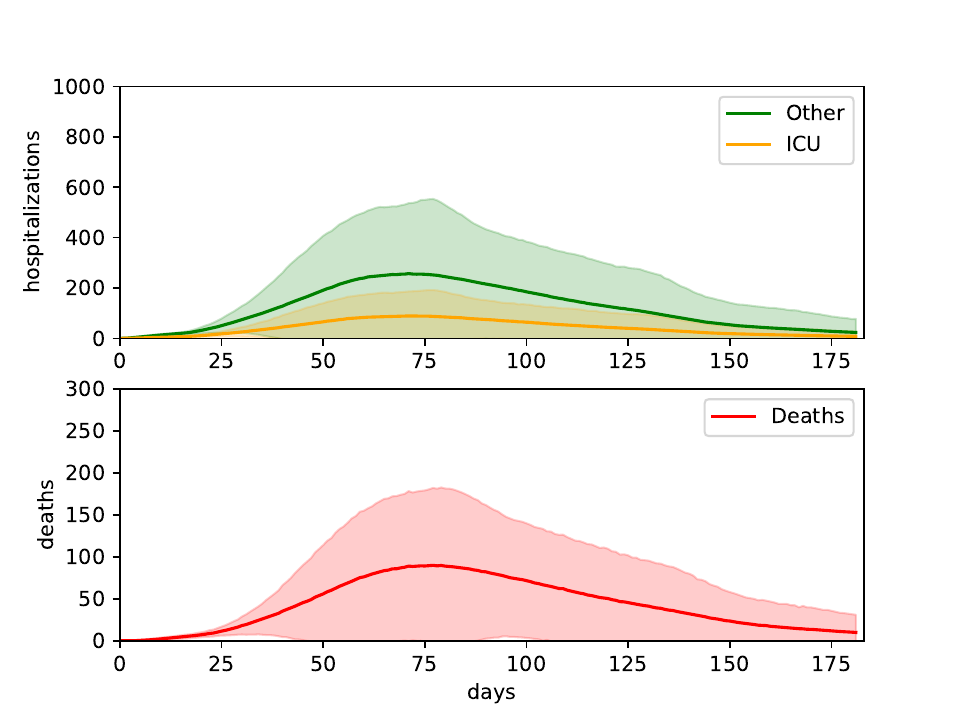}
    \caption{Comparison of the performance of PPO (left) versus abSPIBB (right), averaged over all eight seeds.}
    \label{fig:ppo:versus:abspibb:averaged}
\end{figure}

\begin{figure}[t]
    \centering
    \includegraphics[width=0.44\linewidth]{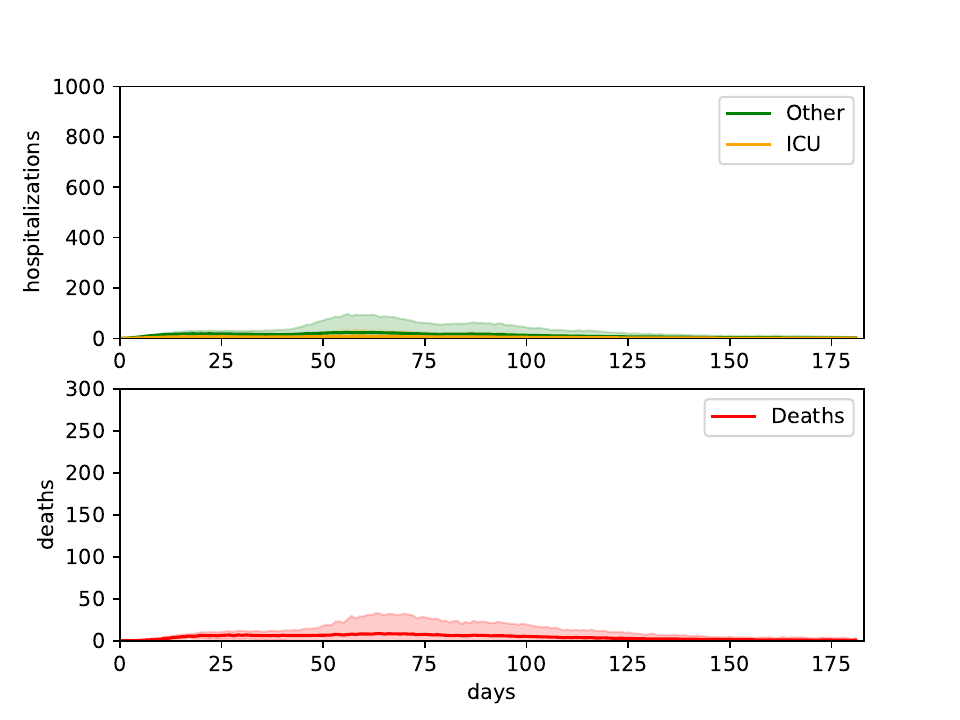}
    \includegraphics[width=0.44\linewidth]{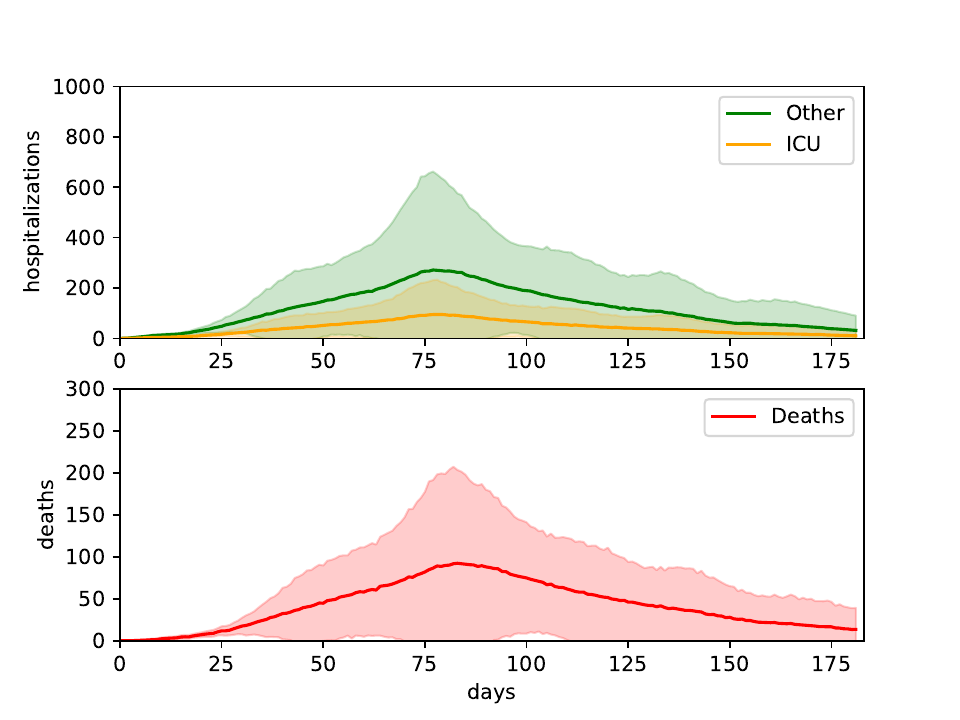}

\includegraphics[width=0.44\linewidth]{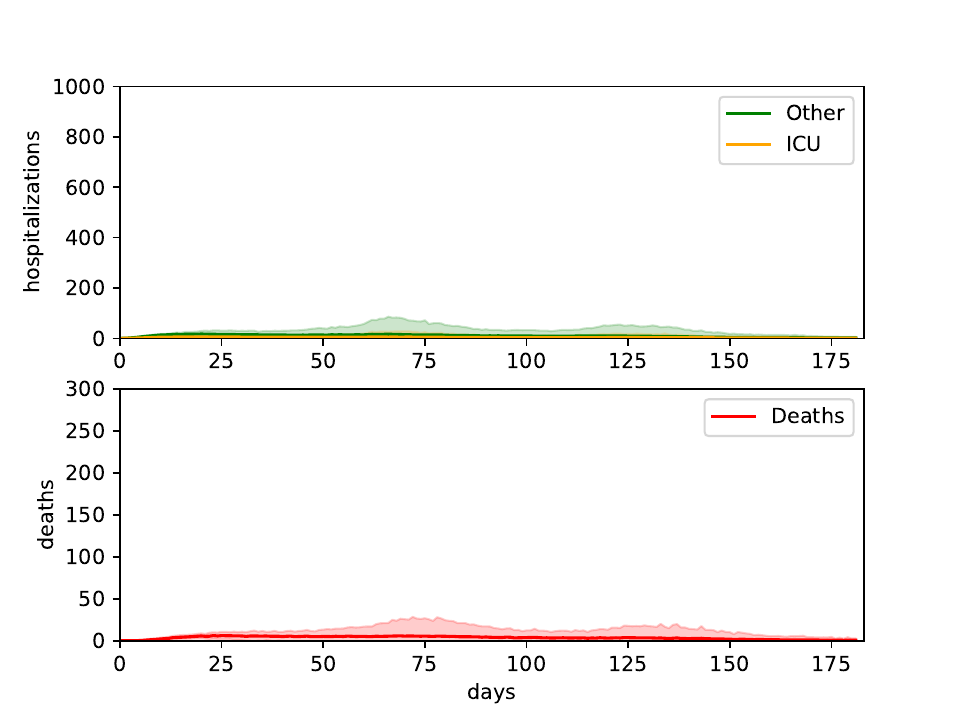}
    \includegraphics[width=0.44\linewidth]{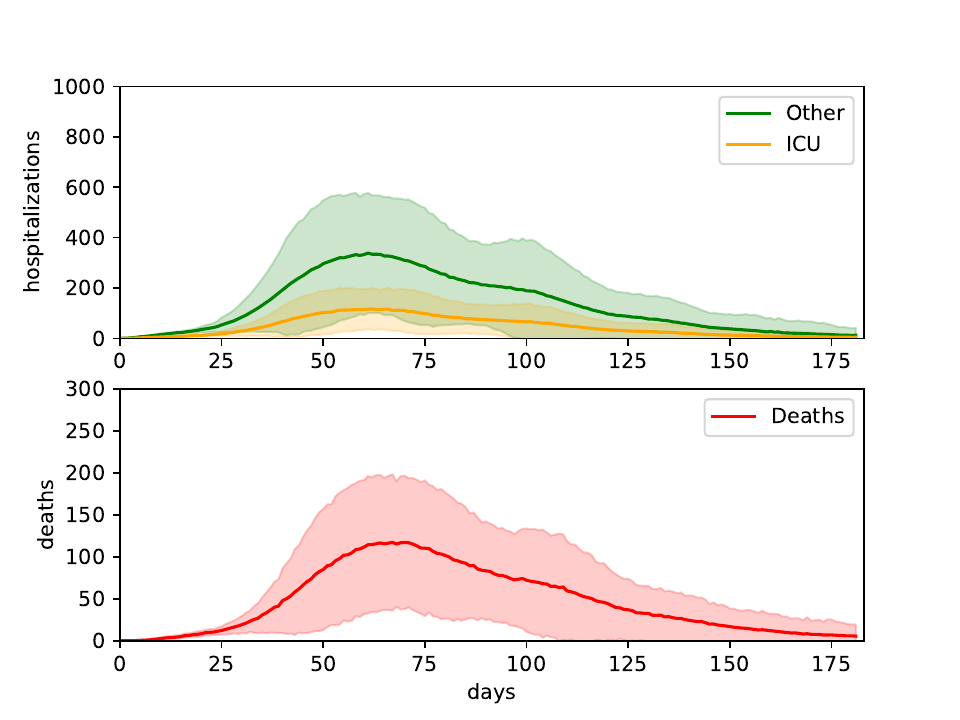}

    \includegraphics[width=0.44\linewidth]{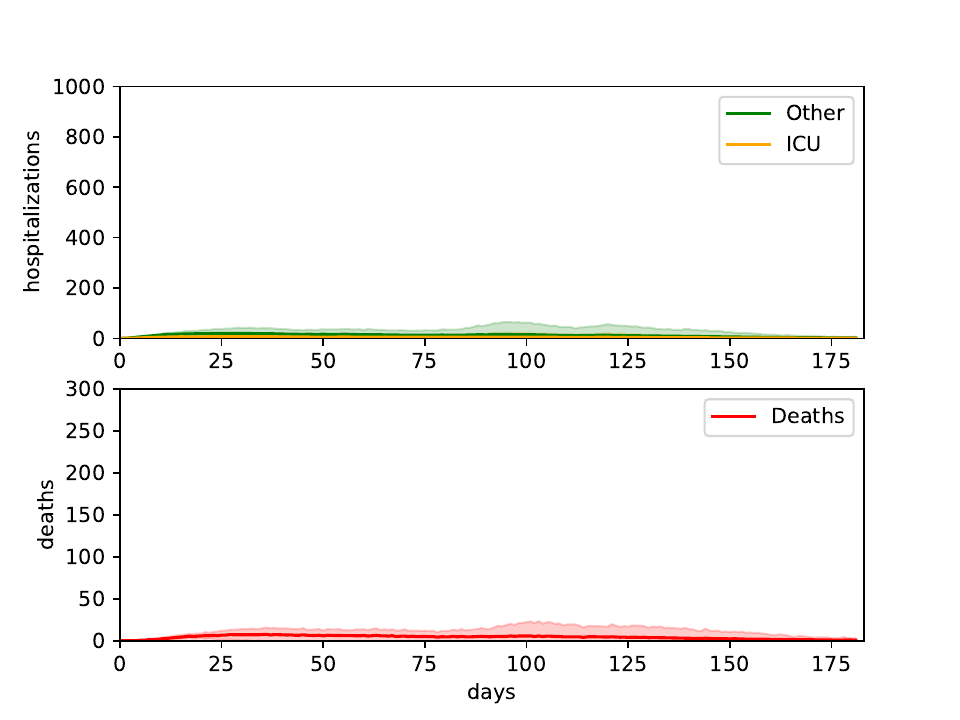}
    \includegraphics[width=0.44\linewidth]{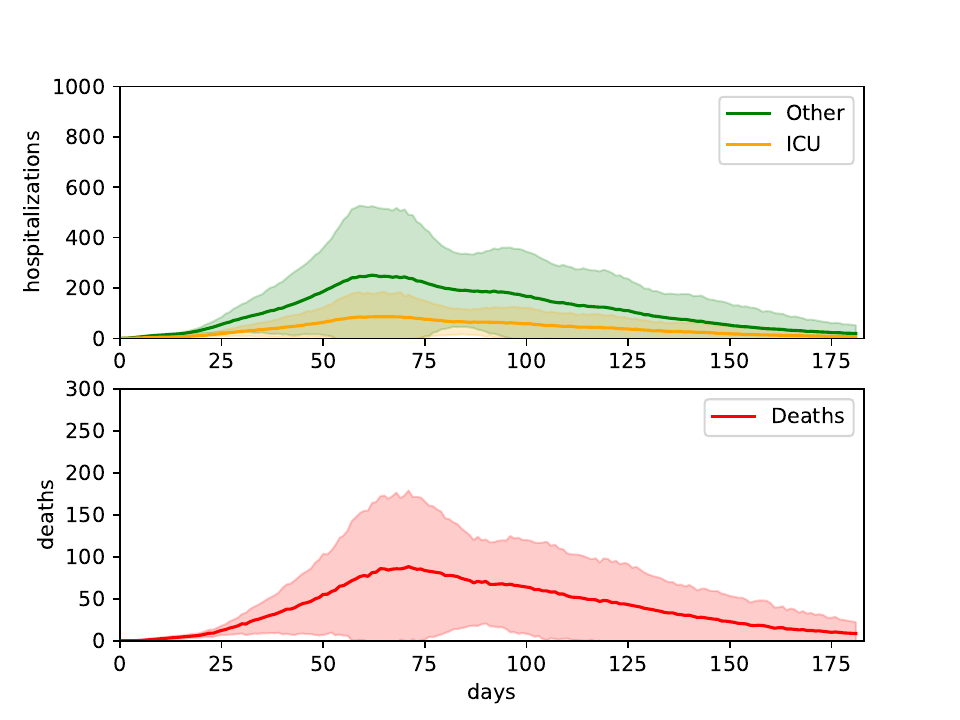}

    \includegraphics[width=0.44\linewidth]{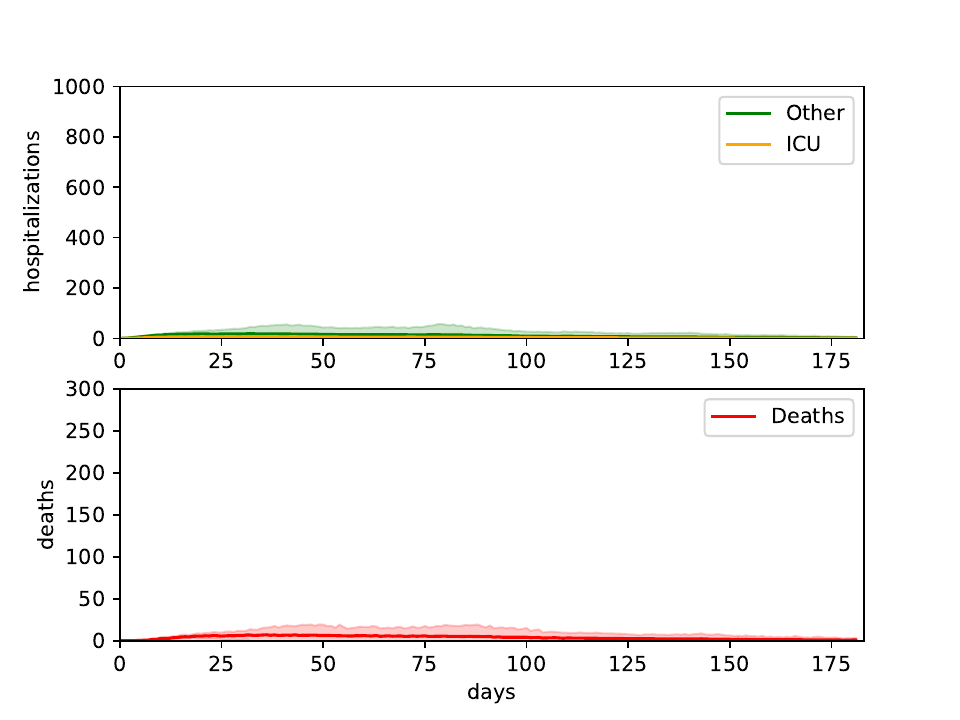}
    \includegraphics[width=0.44\linewidth]{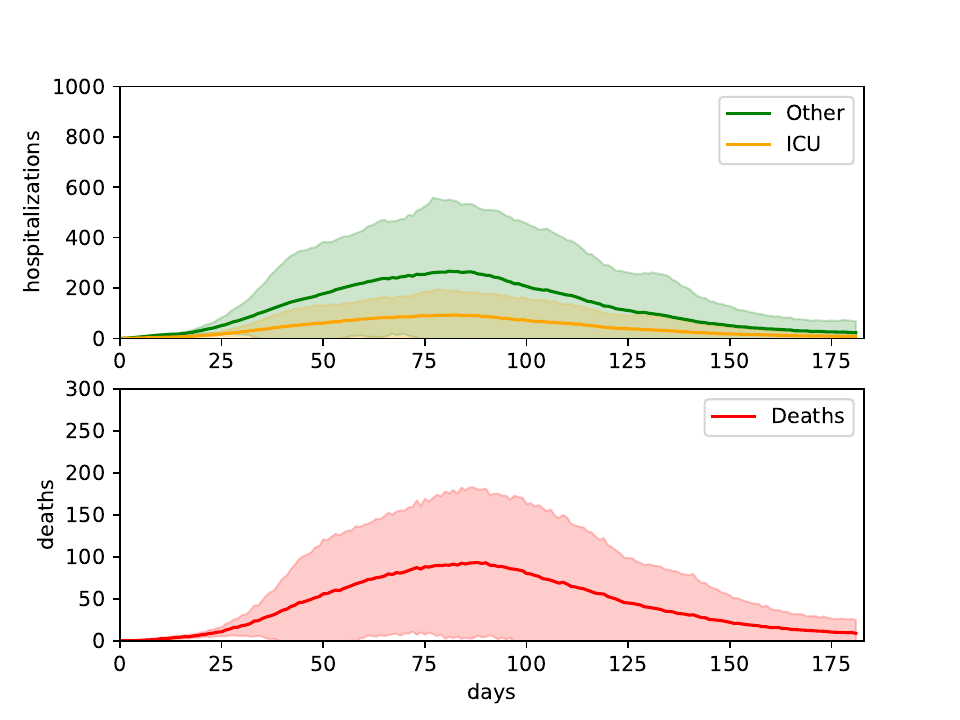}
    
    \caption{Comparison of the performance of PPO (left) versus abSPIBB (right), across the first four different seeds.}
    \label{fig:ppo:versus:abspibb:all:seeds1}
\end{figure}

\begin{figure}[t]
    \centering
    \includegraphics[width=0.44\linewidth]{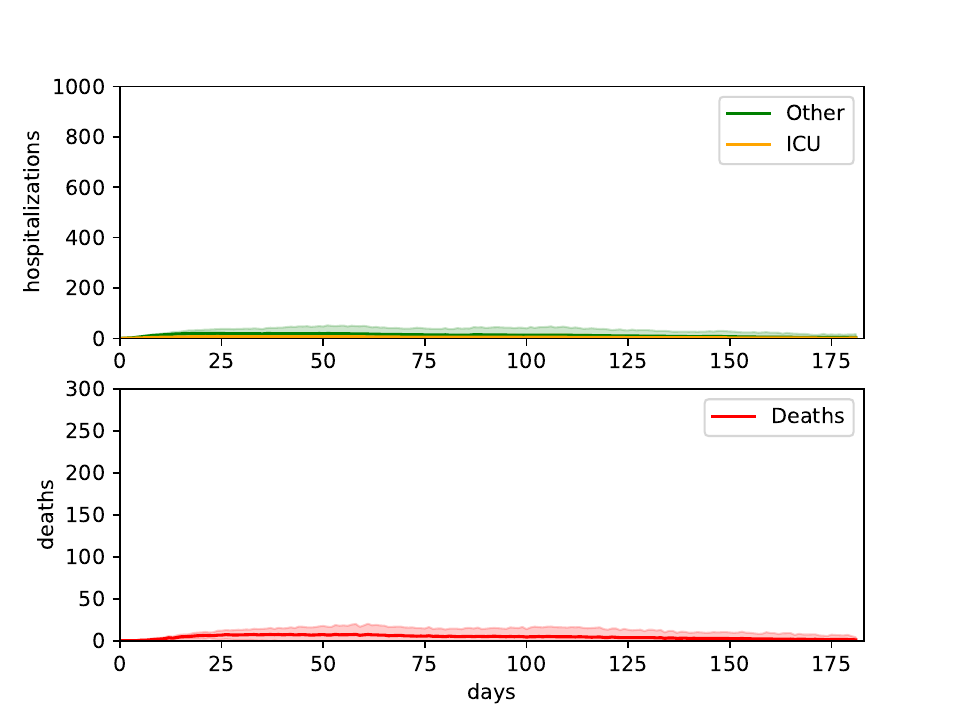}
    \includegraphics[width=0.44\linewidth]{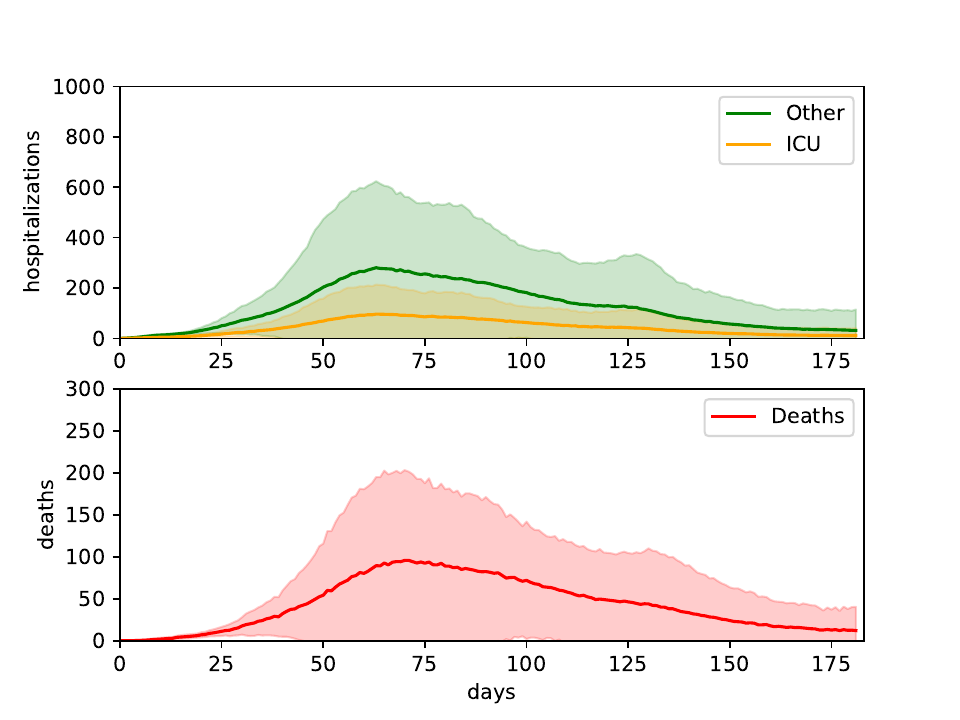}

\includegraphics[width=0.44\linewidth]{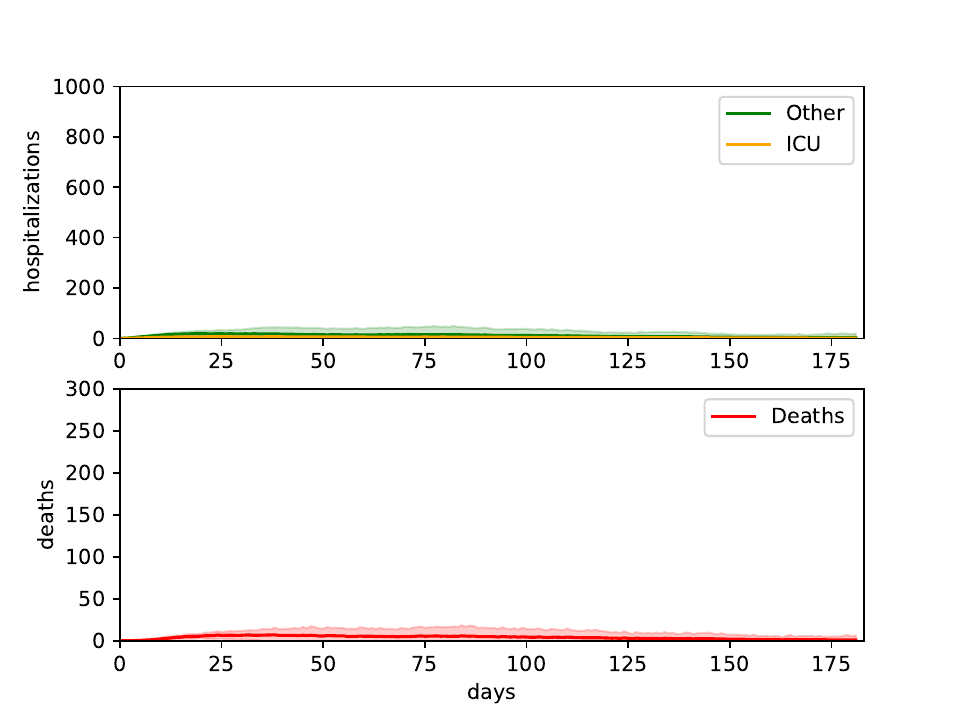}
    \includegraphics[width=0.44\linewidth]{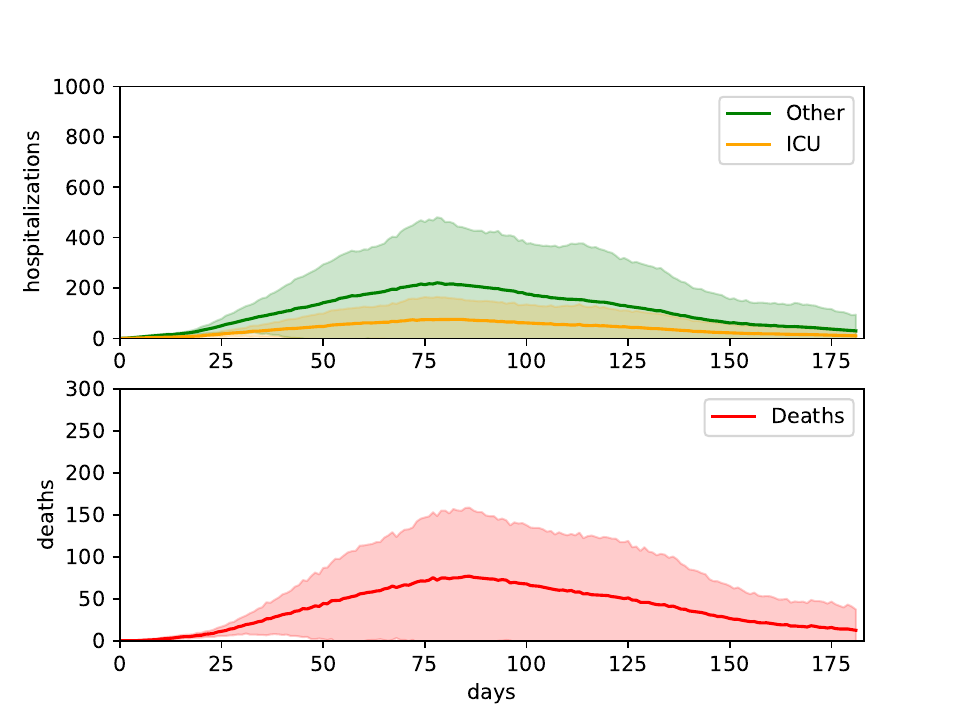}

    \includegraphics[width=0.44\linewidth]{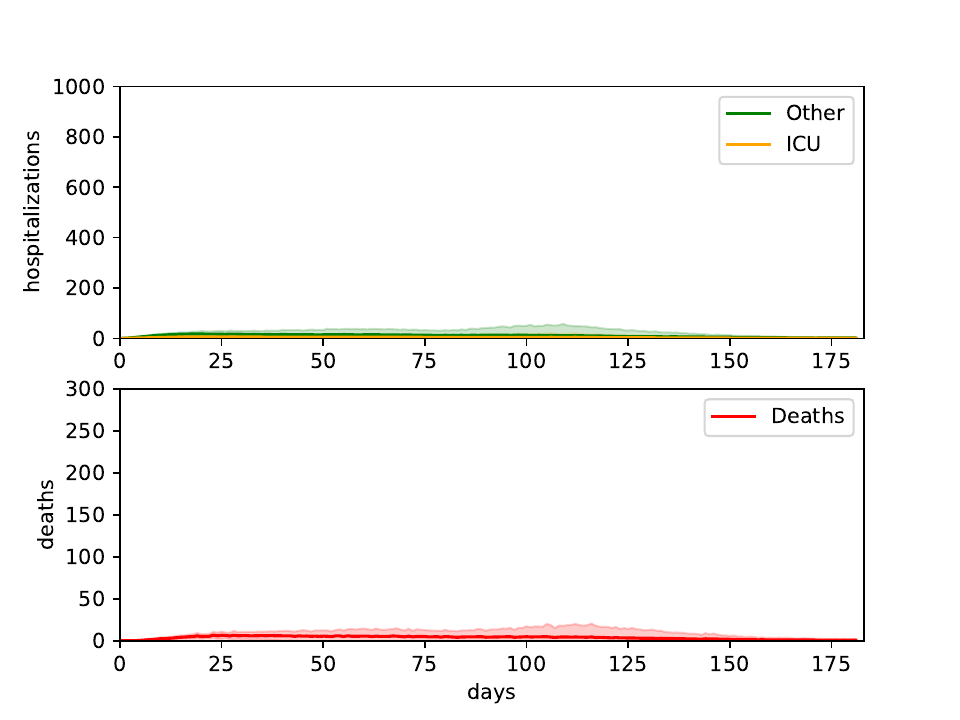}
    \includegraphics[width=0.44\linewidth]{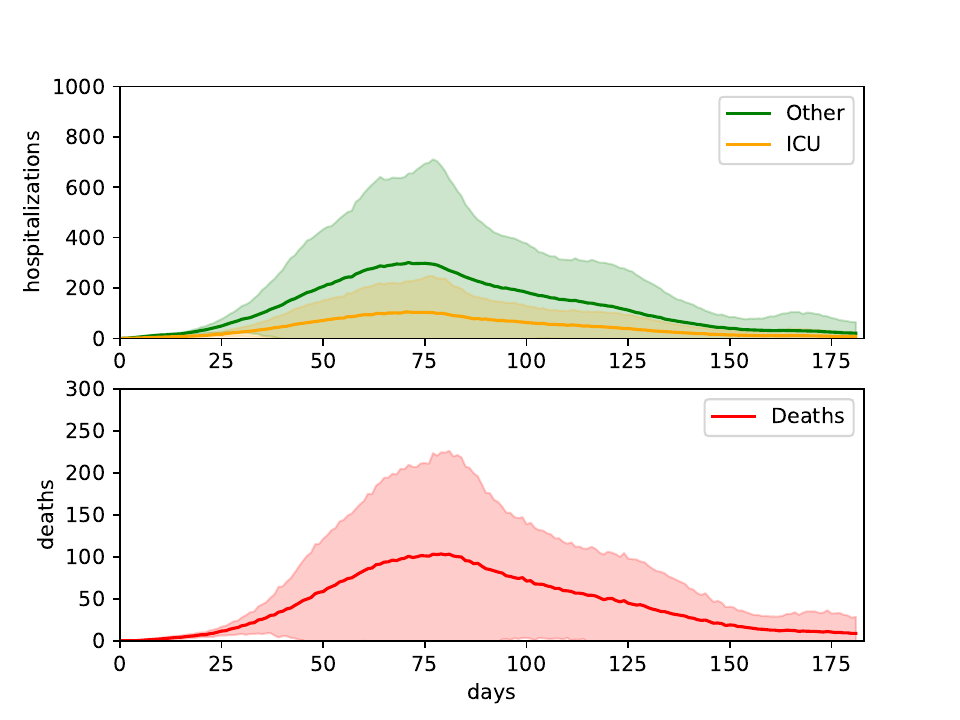}

    \includegraphics[width=0.44\linewidth]{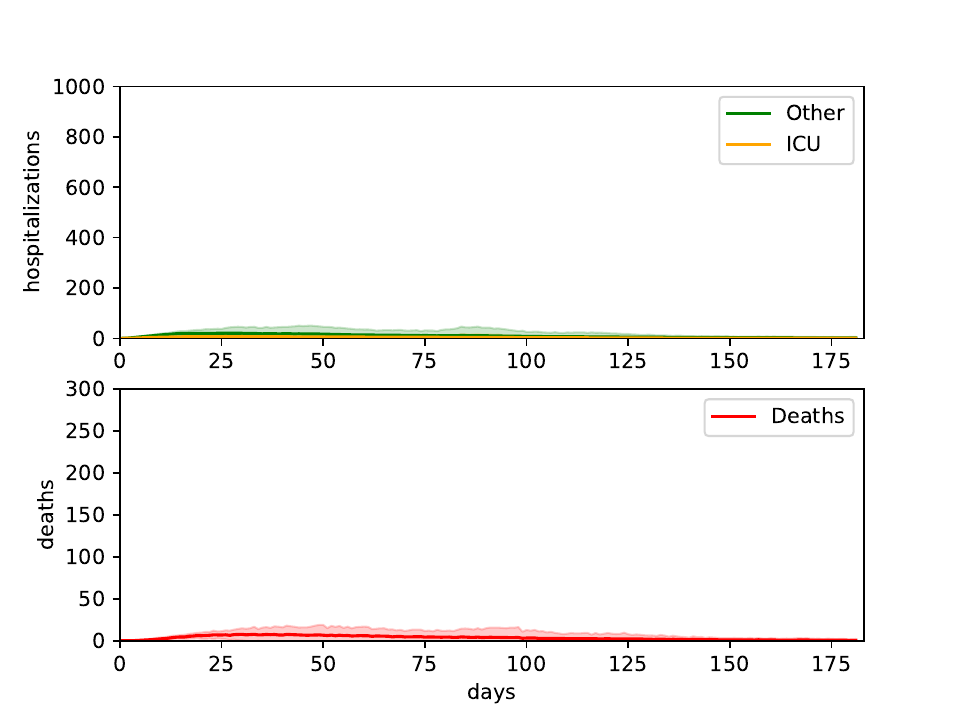}
    \includegraphics[width=0.44\linewidth]{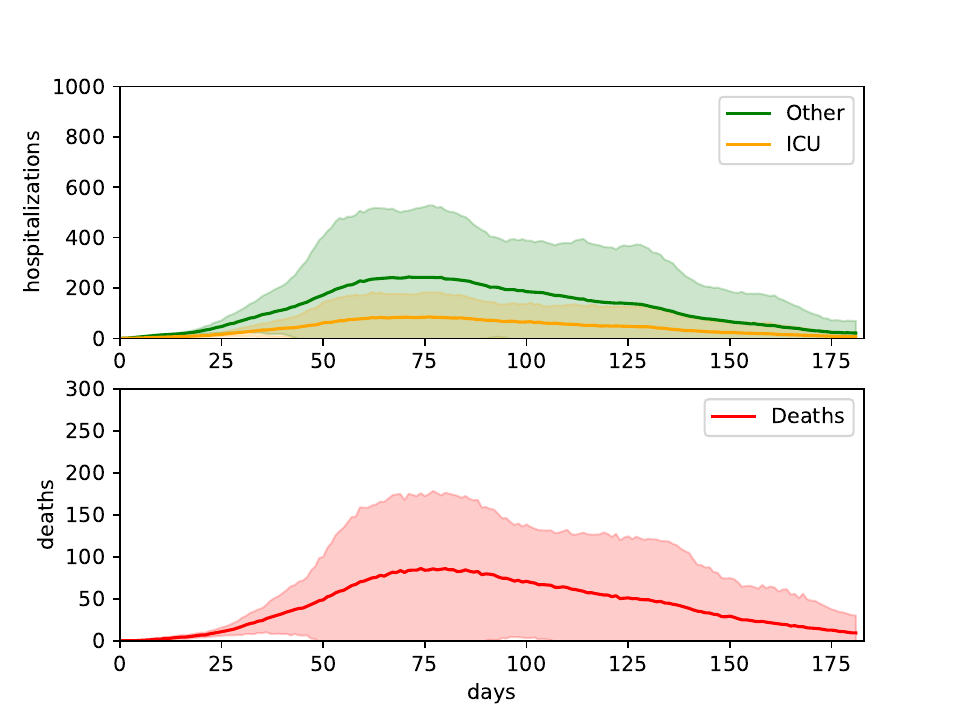}
    
    \caption{Comparison of the performance of PPO (left) versus abSPIBB (right), across the last four different seeds.}
    \label{fig:ppo:versus:abspibb:all:seeds2}
\end{figure}

\paragraph{Results.}
\Cref{fig:ppo:versus:abspibb:averaged,fig:ppo:versus:abspibb:all:seeds1,fig:ppo:versus:abspibb:all:seeds2} show the performance of the PPO policy versus the policies found by abSPIBB, averaged and for each individual seed, respectively.
Note that PPO consistently performs extremely well, while abSPIBB deteriorates performance due to the small value of $\Nmin$.

\end{document}